\documentclass{article}
\usepackage{amsthm}
\newtheorem{theorem}{Theorem}
\newtheorem{assumption}{Assumption}
\newtheorem{lemma}{Lemma}
\usepackage{iclr2027_conference,times}
\usepackage{graphicx}
\usepackage{float}
\usepackage{wrapfig}
\usepackage{subcaption}
\usepackage{amsmath,amssymb}
\usepackage{mathtools}
\usepackage{amsthm}
\usepackage{xcolor}
\usepackage{booktabs}
\colorlet{blue}{black}
\usepackage{thmtools}
\usepackage{thm-restate}
\usepackage{booktabs}
\usepackage{algorithm}
\usepackage{algpseudocode}
\usepackage{url}

\usepackage{amsmath,amsfonts,bm}

\def\eqref#1{equation~\ref{#1}}

\def\1{\bm{1}}

\def\vs{{\bm{s}}}

\def\vx{{\bm{x}}}
\def\vy{{\bm{y}}}

\DeclareMathAlphabet{\mathsfit}{\encodingdefault}{\sfdefault}{m}{sl}
\SetMathAlphabet{\mathsfit}{bold}{\encodingdefault}{\sfdefault}{bx}{n}

\usepackage{hyperref}
\usepackage{cleveref}

\title{Sequential Data Assimilation using Rolling Diffusion Models with Editable History}

\newcommand{\authmail}[1]{{\footnotesize\texttt{#1}}}
\author{\normalfont\renewcommand{\arraystretch}{0.82}
\begin{tabular}[t]{@{}l@{\hspace{2.2em}}l@{\hspace{2.2em}}l@{}}
\textbf{Weibin Chen}\thanks{Equal contribution.} & \textbf{Taos Transue}\footnotemark[1] & \textbf{Bohan Chen} \\
University College London & University of Utah & Caltech \\
\authmail{weibin.chen.23@ucl.ac.uk} & \authmail{taos.j.transue@gmail.com} & \authmail{bhchen@caltech.edu} \\[1.0ex]
\textbf{Hong Zhang} & \textbf{Bao Wang} & \textbf{So Takao} \\
Argonne National Laboratory & University of Utah & PhysicsX \\
\authmail{hongzhang@anl.gov} & \authmail{wangbaonj@gmail.com} & \authmail{so.takao@physicsx.ai}
\end{tabular}
}

\newcommand{\rev}[1]{{\color{blue}#1}}
\NewDocumentCommand{\TT}{s m}{\textcolor{cyan}{\IfBooleanTF{#1}{#2}{[\textbf{Taos:}~#2]}}}

\iclrfinalcopy 
\begin{document}

\maketitle

\begin{abstract}
Data assimilation (DA) combines dynamical models with observations to estimate the hidden states of complex systems. Classical methods such as the ensemble Kalman filter struggle under highly non-Gaussian dynamics, while existing diffusion-based approaches are either fixed-window smoothers or bias-prone online filters. We introduce Rolling Diffusion Data Assimilation (RDA), which uses rolling diffusion models for forecasting, and assimilating data sequentially by guiding the denoising process with observations.
Additionally, we propose a new rolling diffusion architecture with editable history blocks that can revise past frames as new observations arrive.
For an idealized version with exact conditional denoising, our analysis identifies the limiting window posterior and bounds its discrepancy from the full filtering distribution under strong mixing. Across a range of nonlinear dynamical systems, from low-dimensional chaotic dynamics to high-dimensional geophysical settings, RDA matches or outperforms both classical and ML-based filtering methods, especially under sparse and nonlinear observations. 
Code is available at \url{https://github.com/totony4real/RDA}.
\end{abstract}

\section{Introduction}
Many systems across the sciences evolve through complex dynamics, yet their underlying sequential states $(\vx_0, \vx_1, \ldots)$ can only be observed partially and imperfectly. Data assimilation (DA) combines model forecasts with observations to estimate these hidden states, making it a critical component in numerical weather prediction~\citep{kalnay2003atmospheric} and oceanography~\citep{ghil1991data}. Filtering, in particular, is the problem of assimilating observations $(\vy_1, \vy_2, \ldots)$ sequentially as they arrive, iterating between a forecast and an analysis step:

(Forecast) \qquad $p(\vx_{n+1}\mid \vy_{1:n}) = \int p(\vx_{n+1} \mid \vx_n) p(\vx_{n} \mid \vy_{1:n}) \mathrm{d}\vx_n$

(Analysis) \qquad $p(\vx_{n+1} \mid \vy_{1:n+1}) \propto p(\vy_{n+1} \mid \vx_{n+1}) p(\vx_{n+1}\mid \vy_{1:n})$

\begin{figure*}[t]
    \centering
    \includegraphics[width=\textwidth,trim=0 8bp 0 10bp,clip]{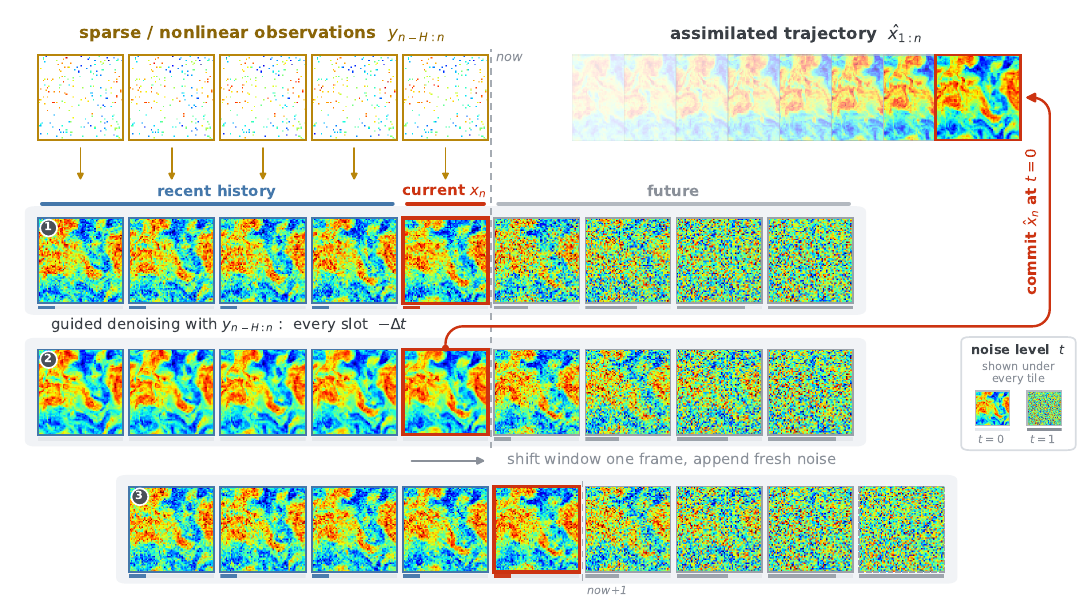}
    \caption{%
    \textbf{Rolling diffusion data assimilation (RDA).}
    The bar under each frame indicates its noise level.
    \textbf{(1)}~The rolling window consists of an editable recent history, the
    current frame $\vx_n$, and future frames at
    increasing noise; observations $\vy_{n-H:n}$ guide the window during denoising.
    \textbf{(2)}~One cycle of guided denoising steps each frame down by
    $\Delta t$, bringing history and current frame to clean states; current
    estimate $\hat{\vx}_n$ is committed to the assimilated trajectory (top
    right).
    \textbf{(3)}~The window advances by one frame: a fresh-noise frame
    enters and the nearest future frame becomes the next current frame. Noise is added to the history frames, matching the noise level of the current frame.
    }
    \label{fig:method_overview}
\end{figure*}

For Gaussian forecast and observation models $p(\vx_{n} \mid \vx_{n-1}), p(\vy_{n} \mid \vx_n)$, the celebrated Kalman filter solves the filtering problem exactly \citep{kalman1960new}. For non-Gaussian systems, extensions of the Kalman filter exist that use explicit linearization or sigma-point methods \citep{julier2004unscented}. Moreover, particle filters (PF)~\citep{chopin2020introduction} provide an asymptotically exact solution under general assumptions. However, extended Kalman methods scale poorly to high dimensions due to computational intractability, and PF suffers from a well-known issue of weight collapse \citep{bengtsson2008curse}. The ensemble Kalman filter \citep{evensen2003ensemble} and popular variants such as LETKF~\citep{hunt2007efficient} combines the benefits of particle and Kalman approaches, making it practical in high dimensions. Yet, its small ensemble size relative to the state dimension creates spurious correlations and underestimated variances, necessitating ad hoc inflation and localization, whose tuning remains challenging in highly non-Gaussian settings \citep{lei2011moment}.

To overcome these challenges, there has been increased interest in adopting diffusion-based generative modeling for DA. Score-based data assimilation (SDA)~\citep{rozet2023score} uses a learned diffusion-based prior over a fixed window of frames, conditioning on observations via guidance~\citep{chung2022diffusion,rozet2024learning}. While this has shown promise in large-scale applications~\citep{andry2025appa,manshausen2025generative}, SDA is effectively a fixed-window smoothing method and does not adapt naturally to online filtering; \rev{since it samples the full trajectory jointly, its memory and inference costs also grow with the trajectory length.} Methods such as FlowDAS~\citep{chen2026flowdas} instead propose DA methods native to generative models trained for forecasting, aligning with the recent success of diffusion-based weather models~\citep{price2023gencast,kossaifi2026demystifying}. However, FlowDAS learns to sample from the optimal proposal $p(\vx_n \mid \vx_{n-1}, \vy_{n})$ rather than the filtering distribution, leading to biased estimates, or require PF-style reweighing~\citep{savary2026training}, risking weight collapse.

\rev{
We address these issues by proposing a new method, {\bf Rolling Diffusion Data Assimilation (RDA)}, based on rolling sequence diffusion models for generative forecasting~\citep{ruhe2024rolling, cachay2025elucidated}. Rolling diffusion generates forecasts by progressively denoising a window of frames with increasing noise levels toward the future. We perform assimilation by guiding this denoising process with observations, similar to SDA and FlowDAS; illustration of the full methodology is in Figure~\ref{fig:method_overview}.
The main contributions of this work are as follows.
\begin{enumerate}
    \item {\bf Sequential assimilation with rolling diffusion.} \rev{Since each frame enters the window as noise but is progressively denoised as the window rolls forward, the current frame is already partially denoised when it is assimilated. This requires far fewer function evaluations (NFEs) than methods that restart from pure noise at every step.}
    \item {\bf Editable history blocks.} Similar to FlowDAS, guiding rolling diffusion with only the current observation yields biased samples from the true filtering distribution. We address this by introducing {\em editable history blocks}, which allow past frames to be revised as new observations become available.
    \item {\bf Filtering interpretation.} Theoretically, we show how RDA with editable history blocks can be interpreted as an approximation to the filtering distribution, and that revising past frames yields a more theoretically consistent approximation than guiding with the current observation alone.
\end{enumerate}
}


\section{Preliminaries}

We review the background necessary for our work. For brevity, we use the shorthand $\boldsymbol{z}_{0:N}$ to denote a sequence of variables $(\boldsymbol{z}_0, \ldots, \boldsymbol{z}_N)$. We also use $n \in \{0, \ldots, N\}$ to index the (discrete) physical time and $t \in [0, 1]$ to denote the diffusion time.

\subsection{Data Assimilation}
\label{sec:prelim-da}

Consider a discrete-time state-space model with latent states
$\{\boldsymbol{x}_n\}_{n=0}^{N}$ and observations
$\{\boldsymbol{y}_n\}_{n=1}^{N}$:
\begin{equation}
    \boldsymbol{x}_{n}
    =
    \mathcal{F}(\boldsymbol{x}_{0:n-1},\boldsymbol{\omega}_n),
    \qquad
    \boldsymbol{\omega}_n \sim p(\boldsymbol{\omega}),
    \qquad n=1,\ldots,N,
    \label{eq:state-dynamics}
\end{equation}
\begin{equation}
    \boldsymbol{y}_n
    =
    \mathcal{H}_n(\boldsymbol{x}_n)
    +
    \boldsymbol{\eta}_n,
    \qquad
    \boldsymbol{\eta}_n \sim p(\boldsymbol{\eta}),
    \qquad n=1,\ldots,N,
    \label{eq:observation-model}
\end{equation}
with initial state $\boldsymbol{x}_0 \sim p(\boldsymbol{x}_0)$. Here, $\mathcal{F}$ denotes the dynamical evolution operator of the latent states and $\mathcal{H}_n$ is a possibly nonlinear observation operator that may vary with time $n$. The variables $\boldsymbol{\omega}_n$ and $\boldsymbol{\eta}_n$ represent the evolution operator's stochasticity and the observation noise, respectively, assumed mutually independent. We adopt the general form (\ref{eq:state-dynamics}) to describe the state dynamics to accommodate rolling diffusion-based generative evolution operators $\mathcal{F}$, which we introduce in Section \ref{sec:rolling-prior}.

Given this setup, {\em data assimilation}, and in particular, {\em filtering}, seeks to combine the dynamical model (\ref{eq:state-dynamics}) with observations (\ref{eq:observation-model}) to recursively infer the posteriors $\pi_n:=p(\boldsymbol{x}_n\in\cdot\mid\boldsymbol{y}_{1:n})$ on latent states conditioned on all observations available up to the current time $n$ \citep{law2015data}.
We also note the related problem of {\em smoothing}, which conditions the full latent trajectory on the entire observation sequence (i.e., $p(\boldsymbol{x}_{0:N} \mid \boldsymbol{y}_{1:N})$); in this work, we only consider the filtering problem.

\subsection{Diffusion models and conditional sampling via guidance}
\label{sec:diffusion-inverse-problems}

Let $\boldsymbol{x}(0) \sim p(\boldsymbol{x}(0))$ be a sample from the data distribution. 
Continuous-time diffusion models \citep{song2020score} progressively add noise to this clean sample by solving the linear SDE $\mathrm{d}\boldsymbol{x}(t) = f(t)\boldsymbol{x}(t)\,\mathrm{d}t + g(t)\,\mathrm{d}\boldsymbol{w}(t)$ forward ($t=0 \rightarrow 1$), initialised at $\boldsymbol{x}(0)$, where $\boldsymbol{w}(t)$ is a standard Wiener process.
Without loss of generality, we choose schedules $f(t), g(t)$ such that $\text{Law}(\boldsymbol{x}(1)) \approx \mathcal{N}(\boldsymbol{0}, \sigma_{\max}^2\boldsymbol{I})$ for some $\sigma_{\max} > 0$ (see Appendix \ref{app:vp-diffusion} for details).
Then, the SDE
\begin{equation}
    \mathrm{d}\boldsymbol{x}(t)
    =
    \left[
        f(t)\boldsymbol{x}(t)
        -
        g(t)^2
        \nabla_{\boldsymbol{x}(t)}
        \log p\bigl(\boldsymbol{x}(t)\bigr)
    \right]\mathrm{d}t
    +
    g(t)\,\mathrm{d}\overline{\boldsymbol{w}}(t),
    \label{eq:reverse-sde}
\end{equation}
solved backwards in time ($t = 1 \rightarrow 0$) and initialized randomly at $\boldsymbol{x}(1) \sim \mathcal{N}(\boldsymbol{0}, \sigma_{\max}^2\boldsymbol{I})$, where $\overline{\boldsymbol{w}}(t)$ denotes the reverse-time Wiener process, generates samples from the data distribution $p(\boldsymbol{x}(0))$ \cite{song2020score}. In practice, the score function $\nabla_{\boldsymbol{x}(t)}\log p(\boldsymbol{x}(t))$ appearing in \eqref{eq:reverse-sde} is intractable; thus it is approximated by a neural network $\boldsymbol{s}_\theta(\boldsymbol{x}(t), t)$ via {\em score matching} (see Appendix \ref{app:vp-diffusion}).
While the reverse-time SDE (\ref{eq:reverse-sde}) samples from $p(\boldsymbol{x}(0))$ unconditionally, we are often interested in sampling from the conditional distribution $p(\boldsymbol{x}(0) \mid \boldsymbol{y})$, where $\boldsymbol{y} \sim p(\boldsymbol{y} \mid \boldsymbol{x}(0))$ is some observation of $\boldsymbol{x}(0)$. In principle, this can be achieved by replacing the score with the {\em conditional score}:
\begin{equation}
    \nabla_{\boldsymbol{x}(t)}
    \log p\bigl(\boldsymbol{x}(t)\mid\boldsymbol{y}\bigr)
    =
    \nabla_{\boldsymbol{x}(t)}
    \log p\bigl(\boldsymbol{x}(t)\bigr)
    +
    \nabla_{\boldsymbol{x}(t)}
    \log p\bigl(\boldsymbol{y}\mid\boldsymbol{x}(t)\bigr).
    \label{eq:posterior-score-decomposition}
\end{equation}
The first term can be approximated by the score network $\boldsymbol{s}_\theta(\boldsymbol{x}(t), t)$, however, the second term (referred to as the {\em guidance term}) is still intractable as we usually only have access to $p(\boldsymbol{y} \mid \boldsymbol{x}(0))$, but not $p(\boldsymbol{y} \mid \boldsymbol{x}(t))$, i.e., the likelihood of $\boldsymbol{y}$ given noised states. Various methods exist to approximate this term, such as DPS \cite{chung2022diffusion} and MMPS \cite{rozet2024learning} (see Appendix \ref{app:diffusion-inverse-problems}). Decoupling the likelihood score estimation from the prior score allows one to reuse the same score network $\boldsymbol{s}_\theta$ to sample from posteriors corresponding to different observations without retraining.

\section{Method}
\label{sec:method}
We develop a data assimilation method in which the state dynamics (\ref{eq:state-dynamics}) is given by a {\em rolling diffusion model} \citep{ruhe2024rolling, cachay2025elucidated}.
Rolling diffusion extends diffusion models to sequential generation, thus can be used naturally as a forecasting model for physical systems (e.g. weather). 
We first discuss our dynamical system given by rolling diffusion, followed by our methodology to assimilate observations sequentially with this model, and finally propose an extension with additional ``history" blocks.

\subsection{Rolling diffusion state dynamics}
\label{sec:rolling-prior}

For ease of presentation, we describe the variance-exploding (VE) variant of rolling diffusion; other schedules follow similarly. Our experiments (Section~\ref{sec:results}) use a variance-preserving (VP) schedule with $\epsilon$-prediction for Lorenz--63 and SQG (Appendix~\ref{app:vp-diffusion}) and a rectified schedule with clean-state prediction for ERA5 (Appendix~\ref{app:era5}).

\paragraph{Rolling diffusion.} Rolling diffusion \citep{ruhe2024rolling, cachay2025elucidated} extends diffusion models to sequential generation by associating noise levels with forecasting uncertainty: frames further into the future have more noise added than frames near the present. Concretely, for fixed $W > 0$, we consider a rolling window $\boldsymbol{X}_n :=(\boldsymbol{x}_n,\ldots,\boldsymbol{x}_{n+W})$ of clean frames for $n \in \{0, 1, \ldots\}$. Introducing an increasing sequence of noise levels $\sigma_0(t) < \cdots < \sigma_W(t)$ for $t \in [0,1]$, where each $\sigma_w(t)$ is monotonically increasing in $t \in [0,1]$, such that it satisfies
\begin{align}\label{eq:sigma-properties}
(i) \,\, \sigma_0(0) = 0, \quad (ii) \,\, \sigma_W(1) = \sigma_{\max}, \quad \text{and} \quad (iii) \,\, \sigma_{w+1}(0) = \sigma_{w}(1), \quad w = 0, \ldots W-1, 
\end{align}
we perturb each frame in $\boldsymbol{X}_n$ as $\boldsymbol{x}_{n+w}^{\sigma_w}(t) \sim \mathcal{N}(\boldsymbol{x}_{n+w}, \sigma_w^2(t) \boldsymbol{I})$, resulting in progressively noised windows $\tilde{\boldsymbol{X}}_n(t) :=\big(\boldsymbol{x}_n^{\sigma_0}(t),\ldots,\boldsymbol{x}_{n+W}^{\sigma_W}(t)\big)$ for $t \in [0,1]$. Rolling diffusion learns to generate samples $\tilde{\boldsymbol{X}}_{n}(0) \sim p\big(\tilde{\boldsymbol{X}}_{n}(0) \mid \tilde{\boldsymbol{X}}_{n}(1)\big)$ by solving a reverse-time SDE (\ref{eq:reverse-sde}) with a learned score network $\boldsymbol{s}_\theta(\tilde{\boldsymbol{X}}_{n}(t), t)$, initialized at $\tilde{\boldsymbol{X}}_n(1)$ (see Appendix \ref{app:vp-diffusion} for details). We note that in contrast to standard diffusion models, the ``denoised" samples $\tilde{\boldsymbol{X}}_{n}(0)$ in rolling diffusion are still contaminated by noise; only the first frame is clean by property (i) in (\ref{eq:sigma-properties}). Likewise, only the last frame in the starting sample $\tilde{\boldsymbol{X}}_{n}(1)$ is pure noise. Thus, rolling diffusion generalizes diffusion models by learning to denoise a staircase-noised window, advancing each frame by exactly one noise level per pass. Diffusion Forcing \citep{chen2024diffusion, song2025history} generalizes this further by learning to denoise arbitrary per-frame noise levels.

\paragraph{Roll-out state dynamics.} An attractive property of the staircase noising pattern is that it allows for indefinite roll out: after denoising, we commit the leading clean frame $\boldsymbol{x}_n = \boldsymbol{x}_n^{\sigma_0}(0)$ as output, the rest are shifted forward, and a fresh frame $\boldsymbol{\epsilon} \sim \mathcal{N}(\boldsymbol{0}, \sigma_{\max}^2 \boldsymbol{I})$ is appended, giving the next input 
\begin{align}
\tilde{\boldsymbol{X}}_{n+1}(1) := \big(\boldsymbol{x}_{n+1}^{\sigma_0}(1),\ldots,\boldsymbol{x}_{(n+1)+W}^{\sigma_W}(1)\big) \leftarrow \big(\boldsymbol{x}_{n+1}^{\sigma_1}(0),\ldots,\boldsymbol{x}_{n+W}^{\sigma_W}(0), \boldsymbol{\epsilon}\big).
\end{align}
Condition (iii) in (\ref{eq:sigma-properties}) ensures that each shifted frame enters at the noise level its new position expects.
In our context, the stochastic dynamics $\mathcal{F}$ in \eqref{eq:state-dynamics} is described by the sequence of committed frames through this rolling mechanism, with stochasticity present due to the inherent randomness of the reverse SDE during denoising.
To initialize our dynamics, we sample an initial state $\boldsymbol{x}_0 \sim p(\boldsymbol{x}_0)$, copy it across $W+1$ frames, and add noise accordingly to yield $\tilde{\boldsymbol{X}}_0(1) := \big(\boldsymbol{x}_0^{\sigma_0}(1), \ldots, \boldsymbol{x}_0^{\sigma_W}(1)\big)$.

\paragraph{Assimilation method.} Denoting the learned rolling diffusion score by $\vs_\theta(\tilde{\boldsymbol{X}}_{n}(t), t)$, with the corresponding generative model denoted by $p_\theta(\tilde{\boldsymbol{X}}_{n}(t) \mid \tilde{\boldsymbol{X}}_{n}(1))$, we propose to assimilate observations $\vy_1, \vy_2, \ldots$ sequentially, by sampling
\begin{align}\label{eq:conditional-rolling}
    \tilde{\boldsymbol{X}}_{n}(0) \sim p_\theta\big(\tilde{\boldsymbol{X}}_{n}(0) \mid \tilde{\boldsymbol{X}}_{n}(1), \vy_n\big) \propto p(\vy_n \mid \tilde{\boldsymbol{X}}_{n}(0)) \, p_\theta(\tilde{\boldsymbol{X}}_{n}(0) \mid \tilde{\boldsymbol{X}}_{n}(1)),
\end{align}
rolling-out the next input $\tilde{\boldsymbol{X}}_{n}(0) \rightarrow \tilde{\boldsymbol{X}}_{n+1}(1)$ and repeating (\ref{eq:conditional-rolling}) with $n \leftarrow n+1$. We note that since $\vy_n$ only depends on the clean leading frame $\vx_n = \vx_n^{\sigma_0}(0)$ of the window $\tilde{\boldsymbol{X}}_{n}(0)$ and the rest of the frames are conditionally independent given this clean frame, the likelihood effectively reads $p(\vy_n \mid \tilde{\boldsymbol{X}}_{n}(0)) = p(\vy_n \mid \vx_n)$.
In practice, to sample from the posterior (\ref{eq:conditional-rolling}), we employ inference-time guidance methods, such as DPS and MMPS (see Section \ref{sec:diffusion-inverse-problems}). In addition, to represent the full state distribution rather than a single point estimate, we run $J$ independent copies of this procedure in parallel, each with its own initial guess $\boldsymbol{x}_0^{(j)} \sim p(\boldsymbol{x}_0)$ for $j = 1,\ldots,J$, giving an ensemble of particles $\{\boldsymbol{x}_n^{(1)}, \ldots, \boldsymbol{x}_n^{(J)}\}$ at each step $n$.

\subsection{Extending rolling diffusion with editable history frames}
\label{sec:editable-history}
The data assimilation procedure introduced above conditions on the current observation $\vy_n$ at each assimilation step. However in practice, we find that conditioning on $\vy_n$ alone leads to unsatisfactory results.
This can be attributed to the following theoretical gap had we only conditioned on $\vy_n$ at each assimilation step.

\paragraph{Theoretical gap.} Marginalizing out the future frames, \eqref{eq:conditional-rolling} can be interpreted as sampling $p(\vx_n \mid \vx_{0:n-1}, \vy_n) \propto p(\vy_n \mid \vx_n) p(\vx_n \mid \vx_{0:n-1})$, where $p(\vx_n \mid \vx_{0:n-1}) = \text{Law}(\mathcal{F}(\boldsymbol{x}_{0:n-1},\,\cdot\,))$ is the transition probability of the state dynamics (\ref{eq:state-dynamics}). However, the true filtering distribution reads
\begin{align}\label{eq:filtering-decomposition}
    p(\vx_n \mid \vy_{1:n}) = \int p(\vx_n \mid \vx_{0:n-1}, \vy_n){\color{magenta}p(\vx_{0:n-1} \mid \vy_{1:n})} \mathrm{d}\vx_{0:n-1}.
\end{align}
Hence, for an ensemble $\vx_n^{(j)} \sim p\big(\vx_n \mid \vx_{0:n-1}^{(j)}, \vy_n\big), j = 1, \ldots, J$ to represent (\ref{eq:filtering-decomposition}) correctly, the previously committed frames $\vx_{0:n-1}^{(j)}$ must be samples of the {\em smoothing distribution} ${\color{magenta}p(\vx_{0:n-1} \mid \vy_{1:n})}$, which require adjustments in light of observations that arrived after they were originally filtered. The procedure of the previous section does not take these adjustments into account, which lead to deviations from the true filtering distribution. \rev{Intuitively, a new observation $\vy_n$ may render a previously plausible history unlikely; conditioning on a frozen history ignores this, so the resulting ensemble does not recover the filtering distribution even with an exact conditional sampler.}

\paragraph{Rolling diffusion with history frames.} Motivated by this, we extend the rolling diffusion model with additional {\em history frames}, which are edited at each assimilation step. For a current frame $\vx_n$ and history length $H \in \{1, \ldots, n\}$, we consider the augmented window
\begin{align}
\boldsymbol{X}_n' = \big(\underbrace{\vx_{n-H}, \ldots, \vx_{n-1}}_{\text{recent history}}, \underbrace{\vx_{n}}_{\text{current frame}}, \underbrace{\vx_{n+1}, \ldots, \vx_{n+W}}_{\text{future frames}} \big).
\end{align}
Taking the noise levels $\sigma_0(t) < \cdots < \sigma_W(t)$ introduced in Section \ref{sec:rolling-prior}, we produce the noised windows $\tilde{\boldsymbol{X}}_n'(t) = \big(\vx_{n-H : n}^{\sigma_0}(t), \vx_{n+1}^{\sigma_1}(t), \ldots, \vx_{n+W}^{\sigma_W}(t)\big)$, where we recall the notation for perturbed frames: $\boldsymbol{x}_{n+w}^{\sigma_w}(t) \sim \mathcal{N}(\boldsymbol{x}_{n+w}, \sigma_w^2(t) \boldsymbol{I})$ and the shorthand $\vx_{n-H : n}^{\sigma_0}(t)$ indicates that each frame in $\vx_{n-H:n}$ is noised by the same level $\sigma_0(t)$ independently, i.e., the history frames are noised by the same amount as the current frame. The rolling diffusion in this construction then learns to generate $\tilde{\boldsymbol{X}}_n'(0) \sim p\big(\tilde{\boldsymbol{X}}_n'(0) \mid \tilde{\boldsymbol{X}}_n'(1)\big)$ as before, except that it now re-generates history.
To roll out, only the current frame $\vx_n = \vx_n^{\sigma_0}(0)$ is committed, the window advances by one, and a fresh noise frame is appended at the end. The history block $\vx_{n-H:n-1}$ is re-noised to level $\sigma_0(1)$ at the start of each iteration rather than being dropped, to enable editing during assimilation.

\paragraph{Assimilation method.} We now propose a slight extension of the assimilation method presented earlier, where we condition on a window of past and present observations $\vy_{n-H:n}$, sampling
\begin{align}\label{eq:conditional-rolling-2}
    \tilde{\boldsymbol{X}}_{n}'(0) \sim p_\theta\big(\tilde{\boldsymbol{X}}_{n}'(0) \mid \tilde{\boldsymbol{X}}_{n}'(1), \vy_{n-H:n}\big) \propto \prod_{h=0}^H p(\vy_{n-h} \mid \vx_{n-h}) \, p_\theta(\tilde{\boldsymbol{X}}_{n}'(0) \mid \tilde{\boldsymbol{X}}_{n}'(1)),
\end{align}
again realized in practice by guidance (e.g., DPS, MMPS). We may additionally iterate over (i) re-noising $\tilde{\boldsymbol{X}}_{n}'(0) \mapsto \tilde{\boldsymbol{X}}_{n}'(1)$ and (ii) denoising conditionally $\tilde{\boldsymbol{X}}_{n}'(1) \mapsto \tilde{\boldsymbol{X}}_{n}'(0)$ via \eqref{eq:conditional-rolling-2} $K$ times. The following result gives an asymptotic filtering interpretation under idealized assumptions.

\begin{theorem}
\label{thm:filtering-interp}
Under the assumptions of Theorem~\ref{thm:rolling-filtering-limit} (appendix), let $\widehat{\vx}_n^{[K]}$ denote the current-frame sample committed after $K$ re-noising and denoising passes at time $n\in\{n_0,\ldots,N\}$, where $n_0>H$. Then, there exists $\rho_N\in(0,1)$, depending only on the physical model and the observation record $\vy_{1:N}$, but not on $K$, $n$, $H$, or $W$, such that
\begin{equation}
\lim_{K\to\infty}\left\|\operatorname{Law}(\widehat{\vx}_n^{[K]})-\pi_n\right\|_{\mathrm{TV}}\leq2\rho_N^H,
\label{eq:rolling-filtering-limit-informal}
\end{equation}
where $\pi_n$ denotes the true filtering distribution at time $n$ and $\|\cdot\|_{\mathrm{TV}}$ denotes the total variation distance of probability measures. The limiting error bound (for $K \rightarrow \infty$) therefore decreases exponentially with the history length $H$.
\end{theorem}

\begin{proof}
The precise statement and proof are given in Appendix~\ref{app:filtering-interpretation}.
\end{proof}

\rev{Concretely, each exact re-noise/denoise pass leaves the window posterior $p(\tilde{\boldsymbol X}'_n(0)\mid\vy_{n-H:n})$ invariant (Theorem~\ref{thm:rolling-inner-convergence}), so repeated passes drive the history frames toward the window smoothing distribution $p(\vx_{n-H:n-1}\mid\vy_{n-H:n})$, a finite-window version of the correction required by \eqref{eq:filtering-decomposition}.}
The limiting current-frame distribution is $p(\vx_n\mid\vy_{n-H:n})$, so the bound concerns the error from truncating the observation history.
\rev{Strong mixing is a sufficient condition used to control older observations, and we do not claim that our benchmark systems satisfy it; likewise, the theorem assumes exact conditional sampling, whereas in practice we use a learned prior with approximate guidance. The analysis therefore motivates the design of editable history rather than guaranteeing the accuracy of the practical sampler, which we assess empirically in Section~\ref{sec:results}.}
Appendix~\ref{app:filtering-scope} discusses the relation between this limit and the practical implementation.
We use $K=1$ with tuned guidance in the main experiments and examine larger $K$ in Figure~\ref{fig:l63-refinement-ablation}.

We summarize our full data assimilation procedure using rolling diffusion with editable history blocks in Algorithm~\ref{alg:rda} (Appendix), referred to as \textbf{Rolling Diffusion Data Assimilation (RDA)}. Crucially, history editing is only used to produce an estimate of the current frame $\vx_n$ and {\em does not overwrite the previously committed frames} $\vx_{n-H:n-1}$. This is so that the filtered $\vx_m$ for $m < n$ remains computed using only observations available up to time $m$. \rev{The edited history is instead carried forward internally to inform subsequent assimilation steps. As with any filter, consecutive filtering estimates therefore condition on different observation sets and need not form a temporally consistent trajectory; obtaining such trajectories is the goal of smoothing, which is beyond our scope.}

We may also implement the RDA procedure using the {\em ForcingDAS} framework \citep{jia2026forcingdas}, which we refer to as \textbf{ForcingDAS-Rolling}.
Since Diffusion Forcing supports arbitrary inference schedules without retraining~\citep{chen2024diffusion}, we may use the RDA noise schedule in ForcingDAS in place of the autoregressive filtering schedule that was originally proposed. ForcingDAS-Rolling therefore retains ForcingDAS' training procedure, changing only its inference schedule.

\section{Related Works}
\label{sec:related-work}

\paragraph{Generative priors for data assimilation.}
Machine learning methods have been used in data assimilation, both to learn the analysis map~\citep{mccabe2021learning,chattopadhyay2023deep,bach2026enhanced,bach2026probabilistic}, and to construct generative priors. Following the latter approach, Score-based Data Assimilation (SDA)~\citep{rozet2023score,andry2025appa} uses diffusion guidance over fixed-length trajectories to sample from the \emph{smoothing distribution} $p(\vx_{0:N}\mid\vy_{1:N})$.
While this has been applied to large-scale problems~\citep{manshausen2025generative}, adapting it to online filtering remains challenging.

\paragraph{Training-free ensemble filters.}
The Ensemble Score Filter (EnSF) and related approaches~\citep{bao2023score,bao2023ensemble, si2025latent, transue2025flow} instead construct a score approximation directly from the forecast ensemble, providing a training-free filtering method. However, unlike methods that use a learned prior such as SDA, the training-free prior in EnSF is effectively a mixture of point masses around the forecasts, making it prone to particle collapse. This makes its use challenging in realistic settings, especially involving sparse observations.

\paragraph{Flow matching for data assimilation.}
\rev{Flow matching admits non-Gaussian source distributions, which recent DA methods exploit to reduce sampling steps: EnFF~\citep{transue2025flow} and Sequential Bayesian Flow Matching~\citep{huang2026accelerated} start from the previous filtering distribution, while FlowDA~\citep{cheng2026flowda} starts from the background forecast. RDA reduces sampling cost differently, by amortizing denoising over the rolling window. Moreover, unlike the latter two, which learn observation conditioning during training, RDA incorporates observations through inference-time guidance and needs no retraining when the observation operator changes.}

\paragraph{Generative filters built on forecast models.}
FlowDAS learns a conditional diffusion-based forecast model and performs guided sampling at each assimilation time~\citep{chen2026flowdas}; however, it suffers from the same theoretical gap that we highlighted in Section~\ref{sec:editable-history}. DiffDA~\citep{huang2024diffda} proposes a similar coupling of the forecast and analysis steps via a GraphCast~\citep{lam2023learning}-based forecast model.
ForcingDAS extends FlowDAS by using frame-independent noise schedules~\citep{jia2026forcingdas,chen2024diffusion} allowing one to perform autoregressive (AR) filtering or fixed-lag and full-sequence smoothing. However, the theoretical gap persists in their AR filtering method.
FA-APF \citep{savary2026training} addresses this by correcting the error through particle reweighting, although this makes it prone to particle collapse. \rev{Moreover, on deterministic dynamics, a well-trained forecast model is itself nearly deterministic, so the guided proposals of such filters effectively reduce to bootstrap proposals.}

\paragraph{Inverse sampling and windowed editing.}
More recently, DAISI~\citep{andrae2025daisi} overcomes the theoretical gap differently, by decoupling the learned prior from the forecast model and combining them via an inverse sampling procedure; however, along the way, they introduce a separate irreducible bias. \rev{In contrast, RDA uses the rolling forecast model itself as the prior and jointly edits a window of recent history together with the current state, so only light re-noising is required. Concurrent work, DAWIS~\citep{wikingsson2026dawis}, extends DAISI to revise windows of past states, but learns a windowed prior separate from the dynamics and edits the window by inverting states to substantial noise levels before regenerating them.}

\section{Experiments}
\label{sec:results}
We evaluated rolling diffusion DA on three datasets: the Lorenz ’63 (L63)
system with squared observation operator~\cite{lorenz2017deterministic}, a Surface Quasi-Geostrophic system (SQG)~\cite{tulloch2009quasigeostrophic} and ERA5~\citep{hersbach2020era5}. \rev{The rolling priors use an MLP for L63, a U-Net for SQG, and a latent Diffusion Transformer following APPA for ERA5, and are trained on trajectory windows without observations (see Appendices~\ref{app:lorenz63}, \ref{app:sqg}, and~\ref{app:era5} for details).}

\subsection{Lorenz--63 squared observations}
\label{sec:results-l63}

We evaluate RDA on the Lorenz--63 (L63) system \rev{with additive Gaussian process noise (Appendix~\ref{app:lorenz63})} and nonlinear squared
observations,
$y_n=x_{n,1}^2+\varepsilon_n$, where
$\sigma_{\mathrm{obs}}=17$ in physical units. Since this operator cannot
distinguish the sign of $x_{n,1}$, the resulting filtering distributions can
be multimodal when the initial distribution is diffuse. We consider observations at every time step (stride $1$) and
every six time steps (stride $6$).
We approximate the reference filtering distribution using a bootstrap particle filter~\citep{gordon1993novel} with $10^5$ particles and evaluate SED and ES
(Appendix~\ref{app:metrics}). All methods use $J=512$ ensemble members and are
evaluated on nine held-out trajectories of length $1000$, discarding the first
$100$ steps. Additional experimental and baseline initialization details are
provided in Appendix~\ref{app:lorenz63}.

\begin{table}[H]
\centering
\caption{Lorenz--63 squared-observation results. All methods use $J=512$
ensemble members. Metrics are averaged over nine held-out trajectories after
discarding the first 100 time steps.}
\label{tab:l63_sqobs}

\footnotesize
\setlength{\tabcolsep}{3pt}
\renewcommand{\arraystretch}{1.05}

\begin{tabular*}{\columnwidth}{@{\extracolsep{\fill}}lcccc@{}}
\toprule
& \multicolumn{2}{c}{High frequency, stride $=1$}
& \multicolumn{2}{c}{Low frequency, stride $=6$} \\
\cmidrule(lr){2-3}\cmidrule(lr){4-5}
Method & SED & ES & SED & ES \\
\midrule
EnKF
& $1.70 \pm 0.31$ & $9.19 \pm 4.46$
& $1.58 \pm 0.21$ & $8.56 \pm 2.96$ \\
ESRF
& $2.07 \pm 0.23$ & $9.41 \pm 3.60$
& $1.87 \pm 0.18$ & $9.50 \pm 2.83$ \\

\midrule
EnSF
& $2.75 \pm 0.06$ & $11.02 \pm 1.13$
& $2.37 \pm 0.09$ & $9.61 \pm 0.88$ \\
DAISI
& $0.58 \pm 0.03$ & $6.21 \pm 0.13$
& $\underline{0.48 \pm 0.07}$ & $6.56 \pm 0.19$ \\
FlowDAS
& $0.81 \pm 0.20$ & $5.77 \pm 1.16$
& $1.55 \pm 0.17$ & $8.50 \pm 1.02$ \\
ForcingDAS-AR
& $3.08 \pm 0.11$ & $11.35 \pm 1.14$
& $3.29 \pm 0.13$ & $11.98 \pm 1.11$ \\
SDA (filtering)
& $\underline{0.32 \pm 0.03}$ & $\underline{5.74 \pm 0.19}$
& $1.84 \pm 0.09$ & $8.07 \pm 0.09$ \\

\midrule
ForcingDAS-Rolling
& $0.45 \pm 0.04$ & $6.20 \pm 0.59$
& $0.58 \pm 0.05$ & $\underline{6.53 \pm 0.62}$ \\
RDA
& $\mathbf{0.29 \pm 0.06}$ & $\mathbf{5.69 \pm 0.20}$
& $\mathbf{0.33 \pm 0.04}$ & $\mathbf{6.19 \pm 0.27}$ \\
\bottomrule
\end{tabular*}
\end{table}

\begin{figure*}[t]
\centering

\begin{minipage}[c]{0.39\textwidth}
\centering
\captionsetup{skip=2pt}

\begin{subfigure}[c]{\linewidth}
    \centering
    \includegraphics[width=\linewidth]{
        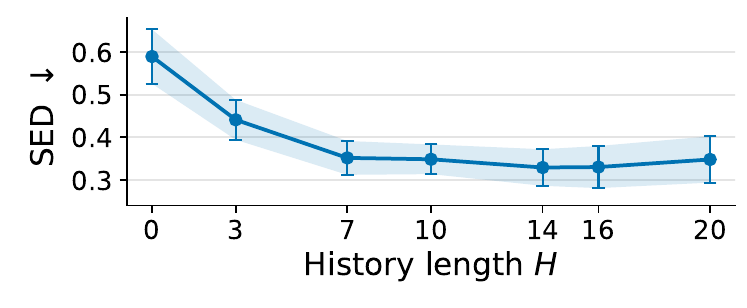
    }
    \caption{History-length ablation.}
    \label{fig:l63-history-ablation}
\end{subfigure}

\vspace{0.2em}

\begin{subfigure}[c]{\linewidth}
    \centering
    \includegraphics[width=\linewidth]{
        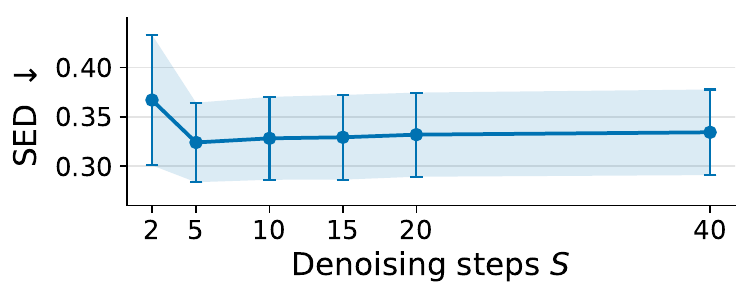
    }
    \caption{Denoising-step ablation.}
    \label{fig:l63-steps-ablation}
\end{subfigure}

\vspace{0.2em}

\begin{subfigure}[c]{\linewidth}
    \centering
    \includegraphics[width=\linewidth]{
        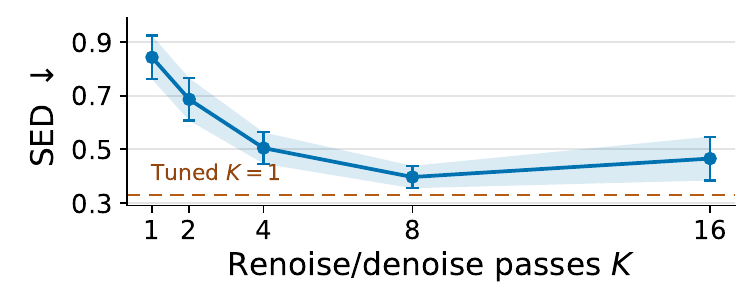
    }
    \caption{Renoise/denoise refinement.}
    \label{fig:l63-refinement-ablation}
\end{subfigure}
\end{minipage}
\hfill
\begin{subfigure}[c]{0.58\textwidth}
    \centering
    \captionsetup{skip=2pt}
    \includegraphics[width=\linewidth]{
        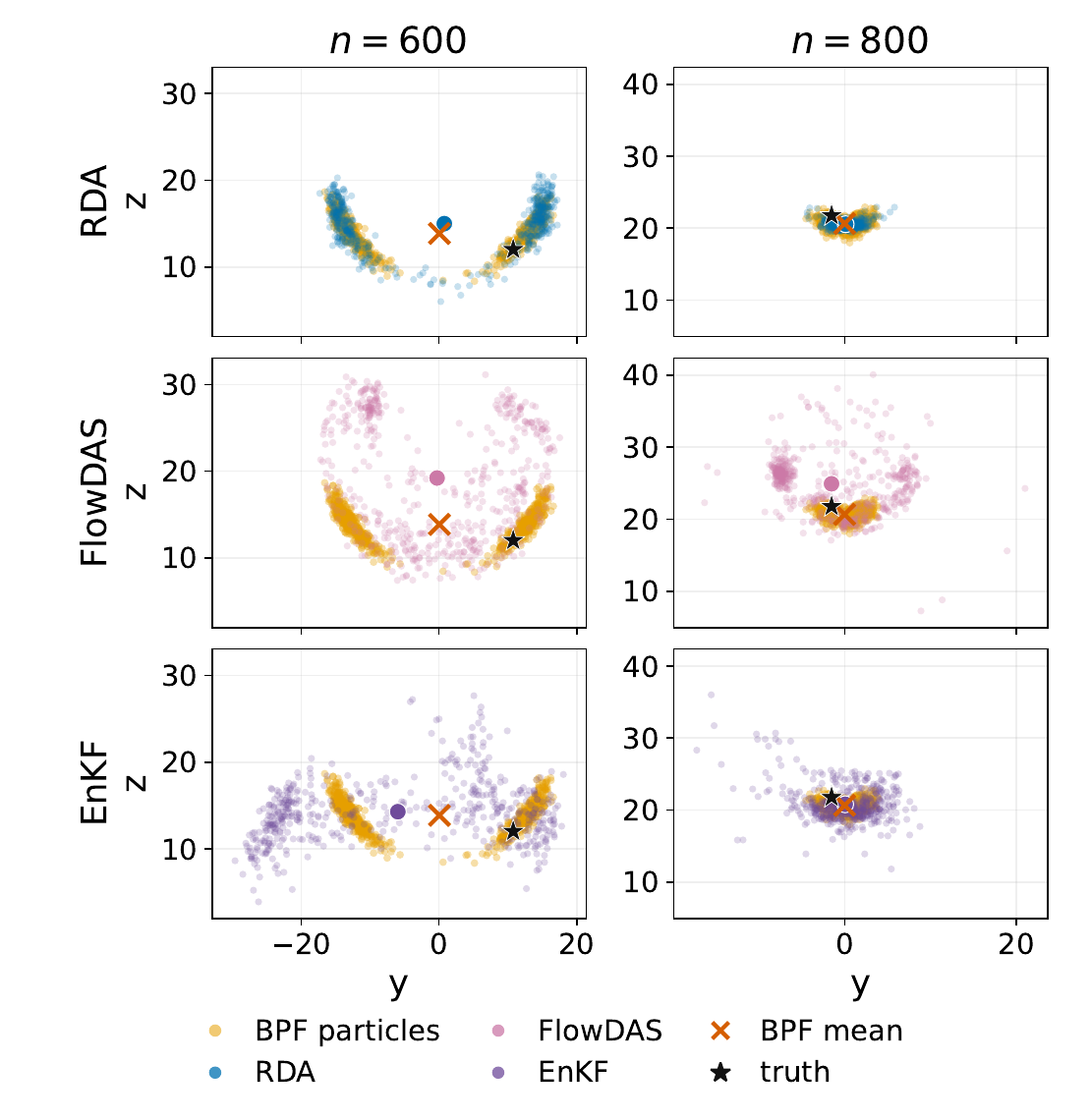
    }
    \caption{Posterior comparison against the BPF reference.}
    \label{fig:l63-sqobs-s6-posterior}
\end{subfigure}

\caption{
Lorenz--63 results with low-frequency squared observations (stride $=6$).
\textbf{(a)} Effect of history length.
\textbf{(b)} Effect of denoising steps with $H=14$.
\textbf{(c)} Effect of renoise/denoise passes $K$ with $H=14$ and unit guidance strength; the dashed line is the tuned $K=1$ result.
Ablation curves show mean SED $\pm$ one standard deviation over nine held-out trajectories.
\textbf{(d)} Posterior ensembles for RDA ($H=14$), FlowDAS, and EnKF
on sample 4 at $n=600,800$, compared with BPF particles in the
$(y,z)$ projection. Orange crosses mark BPF means; black stars mark
the true states.
}
\label{fig:l63-history-and-posterior}
\end{figure*}

Table~\ref{tab:l63_sqobs} summarizes the filtering results under both observation frequencies.
RDA achieves the lowest mean SED and ES in both observation settings, combining accurate state estimation with close agreement to the reference posterior. ForcingDAS-Rolling also consistently outperforms ForcingDAS-AR, supporting the effectiveness of our rolling filtering construction across different diffusion priors. Figure~\ref{fig:l63-sqobs-s6-posterior} visualizes representative filtering posteriors for the low-frequency squared-observation case. Each row compares one method against the BPF reference posterior in the $(y,z)$ projection at two time points. RDA tracks the BPF support more closely than FlowDAS and EnKF, consistent with the lower SED in Table~\ref{tab:l63_sqobs}.

\paragraph{Effect of history length.}
Our filtering interpretation motivates retaining recent observations: Lemma~\ref{lem:observation-window-approximation} (Appendix~\ref{app:observation-truncation}) bounds the error from truncating the observation history by a quantity that decreases with $H$ under strong mixing. Consistent with this motivation, increasing history substantially improves posterior approximation, with diminishing gains as the history length increases.

\vspace{-5pt}

\paragraph{Number of denoising steps}
We examine whether rolling filtering requires a large number of denoising steps by varying it for evaluation. SED and ES improve when increasing the number of denoising steps from $2$ to $5$.
Metrics change little between $5$ and $40$ denoising steps, whereas evaluation time increases substantially. Thus, a few denoising steps suffice for accurate filtering.

\vspace{-5pt}
\paragraph{Number of renoise/denoise cycles.}
With MMPS guidance strength fixed to one, increasing $K$ from $1$ to $8$ reduces mean SED and ES, while both increase at $K=16$.
The tuned $K=1$ configuration achieves lower mean SED and ES than all unit-guidance settings, without extra passes.

\label{others}

\subsection{Surface Quasi-Geostrophic (SQG) System}

Next, we evaluate DA on a two-layer surface quasi-geostrophic (SQG) system with two channels on a $64\times64$ grid over 100 time steps with 3-hour intervals. We consider three observation settings used in \cite{andrae2025daisi}: The \emph{sparse} setting observes $5\%$ of spatial locations using $h(x)=x$ with $\sigma_{\mathrm{obs}}=1$. The \emph{multimodal} setting observes $25\%$ using $h(x)=(x/7)^2$ with $\sigma_{\mathrm{obs}}=1$, while the \emph{saturating} setting observes $25\%$ using $h(x)=\arctan(x)$ with $\sigma_{\mathrm{obs}}=0.01$. In each setting, $\sigma_{\mathrm{obs}}$ is the standard deviation of Gaussian noise added after applying $h$. \rev{These operators follow established benchmarks~\citep{liang2025ensemble,andrae2025daisi} and test distinct challenges: the squared operator removes sign information and can induce multimodal posteriors, while the arctangent saturates at large amplitudes, making large-magnitude states hard to recover.} All methods use $20$ ensemble members and the same observation masks and noisy observations. We evaluate $10$ held-out trajectories of $100$ assimilation steps each, computing metrics over the final $20$ steps. We report root mean squared error (RMSE) and continuous ranked probability score (CRPS) in physical units. We refer the readers to Appendix~\ref{app:sqg} for exact details on DA setup, baselines, initialization and hyperparameter tuning.

\begin{table*}[ht]
\centering
\caption{CRPS on ten held-out SQG trajectories, averaged over the final
$20$ assimilation steps. All methods use $20$ ensemble members and assimilate
the same saved observations. Metrics are reported in physical units. The best
result for each setting is shown in bold and the second best is underlined.}
\setlength{\tabcolsep}{2.5pt}
\renewcommand{\arraystretch}{1.15}
\resizebox{\textwidth}{!}{%
\begin{tabular}{lcccccccccc}
\toprule
\textbf{Setting}
& \shortstack{\textbf{RDA}\\\textbf{(ours)}}
& \textbf{LETKF}
& \shortstack{\textbf{SDA}\\\textbf{(filtering)}}
& \textbf{EnSF}
& \rev{\textbf{EnFF-F2P}}
& \textbf{FA-APF}
& \textbf{DAISI}
& \textbf{FlowDAS}
& \shortstack{\textbf{ForcingDAS}\\\textbf{AR}}
& \shortstack{\textbf{ForcingDAS}\\\textbf{Rolling}} \\
\midrule
\texttt{Sparse}
& $\mathbf{1.60\pm0.18}$
& $2.18\pm0.31$
& $1.93\pm0.17$
& $4.45\pm0.52$
& \rev{$3.01\pm0.30$}
& $4.29\pm0.31$
& $\underline{1.64\pm0.17}$
& $3.35\pm0.37$
& $2.40\pm0.22$
& $2.29\pm0.30$ \\

\texttt{Multimodal}
& $\mathbf{1.61\pm0.20}$
& $3.07\pm0.70$
& $3.56\pm0.30$
& $5.82\pm0.83$
& \rev{$4.05\pm0.28$}
& $5.13\pm0.48$
& $\underline{1.69\pm0.21}$
& $4.47\pm0.36$
& $2.48\pm0.19$
& $2.23\pm0.31$ \\

\texttt{Saturating}
& $\mathbf{1.02\pm0.14}$
& $5.23\pm0.21$
& $3.72\pm0.26$
& $\underline{1.35\pm0.17}$
& \rev{$2.76\pm0.36$}
& $3.46\pm0.46$
& $1.57\pm0.14$
& $4.19\pm0.54$
& $2.11\pm0.14$
& $1.95\pm0.18$ \\
\bottomrule
\end{tabular}%
}
\label{tab:sqg-heldout-crps_1}
\end{table*}

\begin{figure}[t]
    \centering
    \includegraphics[width=\textwidth]
    {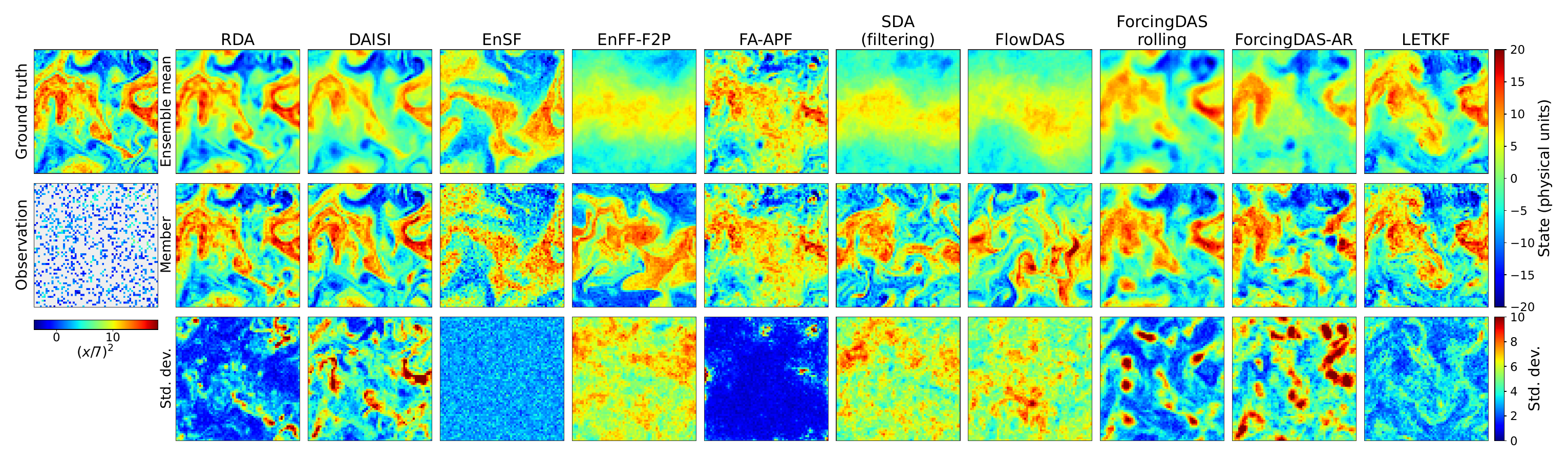}
    \caption{Qualitative comparison for the multimodal SQG experiment on a held-out trajectory at the final assimilation time.}
    \label{fig:sqg-multimodal-qualitative}
\end{figure}

Table~\ref{tab:sqg-heldout-crps_1} reports CRPS across the three SQG observation settings. RDA achieves the lowest CRPS in all three settings. Its advantage is most pronounced under saturating observations, while it remains the strongest and achieves lower CRPS than the best-performing baseline DAISI under sparse and multimodal observations. Figure~\ref{fig:sqg-multimodal-qualitative} provides a qualitative comparison of ensemble means, individual samples, and ensemble standard deviations under multimodal observations.
Together, these results demonstrate RDA's effectiveness across distinct observation challenges, including spatial sparsity, sign ambiguity, and saturation. ForcingDAS-Rolling improves upon ForcingDAS-AR in all three settings, supporting the benefit of RDA's DA framework. RDA combines this accuracy with substantial computational savings, achieving approximately $3.9$--$5.6\times$ speedups over DAISI and $37$--$53\times$ speedups over FlowDAS across the three observation settings (Table~\ref{tab:sqg-heldout-wallclock}\rev{; see Table~\ref{tab:sqg-profiling} for NFE and FLOP counts}).

\subsection{ERA5}

In our final experiment, we evaluate RDA on online filtering at atmospheric scale (e.g., DiffDA~\citep{huang2024diffda}), showing that it outperforms existing baselines at this scale and is competitive with APPA's smoothing results.
We use six-hourly fields on a $121\times240$ latitude--longitude grid with 71 channels.
Assimilation uses synthetic noisy observations with spatial coverage based on weather station locations and satellite scans.
Following APPA~\citep{andry2025appa}, we perform diffusion-based assimilation in an autoencoder's latent space.
We evaluate ten-member ensembles on four held-out trajectories of 96 snapshots from 2021.
See Appendix~\ref{app:era5} for details.

\begin{figure}[t]
    \centering
    \includegraphics[width=0.9\textwidth]{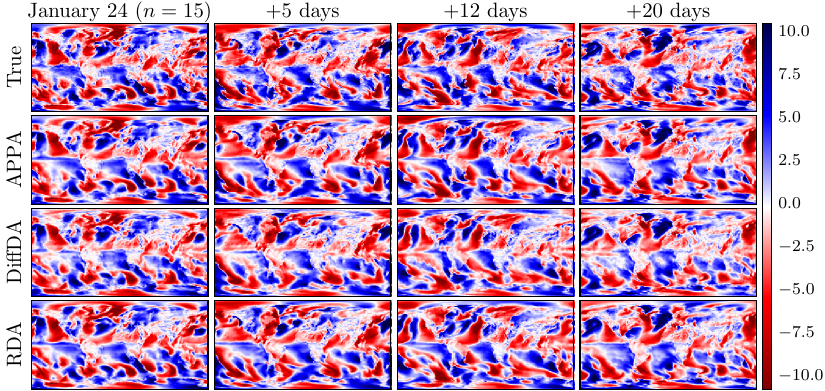}
    \includegraphics[width=0.9\textwidth]{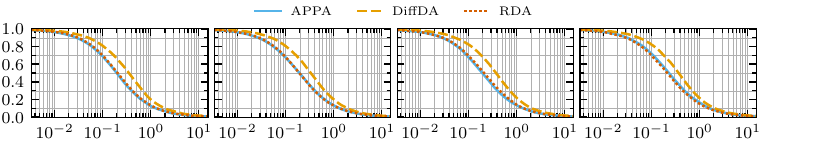}
    \caption{\rev{RDA snapshots of 10 m V-wind [m/s] (top figure) and absolute relative error as a CCDF ($1 - \mathrm{CDF}$, lower is better) over the set of pixels (bottom figure).}}
    \label{fig:era5:vwind}
\end{figure}

APPA provides a strong smoothing reference, reconstructing trajectories using observations in the full assimilation window.
Adapting this trajectory-level procedure to online filtering has challenges:
a straightforward adaptation repeatedly runs full-trajectory denoising whenever new observations are collected, but this incurs quadratic computational complexity with respect to trajectory length.
On the other hand, algorithms developed for filtering (DiffDA and RDA) enable incremental assimilation of observations over time.

\rev{To compare these assimilation approaches, Table~\ref{tab:era5:metrics1} reports reconstruction accuracy after the last assimilation step.}
\rev{Here, RDA improves the RMSE and CRPS of APPA by 5--10\%.} \rev{RDA also substantially outperforms the online filter DiffDA, with CRPS about 40--70\% lower across variables.}

\rev{In Figure~\ref{fig:era5:vwind}, we also compare the distribution of relative absolute errors over the set of pixels of the methods using the complementary CDF (CCDF). The distributions of APPA and RDA are nearly identical for each time displayed, showing that RDA is competitive with this offline smoother even at intermediate times (see Table~\ref{tab:era5:metrics} for trajectory-averaged results).
At the last time step, RDA demonstrates its advantage over APPA for filtering, as RDA has the lowest CCDF, and therefore the lowest error.}
\rev{These results demonstrate that RDA enables online filtering at atmospheric scale, delivering analyses sequentially while improving the final-state accuracy of an offline smoother.}

\begin{table*}[t]
\centering
\caption{\rev{End-of-trajectory ERA5 results with ten ensemble members on four held-out
96-snapshot trajectories. We report mean $\pm$ standard deviation
across trajectories.
APPA performs smoothing, and DiffDA and RDA perform
filtering.}}
\footnotesize
\setlength{\tabcolsep}{3pt}
\renewcommand{\arraystretch}{1.15}
\color{blue} 
\resizebox{\textwidth}{!}{%
\begin{tabular}{lcccccccc}
\toprule
& \multicolumn{2}{c}{10 m U-wind [m/s]}
& \multicolumn{2}{c}{10 m V-wind [m/s]}
& \multicolumn{2}{c}{2 m temperature [K]}
& \multicolumn{2}{c}{850 hPa temperature [K]} \\
\cmidrule(lr){2-3}\cmidrule(lr){4-5}
\cmidrule(lr){6-7}\cmidrule(lr){8-9}
Method & RMSE & CRPS & RMSE & CRPS & RMSE & CRPS & RMSE & CRPS \\
\midrule

Climatology & 4.05$\pm$0.06 & 1.99$\pm$0.05 & 4.05$\pm$0.32 & 2.00$\pm$0.17 & 3.31$\pm$0.37 & 1.47$\pm$0.14 & 3.97$\pm$0.43 & 2.00$\pm$0.19 \\
APPA forecast & 4.12$\pm$0.12 & 2.02$\pm$0.06 & 4.19$\pm$0.33 & 2.04$\pm$0.19 & 3.44$\pm$0.51 & 1.51$\pm$0.19 & 4.10$\pm$0.49 & 2.07$\pm$0.22 \\
RDA forecast & 4.09$\pm$0.15 & 1.95$\pm$0.05 & 4.01$\pm$0.19 & 1.92$\pm$0.09 & 3.82$\pm$0.42 & 1.69$\pm$0.18 & 4.23$\pm$0.50 & 2.06$\pm$0.21 \\
APPA & \underline{1.59$\pm$0.20} & \underline{0.70$\pm$0.07} & \underline{1.49$\pm$0.09} & \underline{0.67$\pm$0.04} & \underline{1.30$\pm$0.25} & \underline{0.60$\pm$0.08} & \underline{1.38$\pm$0.06} & \underline{0.69$\pm$0.02} \\
DiffDA & 2.35$\pm$0.18 & 1.06$\pm$0.08 & 2.34$\pm$0.27 & 1.06$\pm$0.10 & 3.20$\pm$0.12 & 1.40$\pm$0.09 & 3.89$\pm$0.31 & 1.94$\pm$0.20 \\
RDA & \textbf{1.42$\pm$0.17} & \textbf{0.62$\pm$0.05} & \textbf{1.39$\pm$0.18} & \textbf{0.61$\pm$0.06} & \textbf{1.20$\pm$0.12} & \textbf{0.57$\pm$0.06} & \textbf{1.26$\pm$0.12} & \textbf{0.62$\pm$0.05} \\
\bottomrule
\end{tabular}%
}

\label{tab:era5:metrics1}
\end{table*}

\section{Conclusion}
We introduced Rolling Diffusion Data Assimilation (RDA), which guides rolling diffusion forecasting models with observations at each step, requiring fewer function evaluations compared to SDA while supporting indefinite roll-out. Editable history blocks allow recent states to be revised as new observations arrive.
Under the strong mixing assumption, our idealized analysis gives an exponentially decreasing bound in $H$ on the observation-truncation error. Experiments on L63, SQG, and ERA5 demonstrate that RDA matches or outperforms classical and ML-based filters. Current limitations include (1) the need to train a dedicated forecaster rather than reuse an external model, e.g., GenCast; (2) difficulty of tuning the history/window lengths \rev{and the history re-noising level, which are fixed during training and trade accuracy against computational cost}. ForcingDAS-Rolling partly resolves the latter at the cost of lower accuracy. We leave these to future work.

\clearpage
\section*{AI Use Statement}

In this work, we used generative AI tools for implementing methods, assisting with the writing of mathematical proofs, and providing feedback on the methodology and experiments.

We have not used generative AI tools for proposing hypotheses or developing the core conceptual ideas, and the use of generative AI tools for generating synthetic datasets, providing translations, or reformatting datasets is not applicable to this work.

Additionally, we used generative AI tools for assisting with figure creation, supporting the writing process, and helping to identify relevant literature. We have reviewed all AI-assisted work. LLM-generated code was verified and tested extensively by the authors, and AI-assisted mathematical claims and arguments were carefully checked through proofreading and consultation of the original sources. 

We take responsibility for the final content of this work, including text, claims or artifacts produced with the aid of generative AI.

\section*{Acknowledgements}
WC acknowledges support from ESA (Clev2er: CRISTAL LEVel-2 procEssor prototype and R\&D).
TT and BW acknowledge support from NSF grants DMS-2208361, DMS-2219956, DMS-2436344, and DMS-2608502, and DOE grants DE-SC0023490, DE-SC0025589, and DE-SC0025801.
HZ was partially supported by the U.S. DOE, Office of Science, Office of Advanced Scientific Computing Research, and by the Scientific Discovery through Advanced Computing (SciDAC) Program through the FASTMath Institute. We gratefully acknowledge the computing resources provided on Swing, a high-performance computing cluster operated by the Laboratory Computing Resource Center at Argonne National Laboratory.

\bibliography{iclr2027_conference}
\bibliographystyle{iclr2027_conference}

\appendix

\section{Details on variance-preserving diffusion models}\label{app:vp-diffusion}

The main body introduces diffusion models using the variance-exploding (VE) formulation. The rolling diffusion priors used in our experiments instead employ a variance-preserving (VP) parameterization. This choice changes the perturbation kernel and reverse update, but not the proposed data assimilation construction.

Let $\boldsymbol{x}_{\mathrm{clean}}\in\mathbb{R}^{D}$ denote a clean sample. At diffusion time $t\in[0,1]$, the VP perturbation process is defined by
\begin{equation}
    \boldsymbol{x}(t)
    =
    \alpha(t)\boldsymbol{x}_{\mathrm{clean}}
    +
    \sigma(t)\boldsymbol{\epsilon},
    \qquad
    \boldsymbol{\epsilon}
    \sim
    \mathcal{N}(\boldsymbol{0},\boldsymbol{I}_{D}),
    \label{eq:app-vp-perturbation}
\end{equation}
or, equivalently,
\begin{equation}
    p\bigl(\boldsymbol{x}(t)\mid\boldsymbol{x}_{\mathrm{clean}}\bigr)
    =
    \mathcal{N}
    \left(
        \boldsymbol{x}(t)
        \mid
        \alpha(t)\boldsymbol{x}_{\mathrm{clean}},
        \sigma(t)^2\boldsymbol{I}_{D}
    \right).
    \label{eq:app-vp-kernel}
\end{equation}
Our implementation uses
\begin{equation}
    \alpha(t)
    =
    \cos^2
    \left(
        t\,\arccos\sqrt{\eta}
    \right),
    \qquad
    \sigma(t)^2
    =
    1-\alpha(t)^2+\eta^2,
    \qquad
    \eta=10^{-3}.
    \label{eq:app-vp-schedule}
\end{equation}
Here $\alpha(t)$ denotes the direct signal coefficient multiplying the clean sample, rather than the cumulative variance coefficient $\bar{\alpha}(t)$ commonly used in DDPM~\citep{ho2020denoising} notation.

The small constant $\eta$ avoids singular behavior at the endpoints. In particular, $\alpha(0)=1$ and $\sigma(0)=\eta$, so $\boldsymbol{x}(t=0)=
\boldsymbol{x}_{\mathrm{clean}}+\eta\boldsymbol{\epsilon}$
is approximately clean, while $\alpha(1)=\eta$ and $\sigma(1)=1$, so the terminal distribution is approximately standard Gaussian.

The conditional score of the perturbation kernel is:
\begin{equation}
    \nabla_{\boldsymbol{x}(t)}
    \log
    p\bigl(\boldsymbol{x}(t)\mid\boldsymbol{x}_{\mathrm{clean}}\bigr)
    =
    -
    \frac{
        \boldsymbol{x}(t)-\alpha(t)\boldsymbol{x}_{\mathrm{clean}}
    }{
        \sigma(t)^2
    }
    =
    -
    \frac{\boldsymbol{\epsilon}}{\sigma(t)}.
    \label{eq:app-vp-conditional-score}
\end{equation}
We used the noise-prediction parameterization $\boldsymbol{\epsilon}_{\theta}(\boldsymbol{x}(t),t)$. Its score-equivalent parameterization is
\begin{equation}
    \boldsymbol{s}_{\theta}
    \bigl(\boldsymbol{x}(t),t\bigr)
    =
    -
    \frac{
        \boldsymbol{\epsilon}_{\theta}
        \bigl(\boldsymbol{x}(t),t\bigr)
    }{
        \sigma(t)
    },
    \label{eq:app-vp-score-equivalence}
\end{equation}
where $\boldsymbol{s}_{\theta}$ approximates the score of the noisy marginal distribution $p_t(\boldsymbol{x}(t))$.

During startup, negative-time state slots are initialized as padding copies of the initial-state sample. In the practical algorithm, $y_{n-H:n}$ denotes only available observations with indices between $\max(1,n-H)$ and $n$. Unavailable observations contribute no likelihood factor.
\begin{algorithm}[H]
\caption{Rolling Diffusion Data Assimilation (RDA) with editable history}
\label{alg:rda}
\begin{algorithmic}[1]
\Require Score network $s_\theta$; reverse-SDE coefficients $f(t),g(t)$; noise schedule $\sigma_0(t)<\cdots<\sigma_W(t)$; window/history sizes $W,H$; denoising steps $S$; renoise/denoise steps $K$; ensemble size $J$; observations $(y_1, y_2, \ldots)$; guidance strength $\lambda$; initial ensemble $\{x_0^{(j)}\}_{j=1}^J$
\Statex
\For{$j=1,\dots,J$ \textbf{in parallel}} \Comment{initialize window}
    \State Build window $\widetilde X_0^{\prime(j)}(1)$ by staircase-noising $H{+}1{+}W$ copies of $x_0^{(j)}$, i.e.,
    \Statex $\widetilde X_0^{\prime(j)}(1) := (x_{-H:0}^{(j), \sigma_0}(1), x_1^{(j), \sigma_1}(1), \ldots, x_W^{(j), \sigma_W}(1))$, where $x_w^{(j), \sigma_w}(1) \stackrel{\text{i.i.d.}}{\sim} \mathcal{N}(x_0^{(j)}, \sigma_w^2(1) I)$
\EndFor
\For{$n=0,1,2,\dots$} \Comment{main assimilation loop}
    \For{$j=1,\dots,J$ \textbf{in parallel}}
        \For{$k=1,\dots,K$}
            \State $\widetilde X_n^{\prime(j)}(0) \leftarrow \textsc{Denoise}\big(\widetilde X_n^{\prime(j)}(1), y_{n-H:n}, f(t), g(t), s_\theta, S, \lambda\big)$
            \State $\widetilde X_n^{\prime(j)}(1) \leftarrow \textsc{Renoise}\big(\widetilde X_n^{\prime(j)}(0), \sigma_{0:W}(0), \sigma_{0:W}(1)\big)$
        \EndFor
        \State $\big(\widehat x_n^{(j)},\ \widetilde X_{n+1}^{\prime(j)}(1)\big) \gets \textsc{Rollout}\big(\widetilde X_n^{\prime(j)}(0)\big)$
    \EndFor
    \State \textbf{output} ensemble $\{\widehat x_n^{(j)}\}_{j=1}^{J}$
\EndFor
\end{algorithmic}
\end{algorithm}

\begin{algorithm}[H]
\caption{Re-noising and de-noising window \rev{(VE form; see Appendix~\ref{app:rolling-vp} for the VP version)}}
\label{alg:renoise-denoise}
\begin{algorithmic}[1]

\Procedure{Renoise}{$\widetilde X_n'(0), \sigma_{0:W}(0), \sigma_{0:W}(1)$}
    \State $v_0 \gets \sigma_0^2(1)$
        \Comment{history and current frames}
    \State $v_w \gets \sigma_w^2(1)-\sigma_w^2(0),
        \quad w=1,\ldots,W$
        \Comment{future frames: add only the missing variance}
    \State Sample $\varepsilon \sim \mathcal{N}\!\Big(
        0,\operatorname{diag}\!\big(
        \underbrace{v_0 I,\ldots,v_0 I}_{H+1\text{ blocks}},
        v_1 I,\ldots,v_W I
        \big)\Big)$
    \State $\widetilde X_n'(1)
        \gets \widetilde X_n'(0)+\varepsilon$
    \State \textbf{return} $\widetilde X_n'(1)$
\EndProcedure

\Statex

\Procedure{Denoise}{$\widetilde X_n'(1), y_{n-H:n}, f(t), g(t), s_\theta, S, \lambda$}
    \Statex \hspace{\algorithmicindent}
        \emph{(Use the equal partition
        $1=t_0>\cdots>t_S=t_{\min}\approx0$,
        with $\Delta t=(1-t_{\min})/S$.)}

    \For{$s=0,\ldots,S-1$}
        \State $g_n \approx
            \nabla_{\widetilde X_n'(t_s)}
            \log p\big(y_{n-H:n}\mid\widetilde X_n'(t_s)\big)$
            \Comment{compute guidance term (DPS / MMPS)}

        \State $\tilde s_n
            \gets s_\theta\!\big(\widetilde X_n'(t_s),t_s\big)
            +\lambda g_n$
            \Comment{compute guided score}

        \State Sample $z\sim\mathcal{N}(0,I)$

        \State $\begin{aligned}
            \widetilde X_n'(t_{s+1})
            \gets{}& \widetilde X_n'(t_s)
            -\big[f(t_s)\widetilde X_n'(t_s)
            -g(t_s)^2\tilde s_n\big]\Delta t \\
            &+g(t_s)\sqrt{\Delta t}\,z
        \end{aligned}$
        \Comment{Guided reverse-diffusion update}
    \EndFor

    \State \textbf{return} $\widetilde X_n'(0)$
\EndProcedure

\end{algorithmic}
\end{algorithm}

\begin{algorithm}[H]
\caption{\textsc{Rollout}: commit the current frame and advance the window}
\label{alg:rollout}
\begin{algorithmic}[1]
\Procedure{Rollout}{$\widetilde X_n'(0)=(h_1,\dots,h_H,\, c,\, f_1,\dots,f_W)$}
    \Statex \hspace{\algorithmicindent}\emph{($h_i$: edited history \quad $c$: current clean frame \quad $f_w$: partially denoised future frames)}
    \State $\widehat x_n \gets c$ \Comment{commit current frame}
    \State $(h_1',\dots,h_H') \gets (h_2,\dots,h_H,\, c)$ \Comment{drop oldest; committed frame enters history}
    \State $h_i' \gets h_i' + \sigma_0(1)\,\varepsilon_i,\quad \varepsilon_i\sim\mathcal N(0,I),\quad i=1,\dots,H$ \Comment{re-noise history}
    \State $\varepsilon\sim\mathcal N(0,\sigma_{\max}^2 I)$ \Comment{sample fresh future frame}
    \State $\widetilde X_{n+1}'(1) \gets (h_1',\dots,h_H',\, f_1,\, f_2,\dots,f_W,\, \varepsilon)$ \Comment{$f_1$ becomes current}
    \State \textbf{return} $\widehat x_n,\ \widetilde X_{n+1}'(1)$
\EndProcedure
\end{algorithmic}
\end{algorithm}

\section{Solving inverse problems via guidance}\label{app:diffusion-inverse-problems}
An unconditional diffusion model generates samples from $p\bigl(\boldsymbol{x}_{\mathrm{clean}}\bigr)$. Given an observation $\boldsymbol{y}$, inverse-problem guidance instead seeks samples from $p\bigl(\boldsymbol{x}_{\mathrm{clean}}\mid\boldsymbol{y}\bigr)$. By Bayes' rule, the posterior score at diffusion time $t$ decomposes as
\begin{equation}
    \nabla_{\boldsymbol{x}(t)}
    \log p_t\bigl(\boldsymbol{x}(t)\mid\boldsymbol{y}\bigr)
    =
    \nabla_{\boldsymbol{x}(t)}
    \log p_t\bigl(\boldsymbol{x}(t)\bigr)
    +
    \nabla_{\boldsymbol{x}(t)}
    \log p\bigl(\boldsymbol{y}\mid\boldsymbol{x}(t)\bigr).
    \label{eq:app-posterior-score-decomposition}
\end{equation}
The first term is supplied by the unconditional diffusion model. The remaining task is to approximate the likelihood score
$\nabla_{\boldsymbol{x}(t)}
\log p(\boldsymbol{y}\mid\boldsymbol{x}(t))$.
Suppose that the observation model is
$p(\boldsymbol{y}\mid\boldsymbol{x}_{\mathrm{clean}})
=
\mathcal{N}
\left(
    \boldsymbol{y}
    \mid
    \mathcal{H}(\boldsymbol{x}_{\mathrm{clean}}),
    \boldsymbol{\Sigma}_{y}
\right),$
where $\mathcal{H}$ is a differentiable observation operator. Since this likelihood is defined on the clean state, its value at diffusion time $t$ requires marginalizing over the unknown clean state:
$p(\boldsymbol{y}\mid\boldsymbol{x}(t))
=
\int
p(\boldsymbol{y}\mid\boldsymbol{x}_{\mathrm{clean}})
p(\boldsymbol{x}_{\mathrm{clean}}\mid\boldsymbol{x}(t))
\,\mathrm{d}\boldsymbol{x}_{\mathrm{clean}}.$
\label{eq:diffusion-marginal-likelihood}
This integral is generally intractable.

\subsection{Diffusion Posterior Sampling (DPS)}
Diffusion posterior sampling (DPS) approximates $p(\boldsymbol{x}_{\mathrm{clean}}\mid\boldsymbol{x}(t))$ by a point mass at its conditional mean. Using Tweedie's formula, this clean estimate is
\begin{equation}
    \widehat{\boldsymbol{x}}(\boldsymbol{x}(t))
    :=
    \mathbb{E}[\boldsymbol{x}_{\mathrm{clean}}\mid\boldsymbol{x}(t)]
    \approx
    \frac{
        \boldsymbol{x}(t)
        +
        \sigma(t)^2
        \boldsymbol{s}_{\theta}(\boldsymbol{x}(t),t)
    }{\alpha(t)}
    =
    \frac{
        \boldsymbol{x}(t)
        -
        \sigma(t)
        \boldsymbol{\epsilon}_{\theta}(\boldsymbol{x}(t),t)
    }{\alpha(t)}.
    \label{eq:tweedie-clean-estimate}
\end{equation}
DPS therefore uses the approximation
\begin{equation}
    p(\boldsymbol{y}\mid\boldsymbol{x}(t))
    \approx
    \mathcal{N}
    \left(
        \boldsymbol{y}
        \mid
        \mathcal{H}
        \left(
            \widehat{\boldsymbol{x}}(\boldsymbol{x}(t))
        \right),
        \boldsymbol{\Sigma}_{y}
    \right),
    \label{eq:dps-likelihood}
\end{equation}
whose gradient with respect to $\boldsymbol{x}(t)$ provides the likelihood guidance~\cite{chung2022diffusion}.

\subsection{Moment-matching Posterior Sampling (MMPS)}

MMPS extends DPS by approximating the clean-state conditional as
\begin{equation}
    p\bigl(\boldsymbol{x}_{\mathrm{clean}}\mid\boldsymbol{x}(t)\bigr)
    \approx
    \mathcal{N}
    \big(\boldsymbol{x}_{\mathrm{clean}}
    \mid 
        \widehat{\boldsymbol{x}}_t,
        \widehat{\boldsymbol{\Sigma}}_t
    \big),
    \qquad
    \widehat{\boldsymbol{\Sigma}}_t
    =
    \frac{\sigma(t)^2}{\alpha(t)}
    \nabla_{\boldsymbol{x}(t)}^\top
    \widehat{\boldsymbol{x}}_t,
    \label{eq:mmps-conditional}
\end{equation}
where
$\widehat{\boldsymbol{x}}_t
=\widehat{\boldsymbol{x}}(\boldsymbol{x}(t))$
is the Tweedie estimate defined above~\cite{rozet2024learning}. The likelihood
score is then approximated by
\begin{equation}
\begin{aligned}
    \nabla_{\boldsymbol{x}(t)}
    \log p\bigl(\boldsymbol{y}\mid\boldsymbol{x}(t)\bigr)
    \approx{}&
    \Big(\nabla_{\boldsymbol{x}(t)}^\top\widehat{\boldsymbol{x}}_t\Big)
    \boldsymbol{H}_t^\top
    \left(
        \boldsymbol{\Sigma}_y
        +
        \boldsymbol{H}_t
        \widehat{\boldsymbol{\Sigma}}_t
        \boldsymbol{H}_t^\top
    \right)^{-1}   
    \left(
        \boldsymbol{y}
        -
        \mathcal{H}(\widehat{\boldsymbol{x}}_t)
    \right),
    \label{eq:mmps-guidance}
\end{aligned}
\end{equation}
where
$\boldsymbol{H}_t
=
\left.
\nabla_{\boldsymbol{x}}\mathcal{H}(\boldsymbol{x})
\right|_{\boldsymbol{x}=\widehat{\boldsymbol{x}}_t}$.
The expression is exact under the Gaussian approximation when $\mathcal{H}$ is linear.

\paragraph{Guidance stabilization.}
Where enabled, we stabilize the MMPS guidance correction in the parameterization used by each sampler. Let $\boldsymbol{u}_t$ denote that correction, before multiplication by the guidance strength. We first apply an isotropic Fourier low-pass filter $\mathcal{L}_{\rho(t)}$ over the spatial dimensions, independently for each state channel and frame. The cutoff $\rho(t)$ may be fixed or vary over denoising steps. The cutoff is a fraction of the maximum spatial radial frequency:
$\mathcal{L}_{\rho}$ retains Fourier modes with radial frequency at most $\rho$ times that maximum. In Table~\ref{tab:sqg-baseline-hparams}, ``first $\to$ last'' gives the cutoff at the first and last denoising steps; equal values indicate a constant cutoff.
We then cap the RMS of the filtered correction separately for each ensemble member:
\begin{equation}
\widetilde{\boldsymbol{u}}_t
=
\mathcal{L}_{\rho(t)}(\boldsymbol{u}_t)
\min\left\{
1,\,
\frac{c}{
\operatorname{RMS}\!\left(
\mathcal{L}_{\rho(t)}(\boldsymbol{u}_t)
\right)}
\right\}.
\end{equation}
The sampler applies its guidance strength to
$\widetilde{\boldsymbol{u}}_t$. Neither operation changes the
observations. Filtering and clipping can each be disabled; their
thresholds are method-specific because the samplers represent
$\boldsymbol{u}_t$ in different units.

\subsection{Monte Carlo Guidance}
Monte Carlo guidance instead approximates the marginal likelihood using samples
$\boldsymbol{x}_{\mathrm{clean}}^{(m)}
\sim p(\boldsymbol{x}_{\mathrm{clean}}\mid\boldsymbol{x}(t))$:
\begin{equation}
    p\bigl(\boldsymbol{y}\mid\boldsymbol{x}(t)\bigr)
    \approx
    \frac{1}{M}
    \sum_{m=1}^{M}
    p\bigl(\boldsymbol{y}\mid\boldsymbol{x}_{\mathrm{clean}}^{(m)}\bigr).
    \label{eq:mc-likelihood}
\end{equation}

The likelihood guidance is obtained by differentiating the logarithm of this Monte Carlo estimate with respect to $\boldsymbol{x}(t)$. The approximation becomes exact as $M\rightarrow\infty$ under exact conditional sampling.

\section{Details on rolling diffusion}
\label{app:rolling-vp}

As mentioned, the main text presents rolling diffusion using a variance-exploding process. Here we describe the variance-preserving formulation in the case of rolling diffusion.
Let $\boldsymbol{X}_n =(\boldsymbol{x}_n,\ldots,\boldsymbol{x}_{n+W})$ denote a window of $W+1$ consecutive clean states, consisting of one current frame and $W$ future frames. Rolling diffusion associates each frame with a local diffusion time $\boldsymbol{\tau}(t)=(\tau_0(t),\ldots,\tau_W(t))$, where $t$ denotes the global progress of a denoising pass.

For the standard rolling construction, the frame-specific VP coefficients are
obtained by evaluating the scalar VP schedule at progressively increasing
times:
\begin{equation}
    \alpha_w^{\mathrm{roll}}(t)
    =
    \alpha\left(\frac{w+t}{W+1}\right),
    \qquad
    \sigma_w^{\mathrm{roll}}(t)
    =
    \sigma\left(\frac{w+t}{W+1}\right),
    \qquad
    w=0,\ldots,W.
    \label{eq:app-vp-rolling-coefficients}
\end{equation}
These coefficients satisfy
\begin{equation}
\begin{aligned}
    \alpha_0^{\mathrm{roll}}(0)&=\alpha(0),
    &\sigma_0^{\mathrm{roll}}(0)&=\sigma(0),\\
    \alpha_{W}^{\mathrm{roll}}(1)&=\alpha(1),
    &\sigma_{W}^{\mathrm{roll}}(1)&=\sigma(1),\\
    \alpha_{w+1}^{\mathrm{roll}}(0)&=\alpha_w^{\mathrm{roll}}(1),
    &\sigma_{w+1}^{\mathrm{roll}}(0)&=\sigma_w^{\mathrm{roll}}(1),
    \qquad w=0,\ldots,W-1.
\end{aligned}
\label{eq:app-vp-rolling-properties}
\end{equation}

Earlier frames are assigned smaller local times and therefore retain more signal, while later frames are assigned larger local times and remain closer to Gaussian. This is the VP counterpart of the staircase conditions in Equations~\ref{eq:sigma-properties}. The denoising, committing, shifting, and appending operations therefore remain the same as those described in Section~\ref{sec:rolling-prior}. Although the main text expresses reverse diffusion using the score $\boldsymbol{s}_\theta$, our implementation uses the equivalent noise-prediction parameterization $\boldsymbol{\epsilon}_\theta$ introduced in Appendix~\ref{app:vp-diffusion}.

{\color{blue}
\paragraph{Re-noising under VP diffusion.}
Algorithms~\ref{alg:renoise-denoise} and~\ref{alg:rollout} are written for the VE formulation. Under VP diffusion, re-noising must account for both signal scaling and the noise already present. For a frame at local diffusion time $a$, re-noising to time $b\geq a$ uses
\begin{equation}
    \boldsymbol{x}(b)
    =
    r\,\boldsymbol{x}(a)
    +
    \sqrt{\sigma(b)^2-r^2\sigma(a)^2}\,\boldsymbol{\epsilon},
    \qquad
    r=\frac{\alpha(b)}{\alpha(a)},
    \qquad
    \boldsymbol{\epsilon}\sim\mathcal{N}(\boldsymbol{0},\boldsymbol{I}_{d_x}),
    \label{eq:app-vp-renoise}
\end{equation}
where $\boldsymbol{\epsilon}$ is fresh noise independent of $\boldsymbol{x}(a)$. By~\eqref{eq:app-vp-rolling-coefficients}, history and current frames are re-noised from local time $0$ to $1/(W+1)$, and future frame $w$ from $w/(W+1)$ to $(w+1)/(W+1)$.
}

\paragraph{Training the rolling prior.}
For the editable-history model, we train on augmented clean windows
$\boldsymbol{X}_n'
=(\boldsymbol{x}_{n-H},\ldots,\boldsymbol{x}_{n+W})$
of length $H+W+1$. The history and current frames share the VP
coefficients $\alpha_0^{\mathrm{roll}}(t)$ and
$\sigma_0^{\mathrm{roll}}(t)$, while future frame
$\boldsymbol{x}_{n+w}$ uses
$\alpha_w^{\mathrm{roll}}(t)$ and
$\sigma_w^{\mathrm{roll}}(t)$ for $w=1,\ldots,W$.
Independent Gaussian noise is added to every frame. \rev{For Lorenz--63, training additionally mixes in an initialization noise profile (Appendix~\ref{app:lorenz63}).}

The network jointly predicts the noise across the complete window
and is trained with
\begin{equation}
    \mathcal{L}_{\mathrm{roll}}(\theta)
    =
    \mathbb{E}
    \left[
        \frac{1}{(H+W+1)d_x}
        \sum_{r=0}^{H+W}
        \left\|
            \boldsymbol{\epsilon}_{\theta}
            \bigl(\widetilde{\boldsymbol{X}}_n'(t),t\bigr)_r
            -
            \boldsymbol{\epsilon}_r
        \right\|_2^2
    \right].
    \label{eq:rolling-training-objective}
\end{equation}
Here, $r$ indexes positions in the augmented window, and the
expectation is over clean training windows, sampled diffusion
times, and Gaussian perturbations. Dependence on the frame-specific
noise levels is suppressed in the network notation.
Training uses no observations; these are introduced only during
guided sampling.

\section{Filtering Interpretation}
\label{sec:filtering-interpretation}
\label{app:filtering-interpretation}

We first show that repeated re-noising and denoising form a Markov chain that converges to the window posterior given recent observations. Lemma~\ref{lem:observation-window-approximation} then bounds the error caused by omitting older observations under strong mixing. Finally, we propagate the fixed-window convergence across assimilation times and combine these results to prove Theorem~\ref{thm:rolling-filtering-limit}.

\subsection{Probability measures and Markov operators}
\label{app:markov-operator-conventions}

For the analysis, we use a noised trajectory marginal of a fixed state--observation model as the window prior and assume exact conditional denoising. Throughout this appendix, observations are treated as fixed data, and the laws of algorithmic outputs refer only to the sampler's randomness.

Let $d_x$ denote the dimension of one frame and $d_{\mathrm w}:=(H+W+1)d_x$ the window dimension. Window coordinates are indexed by physical times $n-H,\ldots,n+W$. All spaces carry their Borel sigma-algebras. We write $\mathcal P(\mathbb R^d)$ for Borel probability measures and $\delta_{\boldsymbol u}$ for the Dirac measure at $\boldsymbol u$.

Our total variation convention is $\|\mu-\nu\|_{\mathrm{TV}}=2\sup_A|\mu(A)-\nu(A)|$. Equivalently,
\begin{equation}
\|\lambda-\lambda'\|_{\mathrm{TV}}=\sup_{\substack{f\text{ measurable}\\ \|f\|_\infty\leq1}}\left|\int f(\boldsymbol u)\lambda(\mathrm d\boldsymbol u)-\int f(\boldsymbol u)\lambda'(\mathrm d\boldsymbol u)\right|.
\label{eq:app-total-variation}
\end{equation}
This distance is at most $2$ for probability measures.

A Markov operator $\mathcal T$ acts through its transition kernel:
\begin{equation}
\mathcal T(\lambda)(A)=\int\mathcal T(\delta_{\boldsymbol u})(A)\lambda(\mathrm d\boldsymbol u).
\label{eq:app-markov-operator-action}
\end{equation}
Since integrating a function bounded by $1$ against a probability kernel preserves this bound, \eqref{eq:app-total-variation} implies
\begin{equation}
\|\mathcal T(\lambda)-\mathcal T(\lambda')\|_{\mathrm{TV}}\leq\|\lambda-\lambda'\|_{\mathrm{TV}}.
\label{eq:app-markov-nonexpansiveness}
\end{equation}

For $\lambda\in\mathcal P(\mathbb R^{d_{\mathrm w}})$ and Borel $A\subseteq\mathbb R^{d_x}$, the current-frame marginalization operator is
\begin{equation}
\mathcal C_n(\lambda)(A):=\lambda\bigl(\{\boldsymbol u:\boldsymbol u_n\in A\}\bigr).
\label{eq:current-frame-marginal-operator}
\end{equation}
It is a Markov operator, so \eqref{eq:app-markov-nonexpansiveness} applies to $\mathcal C_n$.

\subsection{Window posterior and conditional updates}
\label{app:paired-endpoint-kernels}

Fix $n>H$ and the observed values $\vy_{n-H:n}$. The prior on $\tilde{\boldsymbol X}'_n(0)$ is constructed from the trajectory marginal $p(\vx_{n-H:n+W}\in\cdot)$ of the fixed physical model. Its history and current coordinates remain clean, while independent Gaussian noise of variance $\sigma_w^2(0)$ is added to future frame $\vx_{n+w}$, $w=1,\ldots,W$. All artificial noises are independent of the physical state--observation process.

Define the window posterior at $t=0$ by
\begin{equation}
\Pi_n:=p\bigl(\tilde{\boldsymbol X}'_n(0)\in\cdot\mid\vy_{n-H:n}\bigr).
\label{eq:rolling-invariant-target}
\end{equation}
Let $\ell_i(\boldsymbol u,\boldsymbol y)$ denote the time-$i$ observation density relative to a sigma-finite reference measure $\mu_{\mathrm{obs}}$. Conditional independence of the observations gives the window likelihood
\begin{equation}
L_n(\boldsymbol u):=\prod_{h=0}^{H}\ell_{n-h}(\boldsymbol u_{n-h},\vy_{n-h})
\label{eq:app-window-likelihood}
\end{equation}
and the posterior can be written as
\begin{equation}
\Pi_n(\mathrm d\boldsymbol u)=\frac{L_n(\boldsymbol u)p(\tilde{\boldsymbol X}'_n(0)\in\mathrm d\boldsymbol u)}{\int L_n(\boldsymbol v)p(\tilde{\boldsymbol X}'_n(0)\in\mathrm d\boldsymbol v)}.
\label{eq:app-window-posterior}
\end{equation}

For a window law $\mu$ and a Borel set of windows $A$, define the re-noising and denoising operators by
\begin{align}
\mathcal R_n(\mu)(A)&:=\int p\bigl(\tilde{\boldsymbol X}'_n(1)\in A\mid\tilde{\boldsymbol X}'_n(0)=\boldsymbol u\bigr)\mu(\mathrm d\boldsymbol u),\label{eq:rolling-renoising-operator}\\
\mathcal D_n(\mu)(A)&:=\int p\bigl(\tilde{\boldsymbol X}'_n(0)\in A\mid\tilde{\boldsymbol X}'_n(1)=\boldsymbol z,\vy_{n-H:n}\bigr)\mu(\mathrm d\boldsymbol z).\label{eq:rolling-denoising-operator}
\end{align}
These conditionals are paired through the same forward noising model. The prior and observation likelihoods are fixed by the state--observation model; the incoming window law enters only through initialization.

Under the independent-increment VE coupling, re-noising a window $\boldsymbol u$ gives
\begin{equation}
\boldsymbol z_{n+w}=
\begin{cases}
\boldsymbol u_{n+w}+\sigma_0(1)\boldsymbol\epsilon_w, & -H\leq w\leq0,\\
\boldsymbol u_{n+w}+\sqrt{\sigma_w^2(1)-\sigma_w^2(0)}\boldsymbol\epsilon_w, & 1\leq w\leq W,
\end{cases}
\label{eq:fixed-window-renoising}
\end{equation}
where the $\boldsymbol\epsilon_w$ are independent standard Gaussian vectors with the dimension of a single frame. Each coordinate receives the additional noise needed to return to its level at $t=1$.

Let $r_n(\boldsymbol z\mid\boldsymbol u)$ denote the Gaussian density of the re-noised window $\boldsymbol z$ conditional on the window $\boldsymbol u$ at $t=0$, as specified by \eqref{eq:fixed-window-renoising}. Thus
\begin{equation}
\mathcal R_n(\delta_{\boldsymbol u})(\mathrm d\boldsymbol z)=r_n(\boldsymbol z\mid\boldsymbol u)\mathrm d\boldsymbol z.
\label{eq:app-noising-density}
\end{equation}
The state-independent, positive-definite re-noising covariance implies that $r_n(\boldsymbol z\mid\boldsymbol u)>0$ for all $\boldsymbol u,\boldsymbol z$ and
\begin{equation}
\sup_{\boldsymbol u,\boldsymbol z\in\mathbb R^{d_{\mathrm w}}}r_n(\boldsymbol z\mid\boldsymbol u)<\infty.
\label{eq:app-noising-positivity}
\end{equation}

The additional forward increments are independent of the observations conditional on the window at $t=0$. Hence the joint endpoint posterior is
\begin{equation}
p\bigl(\tilde{\boldsymbol X}'_n(0)\in\mathrm d\boldsymbol u,\tilde{\boldsymbol X}'_n(1)\in\mathrm d\boldsymbol z\mid\vy_{n-H:n}\bigr)=\Pi_n(\mathrm d\boldsymbol u)r_n(\boldsymbol z\mid\boldsymbol u)\mathrm d\boldsymbol z.
\label{eq:app-endpoint-joint-law}
\end{equation}
Its noisy marginal has density
\begin{equation}
m_n(\boldsymbol z):=\int r_n(\boldsymbol z\mid\boldsymbol u)\Pi_n(\mathrm d\boldsymbol u),
\label{eq:app-noisy-posterior-density}
\end{equation}
which is positive and finite at every $\boldsymbol z$. We therefore use the Bayes conditional
\begin{equation}
\mathcal D_n(\delta_{\boldsymbol z})(\mathrm d\boldsymbol u)=\frac{r_n(\boldsymbol z\mid\boldsymbol u)\Pi_n(\mathrm d\boldsymbol u)}{m_n(\boldsymbol z)}.
\label{eq:app-posterior-denoising}
\end{equation}
This defines a measurable probability kernel for every noisy input.

\paragraph{Posterior normalization and nondegenerate re-noising.}
The Gaussian observation models used here have positive-definite noise covariances, so each likelihood $\ell_i(\cdot,\vy_i)$ is strictly positive and bounded. Consequently, the normalizing constant in \eqref{eq:app-window-posterior} is positive and finite for any window prior, including with the nonlinear observation operators used in our experiments. The strictly ordered rolling schedule in Section~\ref{sec:rolling-prior} satisfies $\sigma_0(1)=\sigma_1(0)>0$ and $\sigma_w(0)=\sigma_{w-1}(1)<\sigma_w(1)$ for $1\leq w\leq W$. Together with the finite terminal noise level, these relations ensure the nondegenerate re-noising required by Theorem~\ref{thm:rolling-inner-convergence}. Exact pairing is specified by \eqref{eq:app-posterior-denoising}.

\subsection{Fixed-window convergence}
\label{app:proof-inner-convergence}

One complete re-noise--denoise cycle is the Markov operator
\begin{equation}
\mathcal M_n:=\mathcal D_n\circ\mathcal R_n.
\label{eq:rolling-inner-operator}
\end{equation}
For $K\geq1$ denoising passes at time $n$, the first pass applies $\mathcal D_n$ to the incoming noisy window. Each additional pass applies $\mathcal R_n$ followed by $\mathcal D_n$, using the same observations $\vy_{n-H:n}$ and fresh conditional randomness. Starting from a noisy-window law $\mu$, the final window law is $\mathcal M_n^{K-1}(\mathcal D_n(\mu))$, where $\mathcal M_n^0$ is the identity. Here $K$ counts complete denoising passes, whereas $S$ in Algorithm~\ref{alg:rda} counts numerical steps within each pass.

The window retains the same frame indices during these iterations; the current frame is committed and Algorithm~\ref{alg:rollout} is applied only after the final pass. Thus $K=1$ recovers the exact-conditional counterpart of the one-pass RDA procedure.

\begin{restatable}[Convergence of fixed-window re-noise--denoise iterations]{theorem}{rdainnerconvergence}
\label{thm:rolling-inner-convergence}
Fix $H,W\geq1$, $n>H$, and the observed values $\vy_{n-H:n}$. Suppose that $\Pi_n$ has a positive finite normalizing constant, that every Gaussian variance increment in \eqref{eq:fixed-window-renoising} is finite and strictly positive, and that $\mathcal D_n$ is the exact Bayes conditional paired with $\mathcal R_n$.

The Markov chain of windows at $t=0$ induced by $\mathcal M_n$ is time-homogeneous and reversible, with unique invariant probability measure $\Pi_n$. It converges in total variation from every initial state. In particular, for every probability law $\mu$ on noisy windows,
\begin{equation}
\lim_{K\to\infty}\left\|\mathcal M_n^{K-1}\bigl(\mathcal D_n(\mu)\bigr)-\Pi_n\right\|_{\mathrm{TV}}=0.
\label{eq:rolling-inner-convergence}
\end{equation}
Its invariant current-frame marginal is
\begin{equation}
\mathcal C_n(\Pi_n)=p(\vx_n\in\cdot\mid\vy_{n-H:n}).
\label{eq:invariant-filtering-marginal}
\end{equation}
\end{restatable}

\begin{proof}
At the fixed physical time $n$, each additional pass applies the same re-noising and denoising kernels with fresh randomness and without shifting the window. The resulting windows at $t=0$ therefore form a time-homogeneous Markov chain with operator $\mathcal M_n=\mathcal D_n\circ\mathcal R_n$.

By \eqref{eq:app-posterior-denoising} and Tonelli's theorem,
\begin{equation}
\Pi_n(\mathrm d\boldsymbol u)\mathcal M_n(\delta_{\boldsymbol u})(\mathrm d\boldsymbol v)=\int m_n(\boldsymbol z)\mathcal D_n(\delta_{\boldsymbol z})(\mathrm d\boldsymbol u)\mathcal D_n(\delta_{\boldsymbol z})(\mathrm d\boldsymbol v)\mathrm d\boldsymbol z.
\label{eq:app-detailed-balance}
\end{equation}
The right-hand side is symmetric in $\boldsymbol u$ and $\boldsymbol v$, proving reversibility. Integrating over $\boldsymbol u$ gives $\mathcal M_n(\Pi_n)=\Pi_n$.

To establish convergence, strict positivity of $r_n$ in \eqref{eq:app-posterior-denoising} implies that $\mathcal D_n(\delta_{\boldsymbol z})(A)>0$ if and only if $\Pi_n(A)>0$. Integrating over the re-noising step gives
\begin{equation}
\mathcal M_n(\delta_{\boldsymbol u})(A)=0\Longleftrightarrow\Pi_n(A)=0
\label{eq:app-transition-equivalence}
\end{equation}
for every state $\boldsymbol u$ and Borel set $A$. Every set of positive $\Pi_n$-measure is therefore reachable in one step from every state, proving $\Pi_n$-irreducibility. This also rules out a nontrivial periodic decomposition: any periodic class of positive $\Pi_n$-measure would have zero one-step return probability, contradicting \eqref{eq:app-transition-equivalence}.

The Borel sigma-algebra is countably generated. Hence \citet[Theorem~4]{roberts2004general} gives a measurable set $G$ with $\Pi_n(G)=1$ such that $\|\mathcal M_n^k(\delta_{\boldsymbol v})-\Pi_n\|_{\mathrm{TV}}\to0$ for every $\boldsymbol v\in G$.

For any initial probability measure $\lambda$, \eqref{eq:app-transition-equivalence} implies
\begin{equation}
\mathcal M_n(\lambda)(G)=\int\mathcal M_n(\delta_{\boldsymbol u})(G)\lambda(\mathrm d\boldsymbol u)=1.
\end{equation}
Therefore
\begin{equation}
\|\mathcal M_n^{k+1}(\lambda)-\Pi_n\|_{\mathrm{TV}}\leq\int\|\mathcal M_n^k(\delta_{\boldsymbol v})-\Pi_n\|_{\mathrm{TV}}\mathcal M_n(\lambda)(\mathrm d\boldsymbol v)\longrightarrow0
\label{eq:app-every-initial-measure}
\end{equation}
by dominated convergence, since the integrand converges to zero for $\mathcal M_n(\lambda)$-almost every $\boldsymbol v$ and is bounded by $2$. Taking $\lambda=\delta_{\boldsymbol u}$ proves convergence from every initial state. Taking $\lambda=\mathcal D_n(\mu)$ proves \eqref{eq:rolling-inner-convergence}, because the first pass produces $\mathcal D_n(\mu)$ and the remaining $K-1$ passes apply $\mathcal M_n$. Applying \eqref{eq:app-every-initial-measure} to an invariant $\lambda$ also proves uniqueness.

Finally, the current coordinate of the model window at $t=0$ is the clean physical state $\vx_n$, since $\sigma_0(0)=0$. Thus
\begin{equation}
\mathcal C_n(\Pi_n)=p(\vx_n\in\cdot\mid\vy_{n-H:n}),
\label{eq:app-marginal-identification}
\end{equation}
as claimed.
\end{proof}

\subsection{Observation-window approximation}
\label{app:observation-truncation}
\label{app:proof-observation-truncation}

To control observation truncation, we use the time-indexed version of \citet[Assumption~4.3.21]{cappe2005inference}. Let $\mathsf X\subseteq\mathbb R^{d_x}$ be the Borel state space and $Q_i(\boldsymbol u,\mathrm d\boldsymbol v)$ the physical transition kernels. This assumption concerns the physical state--observation model and is used only to compare the truncated posterior with the full filter.

\begin{assumption}[Physical Markov model and strong mixing]
\label{ass:physical-strong-mixing}
The physical model has initial law $p(\vx_0\in\cdot)$ supported on $\mathsf X$ and satisfies
\begin{align}
p(\vx_i\in\mathrm d\boldsymbol v\mid\vx_{0:i-1})&=Q_i(\vx_{i-1},\mathrm d\boldsymbol v),\label{eq:app-physical-markov-model}\\
p(\vy_{1:N}\in\mathrm d\boldsymbol y_{1:N}\mid\vx_{0:N+W})&=\prod_{i=1}^{N}\bigl[\ell_i(\vx_i,\boldsymbol y_i)\mu_{\mathrm{obs}}(\mathrm d\boldsymbol y_i)\bigr].\label{eq:app-physical-observation-model}
\end{align}

For each observation time $i$, there exist a measurable probability kernel $\kappa_i$ from the observation space to $\mathsf X$ and measurable functions $\varsigma_i^-,\varsigma_i^+:\mathbb R^{d_y}\to(0,\infty)$ such that, for every $\boldsymbol u\in\mathsf X$, observation $\boldsymbol y$, and Borel set $A\subseteq\mathsf X$,
\begin{equation}
\varsigma_i^-(\boldsymbol y)\kappa_i(\boldsymbol y,A)\leq\int_A\ell_i(\boldsymbol v,\boldsymbol y)Q_i(\boldsymbol u,\mathrm d\boldsymbol v)\leq\varsigma_i^+(\boldsymbol y)\kappa_i(\boldsymbol y,A).
\label{eq:app-physical-strong-mixing}
\end{equation}
\end{assumption}

Taking $A=\mathsf X$ gives $0<\varsigma_i^-(\boldsymbol y)/\varsigma_i^+(\boldsymbol y)\leq1$.

\paragraph{Sufficient condition with Gaussian observations.}
For the physical Markov model above, a sufficient condition for \eqref{eq:app-physical-strong-mixing} is that, for each $i$, there exist a probability measure $\nu_i$ on $\mathsf X$ and constants $0<a_i\leq b_i<\infty$ such that
\begin{equation}
a_i\nu_i(A)\leq Q_i(\boldsymbol u,A)\leq b_i\nu_i(A)
\label{eq:app-reinforced-mixing}
\end{equation}
for all $\boldsymbol u\in\mathsf X$ and Borel $A\subseteq\mathsf X$, together with $0<\int_{\mathsf X}\ell_i(\boldsymbol v,\boldsymbol y)\nu_i(\mathrm d\boldsymbol v)<\infty$ for every $\boldsymbol y$. When \eqref{eq:app-reinforced-mixing} holds, Gaussian observations with positive-definite noise covariance ensure this likelihood integrability condition. Then \citet[Lemma~4.3.25]{cappe2005inference} gives \eqref{eq:app-physical-strong-mixing}, with $\varsigma_i^-(\boldsymbol y)/\varsigma_i^+(\boldsymbol y)=a_i/b_i$.

\begin{lemma}[Observation-window approximation]
\label{lem:observation-window-approximation}
Under Assumption~\ref{ass:physical-strong-mixing}, for every $1\leq H<n\leq N$ and admissible observation record $\vy_{1:n}$,
\begin{equation}
\left\|p(\vx_n\in\cdot\mid\vy_{n-H:n})-\pi_n\right\|_{\mathrm{TV}}\leq2\prod_{i=n-H+1}^{n}\left(1-\frac{\varsigma_i^-(\vy_i)}{\varsigma_i^+(\vy_i)}\right).
\label{eq:app-observation-truncation-bound}
\end{equation}
\end{lemma}

\begin{proof}
The full and truncated filters start at time $n-H$ from $p(\vx_{n-H}\in\cdot\mid\vy_{1:n-H})$ and $p(\vx_{n-H}\in\cdot\mid\vy_{n-H})$, respectively, and then assimilate the same observations $\vy_{n-H+1:n}$ using the same filtering recursion. Apply \citet[Proposition~4.3.23(iii)]{cappe2005inference} with initial law $p(\vx_1\in\cdot)$ and physical time $1$ reindexed as time $0$. Its truncation index is $n-H-1$, while its state index and observation horizon are both $n-1$. The prediction factor therefore has exponent zero, leaving precisely the $H$ factors in \eqref{eq:app-observation-truncation-bound}. The proof applies unchanged to the time-indexed kernels in Assumption~\ref{ass:physical-strong-mixing}.
\end{proof}

\subsection{Asymptotic filtering accuracy}
\label{app:proof-filtering-accuracy}

Fix $H,W\geq1$ and a finite assimilation interval $n_0,\ldots,N$, where $n_0>H$ and the physical model is defined through time $N+W$. At every assimilation time, apply $K$ denoising passes before committing the current frame. The physical model, initial noisy-window law, and roll-out rule do not depend on $K$. Initialization may depend on $\vy_{1:n_0-1}$, but not on later observations, and all auxiliary random seeds are independent of the data.

For one ensemble member, let $\widehat{\vx}_n^{[K]}$ denote the sample committed at time $n$, computed using only $\vy_{1:n}$ and the algorithm's randomization.

The following theorem is the precise version of the informal Theorem~\ref{thm:filtering-interp} in the main text.

\begin{restatable}[Filtering accuracy under strong mixing]{theorem}{rdafilteringaccuracy}
\label{thm:rolling-filtering-limit}
Consider the $K$-pass procedure described above. Suppose that the hypotheses of Theorem~\ref{thm:rolling-inner-convergence} hold at every assimilation time and that Assumption~\ref{ass:physical-strong-mixing} holds. Fix an admissible observation record $\vy_{1:N}$, meaning that the full and truncated posteriors under consideration have positive finite normalizing constants.

There exists $\rho_N\in(0,1)$, depending only on the physical model and this observation record, but not on $K$, $n$, $H$, or $W$, such that, for every $n\in\{n_0,\ldots,N\}$, the following limit exists and satisfies
\begin{equation}
\lim_{K\to\infty}\left\|\operatorname{Law}(\widehat{\vx}_n^{[K]})-\pi_n\right\|_{\mathrm{TV}}\leq2\rho_N^H.
\label{eq:rolling-filtering-limit}
\end{equation}
\end{restatable}

\begin{proof}
Fix an admissible observation record $\vy_{1:N}$. Let $\Lambda_n^{[K]}$ denote the law of the window at $t=0$ produced after $K$ passes at physical time $n$, with randomness only from the algorithm.

For $n=n_0+1,\ldots,N$, let $\mathcal B_{n-1}$ be the Markov operator induced by Algorithm~\ref{alg:rollout}, mapping a window at $t=0$ and physical time $n-1$ to the noisy input at physical time $n$. It shifts the window, re-noises the retained history, and appends a new terminal frame. Writing $\mu_{n_0}$ for the common initial noisy-window law, the output laws satisfy
\begin{align}
\Lambda_{n_0}^{[K]}&=\mathcal M_{n_0}^{K-1}\bigl(\mathcal D_{n_0}(\mu_{n_0})\bigr),\label{eq:app-first-rolling-law}\\
\Lambda_n^{[K]}&=\mathcal M_n^{K-1}\bigl(\mathcal D_n(\mathcal B_{n-1}(\Lambda_{n-1}^{[K]}))\bigr).\label{eq:app-successive-rolling-law}
\end{align}
Although $\mu_{n_0}$ and the roll-out operators are independent of $K$, the incoming law at later times may depend on $K$ through preceding assimilation steps.

We establish convergence to $\Pi_n$ by induction over the assimilation times. Theorem~\ref{thm:rolling-inner-convergence} gives $\|\Lambda_{n_0}^{[K]}-\Pi_{n_0}\|_{\mathrm{TV}}\to0$. Suppose convergence has been established at time $n-1$. Adding and subtracting the output obtained from the fixed input law $\mathcal B_{n-1}(\Pi_{n-1})$, and using Markov nonexpansiveness, gives
\begin{align}
\|\Lambda_n^{[K]}-\Pi_n\|_{\mathrm{TV}}&\leq\|\Lambda_{n-1}^{[K]}-\Pi_{n-1}\|_{\mathrm{TV}}\notag\\
&+\left\|\mathcal M_n^{K-1}\bigl(\mathcal D_n(\mathcal B_{n-1}(\Pi_{n-1}))\bigr)-\Pi_n\right\|_{\mathrm{TV}}.
\label{eq:app-rolling-induction}
\end{align}
The first term tends to zero by induction, and the second by Theorem~\ref{thm:rolling-inner-convergence} applied to the fixed noisy initialization law $\mathcal B_{n-1}(\Pi_{n-1})$. Since the assimilation interval is finite,
\begin{equation}
\lim_{K\to\infty}\max_{n_0\leq n\leq N}\|\Lambda_n^{[K]}-\Pi_n\|_{\mathrm{TV}}=0.
\label{eq:app-finite-rollout-limit}
\end{equation}

The committed sample has law
\begin{equation}
\operatorname{Law}(\widehat{\vx}_n^{[K]})=\mathcal C_n(\Lambda_n^{[K]}).
\label{eq:app-committed-frame-law}
\end{equation}
Marginalization nonexpansiveness and \eqref{eq:app-marginal-identification} therefore imply
\begin{equation}
\lim_{K\to\infty}\left\|\operatorname{Law}(\widehat{\vx}_n^{[K]})-p(\vx_n\in\cdot\mid\vy_{n-H:n})\right\|_{\mathrm{TV}}=0
\label{eq:rolling-truncated-posterior-limit}
\end{equation}
for every $n\in\{n_0,\ldots,N\}$.

To bound the remaining observation-truncation error, define
\begin{equation}
\rho_N:=1-\frac12\min_{1\leq i\leq N}\frac{\varsigma_i^-(\vy_i)}{\varsigma_i^+(\vy_i)}.
\label{eq:app-observation-forgetting-rate}
\end{equation}
The finite minimum is positive, so $\rho_N\in(0,1)$, and every factor in \eqref{eq:app-observation-truncation-bound} is at most $\rho_N$. This choice depends only on the physical model and the fixed observation record.

By the reverse triangle inequality, \eqref{eq:rolling-truncated-posterior-limit}, and Lemma~\ref{lem:observation-window-approximation},
\begin{align}
\lim_{K\to\infty}\left\|\operatorname{Law}(\widehat{\vx}_n^{[K]})-\pi_n\right\|_{\mathrm{TV}}&=\left\|p(\vx_n\in\cdot\mid\vy_{n-H:n})-\pi_n\right\|_{\mathrm{TV}}\notag\\
&\leq2\prod_{i=n-H+1}^{n}\left(1-\frac{\varsigma_i^-(\vy_i)}{\varsigma_i^+(\vy_i)}\right)\notag\\
&\leq2\rho_N^H.
\label{eq:app-filtering-error-limit-identity}
\end{align}
This proves \eqref{eq:rolling-filtering-limit}.
\end{proof}

The experiments in Section~\ref{sec:results} evaluate the one-pass implementation with approximate guidance.

\subsection{Interpretation and relation to the implementation}
\label{app:filtering-scope}

The limit in \eqref{eq:rolling-truncated-posterior-limit} forgets the incoming window, including any information it carries from observations before $n-H$.
An exact sliding-window sampler using the same trajectory prior and observation window has the same current-frame target.
At finite $K$, however, the incoming window may retain information from earlier observations.
The analysis does not quantify the effect of this warm start or provide a convergence rate in $K$.
Although the limiting current-frame marginal is independent of $W$, finite-pass behavior can depend on the window size and re-noising levels.

The exponential dependence on $H$ comes from the observation-forgetting estimate in Lemma~\ref{lem:observation-window-approximation}.
Its physical Markov and strong-mixing assumptions are used for the comparison with the full filter, not for fixed-window convergence.
The Markov condition is an additional restriction on the physical model relative to the general history-dependent formulation in \eqref{eq:state-dynamics}.
The constant $\rho_N$ in \eqref{eq:app-observation-forgetting-rate} is uniform over assimilation times within a fixed record $\vy_{1:N}$, but may approach one as $N$ increases.

In the experiments, the prior is learned and denoising is numerically discretized using MMPS guidance with tuned strengths.
MMPS remains approximate at unit strength, and the resulting updates need not preserve $\Pi_n$.
\rev{Our benchmark transitions, deterministic for SQG and with additive Gaussian noise for L63, are also not shown to satisfy the stated strong-mixing condition.}
Consequently, the theory does not predict monotone improvement of the reported SED and ES as $K$ increases.

\section{Experimental details}

\subsection{Metrics}
\label{app:metrics}

Let $\{\widehat{\boldsymbol{x}}_n^{(j)}\}_{j=1}^{J}$ denote the predicted ensemble at physical time $n$, and let $\boldsymbol{x}_n^\star$ denote the reference truth.
The ensemble mean is
\begin{equation}
    \bar{\boldsymbol{x}}_n
    =
    \frac{1}{J}
    \sum_{j=1}^{J}\widehat{\boldsymbol{x}}_n^{(j)}.
\end{equation}
Unless otherwise stated, metrics are computed at each physical time step and then averaged over the evaluation window and test trajectories.

\paragraph{Root mean squared error}
The root mean squared error (RMSE) measures the error of the ensemble mean. For a state with flattened dimension $D$,
\begin{equation}
    \mathrm{RMSE}_n
    =
    \left(
        \frac{1}{D}
        \sum_{i=1}^{D}
        \left(
            \bar{x}_{n,i}-x_{n,i}^\star
        \right)^2
    \right)^{1/2}.
    \label{eq:rmse}
\end{equation}

\paragraph{CRPS}
For ensemble-valued forecasts, we use the fair finite-ensemble CRPS~\citep{gneiting2007strictly,ferro2014fair}:
\begin{equation}
\begin{aligned}
    \mathrm{CRPS}_n
    ={}&
    \frac{1}{J}
    \sum_{j=1}^{J}
    \left\|
        \widehat{\boldsymbol{x}}_n^{(j)}
        -\boldsymbol{x}_n^\star
    \right\|_{1,D}
    \\
    &-
    \frac{1}{2J(J-1)}
    \sum_{j=1}^{J}
    \sum_{k=1}^{J}
    \left\|
        \widehat{\boldsymbol{x}}_n^{(j)}
        -\widehat{\boldsymbol{x}}_n^{(k)}
    \right\|_{1,D}.
\end{aligned}
\label{eq:fair-crps}
\end{equation}
Here,
\begin{equation}
    \|\boldsymbol{u}\|_{1,D}
    =
    \frac{1}{D}\sum_{i=1}^{D}|u_i|
\end{equation}
denotes the mean absolute value over the flattened state
dimension. When $J=1$, the pairwise correction term is
set to zero.

\paragraph{Energy score}
The energy score (ES) is a multivariate generalization of CRPS:
\begin{equation}
\begin{aligned}
    \mathrm{ES}_n
    ={}&
    \frac{1}{J}
    \sum_{j=1}^{J}
    \left\|
        \widehat{\boldsymbol{x}}_n^{(j)}
        -\boldsymbol{x}_n^\star
    \right\|_2
    \\
    &-
    \frac{1}{2J^2}
    \sum_{j=1}^{J}
    \sum_{k=1}^{J}
    \left\|
        \widehat{\boldsymbol{x}}_n^{(j)}
        -\widehat{\boldsymbol{x}}_n^{(k)}
    \right\|_2.
\end{aligned}
\label{eq:energy-score}
\end{equation}

\paragraph{Sliced energy distance}
When a reference posterior is available, we compare the predicted
ensemble distribution against that reference. Let $X_{n,d}$ be
a random draw from the predicted ensemble marginal in coordinate
$d$, and let $Y_{n,d}$ be a random draw from the corresponding
reference posterior marginal. We define
\begin{equation}
\begin{aligned}
    \mathrm{ED}_{n,d}
    ={}&
    \mathbb{E}|X_{n,d}-Y_{n,d}|
    -
    \frac{1}{2}\mathbb{E}|X_{n,d}-X'_{n,d}|
    \\
    &-
    \frac{1}{2}\mathbb{E}|Y_{n,d}-Y'_{n,d}|,
\end{aligned}
\label{eq:energy-distance-1d}
\end{equation}
where $X'_{n,d}$ and $Y'_{n,d}$ are independent copies, and
all draws in each expectation are independent.
In practice, expectations are estimated using ensemble samples
and reference posterior samples or quantiles.

The sliced energy distance (SED) averages these
one-dimensional distances over state coordinates:
\begin{equation}
    \mathrm{SED}_n
    =
    \frac{1}{D}
    \sum_{d=1}^{D}\mathrm{ED}_{n,d}.
    \label{eq:sed}
\end{equation}

\subsection{Lorenz'63}
\label{app:lorenz63}

The Lorenz--63 (L63) model is given by
\begin{align}
\frac{\mathrm{d}x}{\mathrm{d}t} &= \sigma(y-x), \\
\frac{\mathrm{d}y}{\mathrm{d}t} &= x(\rho-z)-y, \\
\frac{\mathrm{d}z}{\mathrm{d}t} &= xy-\beta z,
\end{align}
\label{eq:l63ode}
with the standard parameters $\sigma=10$, $\rho=28$, and $\beta=8/3$. In our experiments, trajectories have length $T=1000$ and are generated with time step $\Delta t=0.025$. \rev{Following the implementation of SDA~\citep{rozet2023score}, after each numerical ODE step, independent Gaussian process noise with standard deviation $\sqrt{\Delta t}\approx0.158$ is added to each coordinate in physical units, so the transitions are stochastic.} All states are normalized using
\begin{equation}
\boldsymbol{w}_n
=
\frac{\boldsymbol{x}_n-\boldsymbol{\mu}}{\boldsymbol{\sigma}},
\qquad
\boldsymbol{\mu}=(0,0,25),
\qquad
\boldsymbol{\sigma}=(8,9,8.6).
\end{equation}

\subsubsection{Model training}

We generate L63 trajectories using the \rev{stochastic L63 model described above}. After 1024 spinup transitions, we retain trajectories of 1024 states, using 819 trajectories for training and 102 for validation. We train a RDA diffusion prior on normalized L63 trajectories. The model uses a window length of $22$ and commit index $14$, so that each denoising window contains 14 history states, one committed state, and seven future states. The denoising network is an MLP with time embedding dimension $32$, hidden width $256$, depth $5$, and SiLU activations. During training, each window uses the initialization noise schedule with probability $\beta_{\mathrm{train}}=0.5$ and the editable-history rolling schedule otherwise. \rev{Concretely, let $r=0,\ldots,L-1$ index the window slots, with $r=H$ the current frame, and draw $u\sim\mathcal{U}(0,1)$. The initialization profile assigns local diffusion times $\tau_r^{\mathrm{init}}(u)=\min(1,u+r/L)$, while the rolling profile assigns $\tau_r^{\mathrm{roll}}(u)=u$ for $r\leq H$ and $\tau_r^{\mathrm{roll}}(u)=\min\bigl(1,u+(r-H)/(W+1)\bigr)$ for $r>H$. Each frame is then perturbed with the VP kernel~\eqref{eq:app-vp-perturbation} at its local time, with independent noise across frames. The initialization profile follows the original rolling diffusion work~\citep{ruhe2024rolling} but is not used at inference, so it could be removed; \citet{cachay2025elucidated} report that doing so improves forecast performance, which we leave to future work.}

The model is trained for $4096$ epochs using AdamW~\citep{loshchilov2018decoupled} with learning rate $10^{-3}$, weight decay $10^{-3}$, batch size $64$, and a linear learning-rate schedule. We use separate training and validation trajectory files, and select the checkpoint using validation loss.

\subsubsection{Data assimilation setup}

We consider a nonlinear squared-observation setting. At each observed time, the first normalized coordinate is observed through
\begin{equation}
y_n = h(\boldsymbol{w}_n) + \eta_n,
\qquad
h(\boldsymbol{w}_n)=w_{n,1}^2,
\qquad
\eta_n \sim \mathcal{N}(0,\sigma_{\mathrm{obs}}^2).
\end{equation}
The physical observation noise is $\sigma_{\mathrm{obs}}^{\mathrm{phys}}=17.0$. Since the squared observation is applied in normalized coordinates, the corresponding normalized noise level is
\begin{equation}
\sigma_{\mathrm{obs}}
=
\frac{\sigma_{\mathrm{obs}}^{\mathrm{phys}}}{\sigma_1^2}
=
\frac{17.0}{8^2}
=
0.265625 .
\end{equation}

We evaluate two observation frequencies. In the high-frequency setting, observations are available at every time step. In the low-frequency setting, observations are available every six time steps, corresponding to an inter-observation gap of $0.15$ time units. The low-frequency observations are obtained by subsampling the same saved high-frequency observation cache, ensuring that all methods use identical observations.

All methods use $J=512$ ensemble members. For RDA filtering, observations are assimilated with MMPS guidance inside each denoising window. Unless otherwise stated, the prefix states remain editable during denoising.

\paragraph{Initialization.}
For RDA, each ensemble member is initialized independently as
\begin{equation}
\boldsymbol{x}_0^{(j)}
\sim
\mathcal{N}(\boldsymbol{\mu}_0,\boldsymbol{\Sigma}_0),
\qquad
\boldsymbol{\mu}_0=(0,0,25),
\qquad
\boldsymbol{\Sigma}_0=
\begin{bmatrix}
64 & 50 & 0\\
50 & 81 & 0\\
0 & 0 & 75
\end{bmatrix}.
\end{equation}

This Gaussian defines a common broad initialization prior over the three Lorenz--63 state variables. The mean centers the ensemble at zero in the first two coordinates and at (25) in the third coordinate, while the diagonal entries of ($\boldsymbol{\Sigma}_0$) correspond to marginal standard deviations of (8), (9), and ($\sqrt{75}$), respectively. The positive off-diagonal covariance between the first two coordinates introduces their expected co-variation, whereas the third coordinate is initially uncorrelated with the first two under this prior. Thus, the initialization provides substantial state uncertainty while preserving a simple correlation structure across the Lorenz--63 variables.

Each sampled state is copied across the initial window and perturbed according to the frame-specific VP schedule; RDA uses no numerical spinup or external forecaster. EnKF, ESRF, EnSF, and DAISI draw from the same Gaussian distribution but apply 64 numerical model transitions before assimilation. SDA samples its initial window from its diffusion prior conditioned on the available observations, whereas FlowDAS and the ForcingDAS variants use truth-conditioned initial histories. Since evaluation discards the first 100 steps, initialization transients are excluded from the reported metrics.

\subsubsection{Hyperparameter tuning}

We tune hyperparameters with Optuna~\citep{akiba2019optuna}. Hyperparameters are selected on 1 validation sample by minimizing SED against a bootstrap particle filter reference. Final evaluation is performed on held-out samples $1,\ldots,9$.

For RDA filtering, we tune the number of denoising steps, Guidance strength and guidance clipping. The selected configurations are shown in Table~\ref{tab:l63-rolling-hparams}.

\begin{table}[h]
\centering
\caption{Selected RDA hyperparameters for the Lorenz--63
squared-observation experiment. Both settings use $K=1$.}
\small
\begin{tabular}{lcc}
\toprule
Hyperparameter & High frequency & Low frequency \\
\midrule
Window length $L$ & 22 & 22 \\
Denoising steps $S$ & 10 & 15 \\
Guidance strength & 1.5139 & 7.7711 \\
Guidance clip & 1.0 & 0 \\
\bottomrule
\end{tabular}
\label{tab:l63-rolling-hparams}
\end{table}

\subsubsection{Baselines}
We compare against several classical and ML-based baselines. \rev{The BPF reference and the numerical forecast steps of EnKF, ESRF, EnSF, and DAISI all use the same stochastic transition model described above.}

\paragraph{DAISI.}
For DAISI~\citep{andrae2025daisi}, we train a DAISI prior MLP with hidden size $256$, depth $4$, time embedding dimension $64$, and SiLU activations. It is trained for $200$ epochs with AdamW, learning rate $10^{-3}$, weight decay $10^{-4}$, and batch size $4096$. We tune DAISI on SED objective.

\begin{table}[h]
\centering
\caption{Selected DAISI hyperparameters for Lorenz--63 squared observations.}
\small
\begin{tabular}{lcc}
\toprule
Hyperparameter & High frequency & Low frequency \\
\midrule
Guide method & MMPS & MMPS \\
Euler steps & 100 & 50 \\
Inverse steps & 100 & 50 \\
$\epsilon$ & 0.03 & 0.03 \\
Inverse $\epsilon$ & 0.03 & 0.03 \\
$t_{\min}$ & 0.3 & 0.3 \\
Guidance strength & 0.3023 & 0.5137 \\
Guidance clip & 0 & 0 \\
\bottomrule
\end{tabular}
\label{tab:l63-daisi-hparams}
\end{table}

\paragraph{SDA (filtering).}
We follow the sequential filtering adaptation of SDA described by~\cite{andrae2025daisi}. We trained SDA prior with an MLP of hidden size $256$, depth $5$, time embedding dimension $32$, and SiLU activations. The prior was trained on nine-frame windows for $4096$ epochs using AdamW, learning rate $10^{-3}$, weight decay $10^{-3}$, batch size $64$, and a linear learning-rate schedule. At inference, we apply sequential sliding-window filtering with
MMPS guidance, carrying an overlapping state from the previous analysis as a noisy initial-condition anchor and retaining the last frame as the filtering output. Sampling hyperparameters are tuned separately for each observation frequency on SED.

\begin{table}[h]
\centering
\caption{Selected SDA filtering hyperparameters for Lorenz--63
squared observations. The anchor standard deviation is scaled
relative to the ensemble spread of the carried state.}
\small
\begin{tabular}{lcc}
\toprule
Hyperparameter & High frequency & Low frequency \\
\midrule
Guidance method & MMPS & MMPS \\
Window length & 9 & 9 \\
Denoising steps & 100 & 100 \\
Guidance strength & 2.3349 & 0.2278 \\
MMPS solver iterations & 1 & 3 \\
Langevin correctors per step & 1 & 0 \\
Anchor standard-deviation multiplier & 1.0 & 2.0 \\
Guidance clip & 0 & 0 \\
\bottomrule
\end{tabular}
\label{tab:l63-sda-hparams}
\end{table}

\paragraph{ForcingDAS.}
We train a ForcingDAS~\citep{jia2026forcingdas} Lorenz prior using the official ForcingDAS framework adapted to the Lorenz squared-observation benchmark. The model uses a temporal transformer backbone with network size $128$, $6$ layers, $4$ attention heads, feed-forward dimension $512$, context length $15$, and training sequence length $64$. We train for $50{,}000$ optimization steps with batch size $64$. We evaluate two variants: the original autoregressive ForcingDAS schedule and a rolling noise schedule variant using the same editable history-block schedule as our method.

\begin{table}[h]
\centering
\caption{Selected hyperparameters for the ForcingDAS-rolling variant.}
\small
\begin{tabular}{lcc}
\toprule
Hyperparameter & High frequency & Low frequency \\
\midrule
Sampling steps & 25 & 25 \\
Guidance strength & 4.8569 & 7.1951 \\
$\gamma$ & 0.001 & 0.03 \\
Observation-noise multiplier & 1.5 & 1.0 \\
Guidance clip & 1.0 & 0.0 \\
Window length & 15 & 15 \\
Commit index & 7 & 7 \\
Future stride & 7 & 10 \\
Steps per commit & 6 & 10 \\
\bottomrule
\end{tabular}
\label{tab:l63-forcingdas-rolling-hparams}
\end{table}

For the autoregressive ForcingDAS variant, the context grows autoregressively during filtering. We found this variant substantially less stable and more expensive in the Lorenz squared-observation setting. Hyperparameters are tuned separately for each observation frequency on SED. The tuned high-frequency and low-frequency configuration is shown below.

\begin{table}[h]
\centering
\caption{Selected hyperparameters for the ForcingDAS-AR variant. }
\small
\begin{tabular}{lcc}
\toprule
Hyperparameter & High frequency & Low frequency \\
\midrule
Sampling steps & 50 & 25 \\
Guidance strength & 0.3277 & 0.7738 \\
$\gamma$ & 0.001 & 0.01 \\
Observation-noise multiplier & 0.5 & 0.25 \\
Guidance clip & 0.5 & 4.0 \\
AR context window & 100 & 100 \\
Chunk size & 1 & 1 \\
\bottomrule
\end{tabular}
\label{tab:l63-forcingdas-ar-hparams}
\end{table}

\paragraph{FlowDAS.}
We train a conditional stochastic-interpolant forecaster following ~\citep{chen2026flowdas}. The model generates the next Lorenz--63 state conditioned on the preceding seven states. Its drift network is an MLP with hidden width $256$, five residual hidden layers, SiLU activations, and fixed Gaussian Fourier features with scale $30$. The resulting model has approximately $1.78$ million parameters. We train for $6000$ epochs using Adam with learning rate $10^{-3}$, batch size $64$, and linear learning-rate decay. Batch normalization is disabled, and the checkpoint with the lowest validation loss is used. Hyperparameters are tuned separately for each observation frequency using the same validation sample and SED objective.

\begin{table}[h]
\centering
\caption{Selected FlowDAS hyperparameters for Lorenz--63 squared observations.}
\small
\begin{tabular}{lcc}
\toprule
Hyperparameter & High frequency & Low frequency \\
\midrule
Conditioning history & 7 & 7 \\
Sampling steps & 400 & 100 \\
Guidance strength & 0.002095 & 0.08300 \\
MC guidance samples & 1 & 21 \\
Noise scale & 0.5 & 0.5 \\
Guidance clip & 4.0 & 1.0 \\
Observation-noise std. & 0.265625 & 0.265625 \\
\bottomrule
\end{tabular}
\label{tab:l63-flowdas-hparams}
\end{table}

\paragraph{EnKF.}
We use an ensemble Kalman filter~\citep{evensen1994sequential,evensen2003ensemble} with perturbed observations. The forecast step propagates each ensemble member with the Lorenz transition model. At observation times, we apply the nonlinear observation operator
\[
h(\boldsymbol{x})=\left(\frac{x_1-\mu_1}{\sigma_1}\right)^2
\]
inside the Kalman update. We use $J=512$ ensemble members, observation noise $\sigma_{\mathrm{obs}}=0.265625$ in normalized squared-observation units, no multiplicative inflation, and a warmup of $64$ model steps before filtering. 

\paragraph{ESRF.}
We use an ensemble square-root filter~\citep{tippett2003ensemble} with the same forecast model, observation operator, observation noise, ensemble size, no-inflation setting, and warmup as EnKF. Unlike EnKF, ESRF uses a deterministic square-root analysis update rather than perturbed observations. 

\begin{table}[h]
\centering
\caption{Classical filtering baseline settings for Lorenz--63.}
\small
\begin{tabular}{lcc}
\toprule
Setting & EnKF & ESRF \\
\midrule
Ensemble size & 512 & 512 \\
Observation noise & 0.265625 & 0.265625 \\
Inflation & 1.0 & 1.0 \\
Warmup steps & 64 & 64 \\
Analysis update & perturbed obs. & deterministic square-root \\
\bottomrule
\end{tabular}
\label{tab:l63-classical-hparams}
\end{table}

\paragraph{EnSF.}
We use the ensemble score filter as a nonlinear filtering~\citep{bao2023ensemble} baseline. Since the original EnSF settings are not specified for this Lorenz squared-observation benchmark, we tune a small set of stability and score-correction hyperparameters on the same validation sample using SED as the objective. The sweep uses $J=512$ particles, $1000$ Euler steps, maximum correction horizon $500$, pointwise clipped spread restoration, minimum spread clip $0.25$, warmup $64$, and seed $42$. Hyperparameters are tuned separately for each observation frequency on SED.

\begin{table}[h]
\centering
\caption{Selected EnSF hyperparameters for Lorenz--63 squared observations.}
\small
\begin{tabular}{lcc}
\toprule
Hyperparameter & High frequency & Low frequency \\
\midrule
$\epsilon_\alpha$ & 0.03 & 0.1 \\
Score clip & 1.0 & 4.0 \\
Maximum spread clip & 4.0 & 8.0 \\
Euler steps & 1000 & 1000 \\
Maximum correction steps & 500 & 500 \\
Spread restoration & pointwise clipped & pointwise clipped \\
Minimum spread clip & 0.25 & 0.25 \\
Warmup steps & 64 & 64 \\
\bottomrule
\end{tabular}
\label{tab:l63-ensf-hparams}
\end{table}

\subsubsection{Evaluation}

For evaluation, we use a bootstrap particle filter with $10^5$ particles as the reference filtering posterior. We save marginal posterior quantiles at each time step and compute SED against these BPF quantiles. We also report the energy score against the ground-truth trajectory.

All trajectories have length $T=1000$. We discard the first $100$ time steps as burn-in and average metrics over the remaining $900$ time steps. We report the mean and standard deviation over the nine held-out test samples.

\subsubsection{Ablations on history length}
\label{app:l63-history-ablation}
We conduct ablations under low-frequency Lorenz--63 squared observations (stride $6$). All configurations use $J=512$ ensemble members, and seven future frames, giving a total window length $L=H+8$. Sampling hyperparameters are tuned separately for each history length. We report mean $\pm$ standard deviation across nine held-out trajectories, after discarding the first 100 time steps.

\begin{table}[ht]
\centering\small
\caption{History-length ablation for low-frequency Lorenz--63
squared observations. The lowest mean in each metric is bolded.}
\label{tab:l63-history-ablation}
\begin{tabular}{rccc}
\toprule
History $H$ & Window $L$ & SED & ES \\
\midrule
0  & 8  & $0.5896 \pm 0.0637$ & $6.6226 \pm 0.3674$ \\
3  & 11 & $0.4411 \pm 0.0468$ & $6.5343 \pm 0.2429$ \\
7  & 15 & $0.3517 \pm 0.0397$ & $\mathbf{6.1824 \pm 0.3024}$ \\
10 & 18 & $0.3485 \pm 0.0348$ & $6.4563 \pm 0.2473$ \\
14 & 22 & $\mathbf{0.3291 \pm 0.0429}$ & $6.1895 \pm 0.2733$ \\
16 & 24 & $0.3302 \pm 0.0494$ & $6.3159 \pm 0.3651$ \\
20 & 28 & $0.3480 \pm 0.0543$ & $6.3974 \pm 0.5077$ \\
\bottomrule
\end{tabular}
\end{table}

\subsubsection{Ablations on number of denoising steps}
\label{app:l63-steps-ablation}

We conduct ablations under low-frequency Lorenz--63 squared observations (stride $6$). All configurations use $J=512$ ensemble members, and 14 history frames and 7 future frames, giving a total window length $L=H+W+1=22$. We report mean $\pm$ standard deviation across nine held-out trajectories, after discarding the first 100 time steps.

\begin{table}[ht]
\centering\small
\caption{Effect of denoising steps on low-frequency Lorenz--63
squared observations. All configurations use
$H=14$, $K=1$, and $J=512$.
Values are mean $\pm$ standard deviation across nine held-out
trajectories after discarding the first 100 time steps.
The lowest mean in each metric is bolded.}
\begin{tabular}{rcc}
\toprule
Denoising steps $S$ & SED & ES \\
\midrule
2  & $0.3669 \pm 0.0662$ & $6.4279 \pm 0.6904$ \\
5  & $\mathbf{0.3239 \pm 0.0403}$ & $6.2369 \pm 0.3078$ \\
10 & $0.3281 \pm 0.0420$ & $6.2271 \pm 0.3102$ \\
15 & $0.3291 \pm 0.0429$ & $6.1895 \pm 0.2733$ \\
20 & $0.3318 \pm 0.0426$ & $6.1849 \pm 0.2885$ \\
40 & $0.3342 \pm 0.0434$ & $\mathbf{6.1759 \pm 0.2872}$ \\
\bottomrule
\end{tabular}
\label{tab:denoising-step-ablation}
\end{table}

\subsubsection{Ablations on renoise/denoise cycles}

We conduct ablations on different $K$ under low-frequency Lorenz--63 squared observations (stride $6$). All configurations use $J=512$ ensemble members, and 14 history frames and 7 future frames, giving a total window length $L=H+W+1=22$. We report mean $\pm$ standard deviation across nine held-out trajectories, after discarding the first 100 time steps.
\label{app:l63-refinement-ablation}

\begin{table}[ht]
\centering\small
\caption{Effect of renoise/denoise cycles on low-frequency
Lorenz--63 squared observations. All configurations
use $H=14$, $S=15$ denoising steps per cycle, and $J=512$ ensemble members. MMPS guidance
strength is fixed to $1$.
Values are mean $\pm$ standard deviation across nine held-out
trajectories after discarding the first 100 time steps.}
\begin{tabular}{rcc}
\toprule
Renoise/denoise cycles $K$ & SED & ES \\
\midrule
1 & $0.8432 \pm 0.0815$ & $7.0865 \pm 0.3110$ \\
2 & $0.6863 \pm 0.0790$ & $6.8133 \pm 0.1549$ \\
4 & $0.5044 \pm 0.0583$ & $6.4980 \pm 0.1653$ \\
8 & $\mathbf{0.3963 \pm 0.0418}$ & $\mathbf{6.3858 \pm 0.1965}$ \\
16 & $0.4652 \pm 0.0820$ & $6.4987 \pm 0.5647$ \\

\bottomrule
\end{tabular}
\label{tab:l63-refinement-ablation}
\end{table}

{\color{blue}
\subsubsection{Controlled comparison of training noise schedules}
\label{app:l63-training-schedule}
To isolate the effect of the training noise distribution, we train two priors with the same MLP architecture, window length, VP parameterization, training data, optimizer, and number of training updates: one with the rolling schedule (RDA), and one with independent per-frame noise levels, as in Diffusion Forcing and ForcingDAS. Both are evaluated with the same RDA inference procedure on low-frequency observations, with guidance hyperparameters tuned separately.
}

\begin{table}[ht]
\color{blue}
\centering\small
\caption{Controlled comparison of training noise schedules on low-frequency Lorenz--63 squared observations. Both priors share the architecture and training budget, and use RDA inference. Mean $\pm$ standard deviation over nine held-out trajectories.}
\label{tab:l63-training-schedule}
\begin{tabular}{lcc}
\toprule
Training noise schedule & SED & ES \\
\midrule
Rolling (RDA) & $\mathbf{0.3291 \pm 0.0429}$ & $\mathbf{6.1895 \pm 0.2733}$ \\
Independent per-frame & $1.5639 \pm 0.2335$ & $9.6608 \pm 2.1400$ \\
\bottomrule
\end{tabular}
\end{table}

{\color{blue}
Training on the rolling schedule used at inference substantially improves both metrics, indicating that the flexibility of independent per-frame training comes at a cost in DA performance under a fixed training budget.
}

{\color{blue}
\subsubsection{Calibration}
\label{app:l63-ssr}
We compute spread--skill ratios (SSR) per coordinate from the ensembles used for the low-frequency results in Table~\ref{tab:l63_sqobs}. The SSR is defined as the ratio of the square root of the mean unbiased ensemble variance to the RMSE of the ensemble mean, multiplied by the finite-ensemble correction $\sqrt{(J+1)/J}$; variances and squared errors are averaged before taking square roots. Values below or above one indicate under- or overdispersion, respectively.
}

\begin{table}[ht]
\color{blue}
\centering\small
\caption{Spread--skill ratios for low-frequency Lorenz--63 squared observations. Values closer to one indicate better calibration.}
\label{tab:l63-ssr}
\begin{tabular}{lccc}
\toprule
Method & $x_1$ & $x_2$ & $x_3$ \\
\midrule
EnKF & 0.688 & 0.719 & 0.902 \\
ESRF & 0.558 & 0.588 & 0.918 \\
EnSF & 0.842 & 0.965 & 0.877 \\
DAISI & 1.026 & 0.987 & 0.784 \\
FlowDAS & 0.937 & 0.905 & 0.723 \\
ForcingDAS-AR & 20.724 & 22.472 & 21.006 \\
ForcingDAS-Rolling & 0.955 & 0.946 & 0.887 \\
RDA & 1.012 & 1.023 & 0.761 \\
\bottomrule
\end{tabular}
\end{table}

{\color{blue}
RDA is well calibrated in $x_1$ and $x_2$, and its $x_3$ SSR is comparable to DAISI and FlowDAS; pooled across coordinates, its SSR is $1.003$. Together with the low SED against the BPF reference, this indicates that RDA's accuracy does not come at the expense of ensemble collapse. The large SSR of ForcingDAS-AR is driven by extreme values in a subset of its ensemble members.
}

{\color{blue}
\subsubsection{Guidance strength and history re-noising}
\label{app:l63-guidance-renoise}
Table~\ref{tab:l63-guidance-vs-history} lists the guidance strengths selected for each configuration in the history-length ablation (Table~\ref{tab:l63-history-ablation}). The selected strength does not increase systematically with $H$.
}

\begin{table}[ht]
\color{blue}
\centering\small
\caption{Selected guidance strength $\lambda$ for each history length in the low-frequency Lorenz--63 history-length ablation.}
\label{tab:l63-guidance-vs-history}
\begin{tabular}{crrrrrrr}
\toprule
$H$ & 0 & 3 & 7 & 10 & 14 & 16 & 20 \\
\midrule
$\lambda$ & 24.679 & 8.139 & 6.991 & 7.012 & 7.771 & 7.084 & 4.986 \\
\bottomrule
\end{tabular}
\end{table}

{\color{blue}
To study the effect of re-noising, we scale only the history diffusion times by $m\in\{0.5,1,2\}$, keeping the current and future schedules unchanged, and retrain the priors for $m\neq1$ with matching training and inference schedules. We fix $H=14$, $W=7$, $S=15$, $K=1$, and $J=512$, and tune only $\lambda$ for $m\neq1$ with 20 validation trials and clipping disabled; $m=1$ is the standard configuration in Table~\ref{tab:l63-rolling-hparams}. The re-noising standard deviation refers to history frames at the start of each rolling pass, in normalized units; the current frame starts at $0.2679$ in all configurations.
}

\begin{table}[ht]
\color{blue}
\centering\small
\caption{Effect of the history re-noising level on low-frequency Lorenz--63 squared observations. Mean $\pm$ standard deviation over nine held-out trajectories.}
\label{tab:l63-renoise-ablation}
\begin{tabular}{cccc}
\toprule
Multiplier $m$ & History re-noising std. & Selected $\lambda$ & SED \\
\midrule
0.5 & 0.1355 & 24.726 & $0.4102 \pm 0.1033$ \\
1.0 & 0.2679 & 7.771 & $\mathbf{0.3291 \pm 0.0429}$ \\
2.0 & 0.5118 & 7.574 & $0.4695 \pm 0.0340$ \\
\bottomrule
\end{tabular}
\end{table}

{\color{blue}
Less re-noising calls for stronger guidance, consistent with our interpretation that strong guidance compensates for the limited correction available when history is only lightly perturbed, while more re-noising permits larger revisions with weaker guidance. However, more re-noising is not uniformly beneficial: the standard schedule achieves the lowest SED, balancing preservation of useful history against observation-driven correction.
}

\subsection{Surface Quasi-Geostrophic System}
\label{app:sqg}
\subsubsection{Dynamics and dataset}
We consider a two-layer surface quasi-geostrophic (SQG) system following \cite{tulloch2009quasigeostrophic}. The model evolves potential temperature on two horizontal boundaries, corresponding to the lower surface and an upper lid. The state at each time step is therefore a two-channel field $\boldsymbol{x}_n \in \mathbb{R}^{2\times64\times64}$, where the two channels represent potential-temperature anomalies on the two boundaries. The horizontal domain is periodic, and the velocity field is diagnosed from the boundary temperature fields through a nonlocal spectral inversion. This produces turbulent, multiscale dynamics while remaining computationally tractable for repeated data-assimilation experiments. The dataset contains 1598 training trajectories and a separate set of 400 validation trajectories. Each trajectory comprises 100 three-hourly timesteps of two state channels on a $64\times64$ grid.

We use SQG trajectories sampled every three physical hours. Each trajectory has length $100$ time steps, giving a total assimilation time of $300$ hours. For the reported data-assimilation results, we evaluate on 10 held-out trajectories. 

The diffusion models are trained on normalized SQG states. The raw SQG fields have mean approximately zero and are normalized during training by the training
standard deviation $\sigma_{\mathrm{train}}=2660$, so that
\begin{equation}
    \boldsymbol{w}_n
    =
    \frac{\boldsymbol{x}_n}{\sigma_{\mathrm{train}}}.
\end{equation}
For data assimilation and evaluation, samples are mapped back to the physical SQG units used by the observation model. All SQG observation operators, RMSE, and CRPS values are defined in physical units unless explicitly stated otherwise.

\subsubsection{Rolling prior training}
We train an RDA diffusion prior on normalized SQG trajectories windows. The model uses window length $L=9$ and commit index $c=4$, so that each window contains $H=4$ history frames, one current frame and $W=4$ future frames. Each frame has two channels and spatial resolution $64\times64$.
The denoising network is a two-dimensional U-Net~\citep{ronneberger2015u} applied to the full trajectory window. Frames are stacked along the channel dimension before being passed to the U-Net, so the network processes the complete spatiotemporal block jointly. The architecture uses bases width $64$, channel multiplier $(1,2,2)$, group normalization with $8$ groups, learned sinusoidal time embeddings of dimension $32$, and attention heads of dimension $64$ with $4$ heads. The model has approximately $5.5$ million parameters.

We train the prior as a VP diffusion model with an $\epsilon$-prediction objective. The per-frame diffusion times follow the editable-history rolling schedule described in Section~\ref{sec:editable-history}, using the VP parameterization described in Appendix~\ref{app:rolling-vp}. Training is performed on normalized SQG windows sampled from the training trajectories; no observations are used during prior training.

The model is trained for $2000$ epochs using AdamW with learning rate $2\times10^{-4}$, weight decay $10^{-3}$, batch size $16$, and cosine learning-rate decay. We clip gradients to norm $1.0$ during training. The checkpoint with the lowest validation loss is used for all SQG RDA data-assimilation experiments.

\begin{table}[h]
\centering
\caption{Training configuration for the SQG RDA diffusion prior.}
\small
\begin{tabular}{lc}
\toprule
Hyperparameter & Value \\
\midrule
Window length $L$ & $9$ \\
Commit index $c$ & $4$ \\
History / future frames & $4$ / $4$ \\
Objective & $\epsilon$-prediction \\
Base U-Net width & $64$ \\
Channel multipliers & $(1,2,2)$ \\
Attention heads & $4$ \\
Attention head dimension & $64$ \\
Learned sinusoidal embedding dim. & $32$ \\
Parameters & $5.5$M \\
Epochs & $2000$ \\
Batch size & $16$ \\
Optimizer & AdamW \\
Learning rate & $2\times10^{-4}$ \\
Weight decay & $10^{-3}$ \\
Learning-rate schedule & cosine \\
Gradient clipping & $1.0$ \\
\bottomrule
\end{tabular}
\label{tab:sqg-rolling-prior-training}
\end{table}

\subsubsection{Observation settings}

Let
$\boldsymbol{x}^{\mathrm{phys}}_n$ denote the physical-unit SQG state at time
$n$. Observations are generated as
\begin{equation}
    \boldsymbol{y}_n
    =
    A h(\boldsymbol{x}^{\mathrm{phys}}_n)
    +
    \boldsymbol{\eta}_n,
    \qquad
    \boldsymbol{\eta}_n
    \sim
    \mathcal{N}(0,\sigma_{\mathrm{obs}}^2 I),
    \label{eq:sqg-observation-model}
\end{equation}
where $A$ is a fixed sparse spatial observation mask and $h$ is the observation operator. The operator $h$ is applied before adding Gaussian noise; therefore, for the nonlinear settings, the noise is added in observation space rather than to the state before applying the observation operator.

We consider three observation settings. In the sparse linear setting,
$h(x)=x$, and $5\%$ of the spatial grid points are observed. In the multimodal setting, we use the squared observation operator $h(x)=(x/7)^2$ and observe $25\%$ of the grid points. In the saturating setting, we use
$h(x)=\arctan(x)$ and observe $25\%$ of the grid points. This is summarized in Table~\ref{tab:sqg-observation-settings}

\begin{table}[h]
\centering
\caption{SQG observation settings. Observation noise is specified in physical observation units and is added after applying the observation operator.}
\small
\begin{tabular}{lcccc}
\toprule
Setting & Observation operator $h(x)$ & Observed fraction & $\sigma_{\mathrm{obs}}$ & Seeds \\
\midrule
Sparse & $x$ & $5\%$ & $1.0$ & mask $42$, noise $42$ \\
Multimodal & $(x/7)^2$ & $25\%$ & $1.0$ & mask $42$, noise $42$ \\
Saturating & $\arctan(x)$ & $25\%$ & $0.01$ & mask $42$, noise $42$ \\
\bottomrule
\end{tabular}
\label{tab:sqg-observation-settings}
\end{table}

\subsubsection{Data assimilation setup}
All SQG methods are evaluated on ten held-out trajectories that are disjoint from the training trajectories. Each trajectory has length $100$, and data assimilation is performed over the full trajectory using the corresponding saved observation cache from Table~\ref{tab:sqg-observation-settings}. The shared caches store the same held-out trajectory set for every method, with a fixed observation mask seed and noise seed. This ensures that all methods are compared under identical observations. All ensemble methods use $J=20$ particles. 
\paragraph{Initialization.}
RDA, DAISI, LETKF, and EnSF initialize their ensembles by perturbing the first truth state with Gaussian noise of standard deviation $3$ in physical units. For RDA, each perturbed state is repeated across the initial window, after which the copies receive independent perturbations according to their frame-specific VP coefficients; no numerical spinup or external forecaster is
used. SDA constructs its initial five-frame window by conditioning the diffusion prior on a noisy dense pseudo-observation of the first truth state (with standard deviation $1$ in physical units) and the available observations. FA-APF uses the first truth frame as its one-frame conditioning state. FlowDAS uses the first six truth frames as conditioning history and the following truth frame as its initial state, with Gaussian perturbations of standard deviation $0.1$ in physical units. Both ForcingDAS variants use the first ten truth frames as context. Since metrics are computed only over the final $20$ frames, these startup frames are excluded from evaluation.

Metrics are computed on the final $20$ frames of each held-out trajectory. We report the mean and standard deviation across the ten trajectories. RMSE and CRPS are computed after mapping samples back to physical SQG units, so all reported SQG metrics are in physical units.

\subsubsection{Hyperparameter tuning}
We tune RDA and some baseline's guidance hyperparameters with Optuna~\citep{akiba2019optuna}. Hyperparameters are selected on validation trajectories that are disjoint from the held-out evaluation trajectories, and the final selected configuration is then evaluated once on the held-out shared-cache trajectories. The tuning objective is CRPS.

For all three SQG observation settings, the rolling prior is fixed to window length $L=9$ and commit index $c=4$. The selected hyperparameters are shown in Table~\ref{tab:sqg-rolling-da-hparams}.

\begin{table}[h]
\centering
\caption{Selected RDA guidance hyperparameters for SQG. Low-pass
cutoffs follow denoising order; equal values indicate a constant
cutoff. The rolling prior is fixed across observation settings.}
\label{tab:sqg-rolling-da-hparams}
\small
\begin{tabular}{lccc}
\toprule
Hyperparameter & Sparse & Multimodal & Saturating \\
\midrule
Guidance method & MMPS & MMPS & MMPS \\
Denoising steps & $20$ & $20$ & $20$ \\
Guidance strength & $22.0836$ & $12.0306$ & $15.9755$ \\
Guidance clip & $1.0$ & $4.0$ & $0.1$ \\
Low-pass schedule & linear & constant & off \\
Low-pass cutoff (start $\to$ end)
    & $0.25\to1.0$ & $0.4\to0.4$ & -- \\
\bottomrule
\end{tabular}
\end{table}

\subsubsection{Baselines}
\label{app:sqgbaselines}

All baselines use the same physical-space observations and observation masks as RDA filtering. Final results use $J=20$ ensemble members and are evaluated with the common last-$20$-frame RMSE and CRPS.

\paragraph{SDA (filtering).}
We follow the sequential filtering adaptation of SDA described by~\cite{andrae2025daisi}. SDA is trained on the same SQG data, with a five-frame window and MMPS guidance.
The initial window uses $80$ denoising steps and two Langevin corrector steps per denoising step; subsequent analyses use $100$ denoising steps and one corrector step, with $\tau=0.5$ throughout. Only the guidance strength varies between observation settings. Their guidance parameters are tuned with Optuna~\citep{akiba2019optuna} on CRPS.

\paragraph{LETKF.}
LETKF propagates each ensemble member with the numerical SQG model and performs a localized ensemble-space analysis. It is commonly used in the field of geosciences \cite{wang2021multiscale}. We use $20$ members, truth-perturbed initialization, horizontal covariance localization, and relaxation-to-prior spread (RTPS). The localization radius and RTPS coefficient are given in
Table~\ref{tab:sqg-baseline-hparams}, which are consistent with~\cite{andrae2025daisi} and~\cite{liang2025ensemble}.

\paragraph{EnSF.}
We evaluate the original ensemble score filter using $1000$ Euler steps and $\epsilon_\alpha=0.05$. These settings are fixed across all three observation operators. The setup is consistent with~\cite{liang2025ensemble,andrae2025daisi}.

\rev{\paragraph{EnFF.}
We evaluate the ensemble flow filter~\citep{transue2025flow} with the Filtering-to-Predictive (F2P) probability path, $20$ ensemble members, and nine Euler updates per analysis step. Forecasts are generated using the numerical SQG model, preserving the pairing between filtering particles and their forecasts, with no multiplicative inflation or additional process noise. We use the same saved observations and initialization distribution as LETKF and EnSF.
The path-noise parameter $\sigma_{\min}$ and guidance strength are tuned using Optuna.}

\paragraph{DAISI.}
We use the official DAISI implementation and the authors' released \texttt{daisi\_64.pth} SQG checkpoint. The hyperparameters used follows~\cite{andrae2025daisi}. We use MMPS guidance with $100$ forward Euler steps, $100$ inversion steps, $\epsilon=0.03$, $t_{\min}=0.3$. We use the observation-specific guidance strengths reported by the authors. We additionally apply spatial low-pass filtering and guidance clipping to the MMPS correction, with setting chosen on validation data.

\begin{table}[h]
\centering
\caption{Selected SQG baseline hyperparameters. Low-pass cutoffs are
Fourier cutoff fractions at the first and last denoising steps;
equal values indicate a constant cutoff. A guidance clip of $0$
disables clipping. Clipping thresholds are method-specific and
not directly comparable. ForcingDAS settings are reported in
Table~\ref{tab:sqg-forcingdas-hparams}.}
\small
\begin{tabular}{llccc}
\toprule
Method & Hyperparameter & Sparse & Multimodal & Saturating \\
\midrule
SDA & Guidance strength & $1.2920$ & $1.0475$ & $1.0912$ \\
SDA & Guidance clip & $0$ & $0$ & $0$ \\
SDA & Low-pass schedule & off & off & off \\
SDA & Low-pass cutoff (first $\to$ last) & -- & -- & -- \\
\midrule
LETKF & Localization radius (km) & $1500$ & $1500$ & $4500$ \\
LETKF & RTPS coefficient & $0.5$ & $0.5$ & $0.9$ \\
EnSF & $\epsilon_\alpha$ & $0.05$ & $0.05$ & $0.05$ \\
\midrule
DAISI & Guidance strength & $1$ & $1$ & $20$ \\
DAISI & Guidance clip & $0.1$ & $0.5$ & $0.1$ \\
DAISI & Low-pass schedule & linear & linear & linear \\
DAISI & Low-pass cutoff (first $\to$ last)
      & $1.0\to0.4$ & $1.0\to0.4$ & $0.7\to0.1$ \\
\midrule
FlowDAS & Guidance strength & $3$ & $0.5$ & $5$ \\
\midrule
\rev{EnFF-F2P} & \rev{Guidance strength}
     & \rev{$1.8802$} & \rev{$0.74729$} & \rev{$0.0055746$} \\
\rev{EnFF-F2P} & \rev{Path-noise std.\ $\sigma_{\min}$}
     & \rev{$5.4404\times10^{-5}$} & \rev{$0.047135$} & \rev{$0.24696$} \\
\rev{EnFF-F2P} & \rev{Euler steps}
     & \rev{$9$} & \rev{$9$} & \rev{$9$} \\
\midrule
FA-APF & Guidance strength & $15.6277$ & $14.8863$ & $0.9629$ \\
FA-APF & Guidance clip & $0.1$ & $0.25$ & $2.0$ \\
FA-APF & Low-pass schedule & constant & linear & constant \\
FA-APF & Low-pass cutoff (first $\to$ last)
       & $0.4\to0.4$ & $1.0\to0.2$ & $0.6\to0.6$ \\
\bottomrule
\end{tabular}
\label{tab:sqg-baseline-hparams}
\end{table}

\paragraph{ForcingDAS.}
We train one causal diffusion prior and use it for both ~\citep{jia2026forcingdas} variants. The prior uses a DiT backbone with hidden dimension $128$, depth $8$, four attention heads, and patch size $4$. It is trained with the velocity-prediction objective for $60{,}000$ optimization steps using batch size $4$, learning rate $1.4\times10^{-4}$, weight decay $10^{-3}$, and $2000$ warmup steps. The model uses $100$ diffusion sampling steps.

ForcingDAS-AR uses the original autoregressive inference schedule with chunk size one. ForcingDAS-rolling uses the same trained prior with an editable window of length $9$, commit index $4$, future stride $20$, and $20$ sampling steps per commit. Both variants use MMPS guidance. Their guidance parameters are tuned with Optuna~\citep{akiba2019optuna} on CRPS.
We additionally apply spatial low-pass filtering and guidance clipping to the MMPS correction, with setting chosen on validation data, for both variants.

\paragraph{FlowDAS.}
We train three-hourly SQG FlowDAS~\citep{chen2026flowdas} checkpoint with a window of seven frames, comprising six conditioning states and one generated state. At each assimilation time,  FlowDAS generates the next state using Monte Carlo observation guidance with $500$ Euler--Maruyama steps and $25$ Monte Carlo samples. We use a noise scale of $0.2$ and an initial perturbation standard deviation of $0.1$ in physical units. The hyperparameters used follows the configurations in DAISI~\cite{andrae2025daisi}.

\paragraph{FA-APF.} 
We implement FA-APF~\citep{savary2026training} using a conditional SQG diffusion model with EDM preconditioning~\citep{karras2022elucidating} and a U-Net backbone.  The conditional prior operates on normalized two-channel $64\times64$ states, with the clean conditioning state concatenated channel-wise with the noisy target. Its U-Net uses base width $64$, channel multipliers $(1,2,4)$, two residual blocks per resolution level in the encoder and decoder, SiLU activations, group normalization with eight groups, a 256-dimensional Fourier noise embedding, and four-head attention at the bottleneck.  Filtering starts from the first truth frame. Proposals use MMPS guidance with $32$ noise levels, a third-order Adams--Bashforth predictor, and two Langevin corrector steps at each nonzero target noise level, with correction parameter $\delta=0.2$. We use two MMPS solver iterations and systematic resampling with adaptive likelihood tempering. Their guidance parameters are tuned with Optuna~\citep{akiba2019optuna} on CRPS. We apply spatial low-pass filtering and guidance clipping to the MMPS correction, with setting chosen on validation data.

\begin{table}[h]
\centering
\caption{Selected guidance hyperparameters for ForcingDAS-AR and
ForcingDAS rolling. Both variants use the same trained prior.
A low-pass cutoff of $0$ denotes disabled filtering.}
\small
\begin{tabular}{llccc}
\toprule
Variant & Hyperparameter & Sparse & Multimodal & Saturating \\
\midrule
AR & Guidance strength & $3.4941$ & $8.4685$ & $20.0084$ \\
AR & Guidance clip & $2.0$ & $2.0$ & $4.0$ \\
AR & Low-pass schedule & constant & constant & disabled \\
AR & Low-pass cutoff (first $\to$ last)
   & $0.2\to0.2$ & $0.2\to0.2$ & $0$ \\
\midrule
Rolling & Guidance strength & $19.3039$ & $16.3081$ & $23.0904$ \\
Rolling & Guidance clip & $1.0$ & $2.0$ & $2.0$ \\
Rolling & Low-pass schedule & constant & constant & constant \\
Rolling & Low-pass cutoff (first $\to$ last)
        & $0.4\to0.4$ & $0.2\to0.2$ & $0.4\to0.4$ \\
\bottomrule
\end{tabular}
\label{tab:sqg-forcingdas-hparams}
\end{table}

{\color{blue}
\subsubsection{Effect of history editing}
\label{app:sqg-history-editing}
\paragraph{How much is history revised?}
We run RDA on a held-out SQG trajectory with $H=4$ and $J=20$. For each frame, we compare its estimate when first committed with its estimate after it has spent four further assimilation steps in the history block, being re-noised and revised as each new observation arrives. Table~\ref{tab:sqg-history-revision} shows that these revisions improve accuracy in all three settings.
}

\begin{table}[ht]
\color{blue}
\centering\small
\caption{Accuracy of history frames at commit and after revision, on a held-out SQG trajectory ($H=4$, $J=20$). Metrics are in physical units.}
\label{tab:sqg-history-revision}
\begin{tabular}{lcc}
\toprule
Setting & RMSE: at commit $\to$ revised & CRPS: at commit $\to$ revised \\
\midrule
Sparse & $2.910 \to 2.769$ & $1.518 \to 1.454$ \\
Multimodal & $3.108 \to 3.053$ & $1.565 \to 1.540$ \\
Saturating & $1.862 \to 1.690$ & $0.931 \to 0.842$ \\
\bottomrule
\end{tabular}
\end{table}

{\color{blue}
\paragraph{Editing versus context.}
To separate the benefit of editing history from that of temporal context and past observations, we compare four variants using the same trained prior and window: history is either frozen (held fixed, without re-noising) or editable, and guidance uses either the current observation only or both past and current observations. Table~\ref{tab:sqg-history-ablation} reports filtering performance on the same held-out trajectory.
}

\begin{table}[ht]
\color{blue}
\centering\small
\caption{Filtering performance (RMSE / CRPS, physical units) under different treatments of history on a held-out SQG trajectory, averaged over the final 20 frames.}
\label{tab:sqg-history-ablation}
\begin{tabular}{lccc}
\toprule
Variant & Sparse & Multimodal & Saturating \\
\midrule
Frozen history, current only & $4.424 / 2.322$ & $5.707 / 3.029$ & $2.428 / 1.228$ \\
Frozen history, past + current & $3.879 / 1.975$ & $4.781 / 2.417$ & $2.326 / 1.196$ \\
Editable history, current only & $3.615 / 1.906$ & $3.429 / 1.756$ & $2.054 / 1.040$ \\
Full RDA (editable, past + current) & $\mathbf{2.888 / 1.509}$ & $\mathbf{3.089 / 1.559}$ & $\mathbf{1.845 / 0.922}$ \\
\bottomrule
\end{tabular}
\end{table}

{\color{blue}
With identical temporal context and observation guidance, editing history improves both metrics in all three settings. Adding past-observation guidance further improves both metrics, whether history is frozen or editable.
}

\subsection{ERA5}
\label{app:era5}

ERA5 is a global atmospheric reanalysis that combines observations with numerical weather prediction to estimate past atmospheric states~\citep{hersbach2020era5}. We use six-hourly ERA5 fields on a $121 \times 240$ latitude--longitude grid.
Following APPA~\citep{andry2025appa}, we use 11 of the ERA5 measurement variables (see Table~\ref{tab:appendix:experimental-details:era5:variables}) from the year 1993 to 2021 where the ``Atmospheric''-type variables are measured at 13 pressure levels (50, 100, 150, 200, 250, 300, 400, 500, 600, 700, 850, 925, and 1000 hPa), resulting in 71 variables total.
The training set ranges from 1993 to 2019, the validation set is 2020, and the test set is 2021.
Each variable's measurements are normalized by its mean and standard deviation computed over all grid points and snapshots in the training set.

\begin{table}
    \centering
    \caption{
        Variables used from ERA5.
        Snapshots of these are encoded using an autoencoder, and then a generative model (e.g., RDA) is trained on these latent snapshots to sample from their probability distribution.
        During training and inference, the generative model is conditioned on the time of day and elapsed year progress.
    }
    \begin{tabular}{ll}
    \toprule
    \textbf{Measurement} & \textbf{Type} \\
    \midrule
    2m temperature & Near surface \\
    10m U wind component & Near surface \\
    10m V wind component & Near surface \\
    Mean sea level pressure & Near surface \\
    Sea surface temperature & Near surface \\
    Total precipitation & Near surface \\
    Temperature & Atmospheric \\
    U wind component & Atmospheric \\
    V wind component & Atmospheric \\
    Geopotential & Atmospheric \\
    Specific humidity & Atmospheric \\
    \bottomrule
    \end{tabular}
    \label{tab:appendix:experimental-details:era5:variables}
\end{table}

\subsubsection{Model training}
To scale training and inference of RDA to this high dimensional dynamical system, we follow APPA~\citep{andry2025appa} and train an autoencoder to compress the states into a latent encoding of 128 channels on a $16 \times 32$ grid.
A generative model prior (e.g., RDA) is trained on the dataset of latent encodings.
The autoencoder and generative model together enable a latent data assimilation procedure.

\paragraph{Autoencoder}
We use the autoencoder architecture from APPA \citep{andry2025appa,rozet2025lost} adapted for the ERA5 dataset resolution in this experiment.
The encoder uses a convolutional neural network to progressively downsample the spatial resolution while expanding the number of channels until a $16 \times 32$ spatial resolution is reached.
A final $1 \times 1$ convolutional layer projects the hidden channels to 128 output channels.
The decoder is a convolutional neural network that reverses this compression.
All convolutional layers have periodic padding for longitude.
These models are trained jointly using a mean-square reconstruction error with a weighting dependent on latitude and pressure level \citep{lam2023learning}.
Hyperparameters are given in Table~\ref{tab:appendix:experimental-details:era5:hyperparameters:autoencoder}.

\begin{table}
    \centering
    \caption{Training hyperparameters for the ERA5 autoencoder}
    \begin{tabular}{ll}
    \toprule
    \textbf{Hyperparameter} & \textbf{Value} \\
    \midrule
    Batch size per GPU (4 total) & 48 \\
    Initial learning rate & $2 \times 10^{-4}$ \\
    Optimizer & SOAP \citep{vyas2025soap} \\
    Learning rate schedule & linear decay \\
    Gradient clipping & 1.0 \\
    Training time & 3,794 out of a target of 100,000 steps (6 hours) \\
    Input, hidden, and output channels & $(71, 128, 256, 384, 512, 128)$ \\
    Latent noise regularization & 0.01 \\
    \bottomrule
    \end{tabular}
    \label{tab:appendix:experimental-details:era5:hyperparameters:autoencoder}
\end{table}

\paragraph{RDA and APPA (Latent SDA)}
Both generative models use the denoiser model architecture from APPA~\citep{andry2025appa} adapted to the temporal and latent spatial resolution.
The model is a Diffusion Transformer (DiT)~\citep{Peebles_2023_ICCV} that processes a window of snapshots.
The snapshots are tokenized into tokens of shape $(1, 1, 1)$ where the first dimension is the snapshot index in the window, and the last two dimensions are spatial, and these are passed to the DiT.
The generative models are trained using the rectified noise schedule \citep{liu2022flow} with $\sigma_{\min} = 0.001$ and $\sigma_{\max} = 1{,}000$ to predict the clean snapshot window.
APPA noises each snapshot in its window uniformly whereas RDA follows the rolling diffusion snapshot noise schedule.
Hyperparameters are given in Table~\ref{tab:appendix:experimental-details:era5:hyperparameters:denoiser}.

\begin{table}
    \centering
    \caption{Training hyperparameters for the ERA5 latent denoisers.}
    \begin{tabular}{ll}
    \toprule
    \textbf{Hyperparameter} & \textbf{Value} \\
    \midrule
    \rev{Training/checkpoint precision} & \rev{bfloat16/float32} \\
    \rev{Effective batch size} & \rev{512} \\
    Initial learning rate & \rev{$5.5 \times 10^{-4}$} \\
    Optimizer & AdamW~\citep{loshchilov2018decoupled} \rev{($\beta_1 = \beta_2 = 0.9$)} \\
    Learning rate schedule & One-cycle \citep{smith2019super} \\
    Gradient clipping & 0.2 \\
    Training time (RDA and APPA) & 30 epochs \\
    \rev{Training time (DiffDA)} & \rev{240 epochs} \\
    Window length (APPA) & 8 \\
    Window length (RDA) & 9 \\
    History/future frames & 4/4 \\
    Commit index (RDA) & 4 \\
    \bottomrule
    \end{tabular}
    \label{tab:appendix:experimental-details:era5:hyperparameters:denoiser}
\end{table}

\rev{
\paragraph{Latent DiffDA}
DiffDA conditions its diffusion model on a forecast for the current frame when assimilating the current observation.
In the latent space, DiffDA conditions on the forecast of the current latent frame.
Our forecast model for DiffDA was our trained APPA model.
Using MMPS with a variance of $10^{-5}$, we conditioned the APPA model on the previous seven frames to sample a forecast of the current frame using 32 sampling steps.
The DiffDA model is trained to sample the residual between the forecast and the true state.
We trained it for $8 \times$ more epochs than APPA because APPA has an eight-frame window and DiffDA has a one-frame window.
Hyperparameters are given in Table~\ref{tab:appendix:experimental-details:era5:hyperparameters:denoiser}.
}

\subsubsection{Data assimilation setup}
The observation operator design follows APPA~\citep{andry2025appa}.
Observations for each snapshot come from ground weather stations, which measure near-surface variables, and satellites, which measure all atmospheric variables (see Table~\ref{tab:appendix:experimental-details:era5:variables}).
The location of 11,000 weather stations provided by \citep{noaa_gsod_2025} are projected onto the $121 \times 240$ grid points to determine what points are observed, resulting in about 15\% of grid points being observed.
For satellite observations, a satellite trajectory from the current time back one hour is computed; all grid points under the satellite's field of view (about 5\%) along that trajectory are observed and all observed measurements are from the current time.
The noise standard deviation for the observations is $10^{-1}$ and $10^{-2}$ for weather stations and satellites, respectively.

\paragraph{Initialization}
For RDA, the first frame of each ensemble member's window is initialized independently by sampling from a Gaussian centered at the encoding of the true initial ERA5 state with standard deviation 0.01.
The RDA window is then populated by copying the first frame forward to every other frame, and then each frame is noised according to its rolling diffusion noise schedule.

\rev{
For DiffDA, the first seven frames of each ensemble's forecast model's window is initialized independently by sampling from a Gaussian centered at the encoding of seven true ERA5 states with standard deviation 0.01.
}

APPA does not need initialization because it samples the entire trajectory from noise simultaneously.

\rev{
\paragraph{Guidance in latent space.}
Observations are defined in physical space, while denoising operates on latent windows.
APPA and RDA use MMPS guidance in the latent space.
Let $\boldsymbol{z}_n(t)$ denote the noisy latent frame at physical time $n$ and $\mathcal{D}$ the decoder. Following APPA~\citep[Eq.~(8)]{andry2025appa}, we approximate the clean physical-state estimate by decoding the latent Tweedie estimate, $\mathbb{E}[\vx_n\mid\boldsymbol{z}_n(t)]\approx\mathcal{D}\bigl(\mathbb{E}[\boldsymbol{z}_n(0)\mid\boldsymbol{z}_n(t)]\bigr)$, and compute the MMPS update (Appendix~\ref{app:diffusion-inverse-problems}) with respect to $\boldsymbol{z}_n(t)$, so that MMPS differentiates through the decoder.
}

\rev{
For DiffDA, we apply soft mixing inpainting guidance \citep{huang2024diffda} in the latent space by first decoding $\mathbb{E}[\bm{z}_n(0)\mid\bm{z}_n(t)]$ to approximate $\mathbb{E}[\bm{x}_n\mid\bm{z}_n(t)]$, computing the blend between $\mathbb{E}[\bm{x}_n\mid\bm{z}_n(t)]$ and the state from DiffDA's soft-bleed interpolation, reencoding the blended state, and then renoising the encoded blended state.
}

\subsubsection{Hyperparameter tuning}

Due to limited compute, we did not tune the window size or the history count.
\rev{For APPA and RDA}, MMPS gradient guidance strength and clipping based on the root-mean-square magnitude of the guidance vector).
We tuned these parameters using Optuna~\citep{akiba2019optuna} for about 50 trials to minimize the RMSE averaged over \rev{12-snapshot trajectories} beginning at four validation start dates: 2020-01-21, 2020-03-21, 2020-06-21, and 2020-09-21.
Optuna optimized the gradient guidance strength in \rev{$[1, 20]$} and the gradient RMS clipping in \rev{$[0, 600]$}.
Guidance strength values between $5$ and $10$, and RMS clipping between $200$ and $500$ performed best.
\rev{
For DiffDA, we adapted the soft mixing \citep{huang2024diffda} and tuned its parameters in two stages for our ERA5 setting ($121 \times 240$ latitude--longitude grid).
First, we chose the parameters for the local kriging (kernel diameter and exponential covariance range) to minimize the latitude-weighted error between the interpolated state and the ground truth state.
Once the kriging interpolation parameters were fixed, we tuned the soft-bleed Gaussian width $\sigma_G$ to minimize the latent RMSE for each blend of an interpolated state and its forecast using frames from the validation trajectory.
From the top three values of $\sigma_G$, we chose a single value by minimizing the latent CRPS of DiffDA on validation trajectories.
}
The chosen hyperparameter values are given in Table~\ref{tab:appendix:experimental-details:era5:hyperparameters:denoiser-inference}.

\subsubsection{Other baselines}

\paragraph{Climatological estimation}
This estimates the true state at any time of year with the mean of the same time of year across all years in the training set.
For computing the CRPS, we treat each year in the dataset as an ensemble member.

\paragraph{Forecasting}
We compute forecasts using the APPA and RDA generative priors by setting the MMPS guidance strength to zero.


\subsubsection{Evaluation}

Each method is evaluated by performing assimilation to generate 96-snapshot (24-day) ensemble trajectories at four start dates 2021-01-21, 2021-03-21, 2021-06-21, and 2021-09-21.
The RDA ensemble is initialized using the first snapshot, and each method has ten ensemble members.
The inference settings are given in Table~\ref{tab:appendix:experimental-details:era5:hyperparameters:denoiser-inference}.

\begin{table}
    \centering
    \caption{Inference for ERA5 data assimilation}
    \begin{tabular}{lrrr}
    \toprule
    & \multicolumn{3}{c}{\textbf{Value}} \\
    \cmidrule{2-4}
    \textbf{Hyperparameter} & \textbf{APPA} & \textbf{DiffDA} & \textbf{RDA} \\
    \midrule
    Sampler & \multicolumn{3}{r}{Predictor(Euler)-Corrector(2 steps, 0.1 step size)} \\
    MMPS guidance strength & 5.52 & N/A & 6.84 \\
    MMPS guidance clipping RMS threshold & 471.7 & N/A & 240.5 \\
    Denoiser sampling steps & 32 & 32 & 6 (per window shift) \\
    Soft-bleed Gaussian width (DiffDA) & N/A & 0.5 & N/A \\
    Kriging diameter (DiffDA) & N/A & 11 & N/A \\
    Kriging covariance range (DiffDA) & N/A & 4 & N/A \\
    \bottomrule
    \end{tabular}
    \label{tab:appendix:experimental-details:era5:hyperparameters:denoiser-inference}
\end{table}

\subsection{Full results}

\begin{table}[H]
\centering
\caption{RMSE on held-out SQG trajectories, averaged over the final 20
frames. Metrics are reported in physical units. All methods use 20 ensemble
members and the same saved noisy observations in each observation setting.
Best scores are bolded and second-best scores are underlined.}
\begin{tabular}{lccc}
\toprule
Method & Multimodal & Saturating & Sparse \\
\midrule
LETKF
& $5.7188 \pm 1.1453$
& $9.6092 \pm 0.4398$
& $4.2364 \pm 0.6191$ \\

\midrule
SDA
& $6.5468 \pm 0.5069$
& $6.8023 \pm 0.4789$
& $3.7591 \pm 0.3430$ \\
EnSF
& $9.0296 \pm 1.0524$
& $\underline{2.6033 \pm 0.3773}$
& $7.3520 \pm 0.7373$ \\
\rev{EnFF-F2P}
& \rev{$7.2900 \pm 0.5011$}
& \rev{$5.2938 \pm 0.6633$}
& \rev{$5.7593 \pm 0.5502$} \\
DAISI
& $\underline{3.5535 \pm 0.4785}$
& $2.9296 \pm 0.2518$
& $\underline{3.2248 \pm 0.3645}$ \\
FlowDAS
& $7.8581 \pm 0.5998$
& $7.4516 \pm 0.8651$
& $6.1228 \pm 0.646$ \\
ForcingDAS-AR
& $4.9794 \pm 0.3560$
& $6.0304 \pm 0.2516$
& $4.5144 \pm 0.4169$ \\
ForcingDAS-Rolling
& $4.2552 \pm 0.5518$
& $3.6532 \pm 0.3048$
& $4.2293 \pm 0.5578$ \\
FA-APF
& $8.2665 \pm 0.7015$
& $5.3952 \pm 0.7094$
& $6.9357 \pm 0.4845$ \\

\midrule
RDA
& $\mathbf{3.2095 \pm 0.5113}$
& $\mathbf{2.0139 \pm 0.2631}$
& $\mathbf{3.0730 \pm 0.3794}$ \\
\bottomrule
\end{tabular}
\label{tab:sqg-heldout-rmse}
\end{table}

\begin{table}[H]
\centering
\caption{CRPS on held-out SQG trajectories, averaged over the final 20
frames. Metrics are reported in physical units. All methods use 20 ensemble
members and the same saved noisy observations in each observation setting.
Best scores are bolded and second-best scores are underlined.}
\begin{tabular}{lccc}
\toprule
Method & Multimodal & Saturating & Sparse \\
\midrule
LETKF
& $3.0673 \pm 0.6996$
& $5.2281 \pm 0.2086$
& $2.1778 \pm 0.3117$ \\

\midrule
SDA
& $3.5628 \pm 0.2985$
& $3.7159 \pm 0.2646$
& $1.9259 \pm 0.1675$ \\
EnSF
& $5.8158 \pm 0.8277$
& $\underline{1.3496 \pm 0.1712}$
& $4.4494 \pm 0.5151$ \\
\rev{EnFF-F2P}
& \rev{$4.0482 \pm 0.2840$}
& \rev{$2.7626 \pm 0.3558$}
& \rev{$3.0148 \pm 0.3008$} \\
DAISI
& $\underline{1.6942 \pm 0.2130}$
& $1.5660 \pm 0.1415$
& $\underline{1.6382 \pm 0.1690}$ \\
FlowDAS
& $4.4680 \pm 0.3601$
& $4.1944 \pm 0.5418$
& $3.3458 \pm 0.3709$ \\
ForcingDAS-AR
& $2.4828 \pm 0.1856$
& $2.1052 \pm 0.1417$
& $2.4017 \pm 0.2198$ \\
ForcingDAS-Rolling
& $2.2260 \pm 0.3083$
& $1.9464 \pm 0.1841$
& $2.2866 \pm 0.2978$ \\
FA-APF
& $5.1289 \pm 0.4834$
& $3.4642 \pm 0.4575$
& $4.2867 \pm 0.3083$ \\

\midrule
RDA
& $\mathbf{1.6098 \pm 0.2005}$
& $\mathbf{1.0172 \pm 0.1413}$
& $\mathbf{1.6023 \pm 0.1825}$ \\

\bottomrule
\end{tabular}
\label{tab:sqg-heldout-crps}
\end{table}

\begin{table}[H]
\centering
\caption{Wallclock evaluation time in minutes for one held-out SQG trajectory on an NVIDIA RTX 5000 Ada Generation GPU (32 GB).}
\begin{tabular}{lccc}
\toprule
Method & Multimodal & Saturating & Sparse \\
\midrule
RDA      & 4.89   & 6.92   & 4.87 \\
SDA                 & 39.72  & 39.63  & 39.83 \\
LETKF               & 2.09   & 3.36   & 0.90 \\
EnSF                & 0.56   & 0.64   & 0.63 \\
\rev{EnFF-F2P}          & \rev{0.34} & \rev{0.35} & \rev{0.34} \\
DAISI               & 27.29  & 27.23  & 27.21 \\
FA-APF              & 12.55 & 12.12 & 11.90 \\
FlowDAS             & 258.48 & 259.18 & 259.16 \\
ForcingDAS-Rolling  & 13.73  & 13.48  & 9.62 \\
ForcingDAS-AR       & 362.13 & 360.41 & 365.24 \\
\bottomrule
\end{tabular}

\label{tab:sqg-heldout-wallclock}
\end{table}

\begin{table}[H]
\color{blue}
\centering
\caption{Cost of one SQG analysis step on an NVIDIA RTX 5000 Ada Generation GPU. NFEs are per step; counted TFLOPs are per ensemble member per step; time and peak GPU memory are for a 20-member batch. Ranges cover the three observation settings. Counts include SDA's corrector and DAISI's inversion; FLOPs include convolution and matrix-product operations and the backward passes used by MMPS. RDA, SDA, and DAISI process 9, 5, and 1 frames per network call, respectively.}
\label{tab:sqg-profiling}
\begin{tabular}{lrrrr}
\toprule
Method & NFEs & TFLOPs & Time (s) & Memory (GiB) \\
\midrule
RDA & 40 & 1.66--2.29 & 2.97--4.25 & 2.21--2.30 \\
SDA (filtering) & 200 & 16.80 & 24.36--24.38 & 2.18--2.19 \\
DAISI & 300 & 6.26 & 15.88--16.01 & 3.22--3.23 \\
\bottomrule
\end{tabular}
\end{table}

\begin{table*}[t]
\centering
\caption{\rev{ERA5 trajectory average results with ten ensemble members on the last half of four held-out
96-snapshot trajectories. We report mean $\pm$ standard deviation
across trajectories. APPA performs smoothing, and DiffDA and RDA perform
filtering.}}
\footnotesize
\setlength{\tabcolsep}{3pt}
\renewcommand{\arraystretch}{1.15}

\resizebox{\textwidth}{!}{%
\color{blue} 
\begin{tabular}{lcccccccc}
\toprule
& \multicolumn{2}{c}{10 m U-wind [m/s]}
& \multicolumn{2}{c}{10 m V-wind [m/s]}
& \multicolumn{2}{c}{2 m temperature [K]}
& \multicolumn{2}{c}{850 hPa temperature [K]} \\
\cmidrule(lr){2-3}\cmidrule(lr){4-5}
\cmidrule(lr){6-7}\cmidrule(lr){8-9}
Method & RMSE & CRPS & RMSE & CRPS & RMSE & CRPS & RMSE & CRPS \\
\midrule
\multicolumn{9}{l}{\textit{Trajectory average}} \\
Climatology & 4.12$\pm$0.16 & 2.02$\pm$0.08 & 4.14$\pm$0.23 & 2.04$\pm$0.12 & 3.27$\pm$0.39 & 1.45$\pm$0.14 & 4.03$\pm$0.48 & 2.02$\pm$0.20 \\
APPA forecast & 4.16$\pm$0.18 & 2.07$\pm$0.10 & 4.21$\pm$0.22 & 2.10$\pm$0.14 & 3.39$\pm$0.44 & 1.53$\pm$0.18 & 4.17$\pm$0.52 & 2.15$\pm$0.27 \\
RDA forecast & 4.22$\pm$0.20 & 2.01$\pm$0.10 & 4.31$\pm$0.24 & 2.06$\pm$0.12 & 3.74$\pm$0.44 & 1.64$\pm$0.18 & 4.18$\pm$0.49 & 2.05$\pm$0.22 \\
APPA & \textbf{1.27$\pm$0.14} & \textbf{0.59$\pm$0.05} & \textbf{1.27$\pm$0.10} & \textbf{0.59$\pm$0.04} & \underline{1.21$\pm$0.12} & \underline{0.57$\pm$0.04} & \textbf{1.25$\pm$0.11} & \textbf{0.63$\pm$0.05} \\
DiffDA & 2.29$\pm$0.16 & 1.05$\pm$0.07 & 2.27$\pm$0.15 & 1.04$\pm$0.06 & 3.00$\pm$0.38 & 1.34$\pm$0.16 & 3.61$\pm$0.37 & 1.85$\pm$0.17 \\
RDA & \underline{1.36$\pm$0.12} & \underline{0.61$\pm$0.04} & \underline{1.40$\pm$0.12} & \underline{0.62$\pm$0.04} & \textbf{1.20$\pm$0.13} & \textbf{0.56$\pm$0.05} & \underline{1.29$\pm$0.12} & \underline{0.64$\pm$0.04} \\
\bottomrule
\end{tabular}%
}

\label{tab:era5:metrics}
\end{table*}

\clearpage
\subsection{Additional Figures}

\begin{figure}[H]
    \centering
    \includegraphics[width=\textwidth]{
        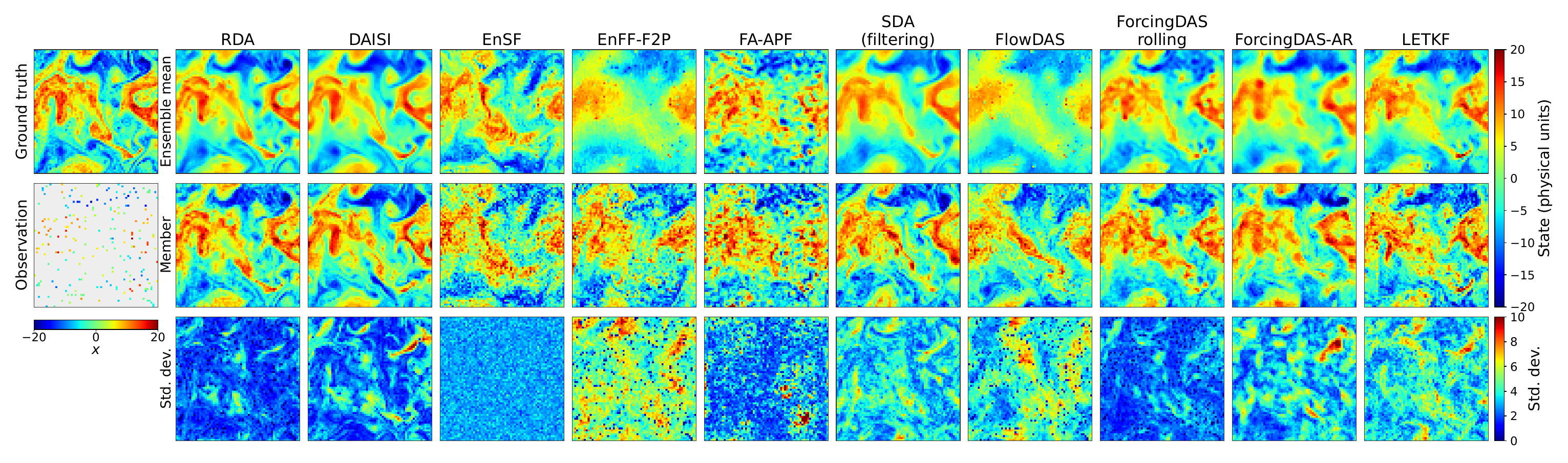}
    \caption{Filtering ensembles for the sparse SQG setting on
    held-out trajectory at assimilation step 100. The left panels
    show the ground truth and sparse noisy observations.
    For each method, the rows show the ensemble mean, one ensemble
    member, and the ensemble standard deviation. All methods use
    20 ensemble members. We display channel 0 in physical units,
    with shared state and standard-deviation colour scales.
    Unobserved locations are shown in grey.}
    \label{fig:sqg-states-sparse}
\end{figure}

\begin{figure}[H]
    \centering
    \includegraphics[width=\textwidth]{
        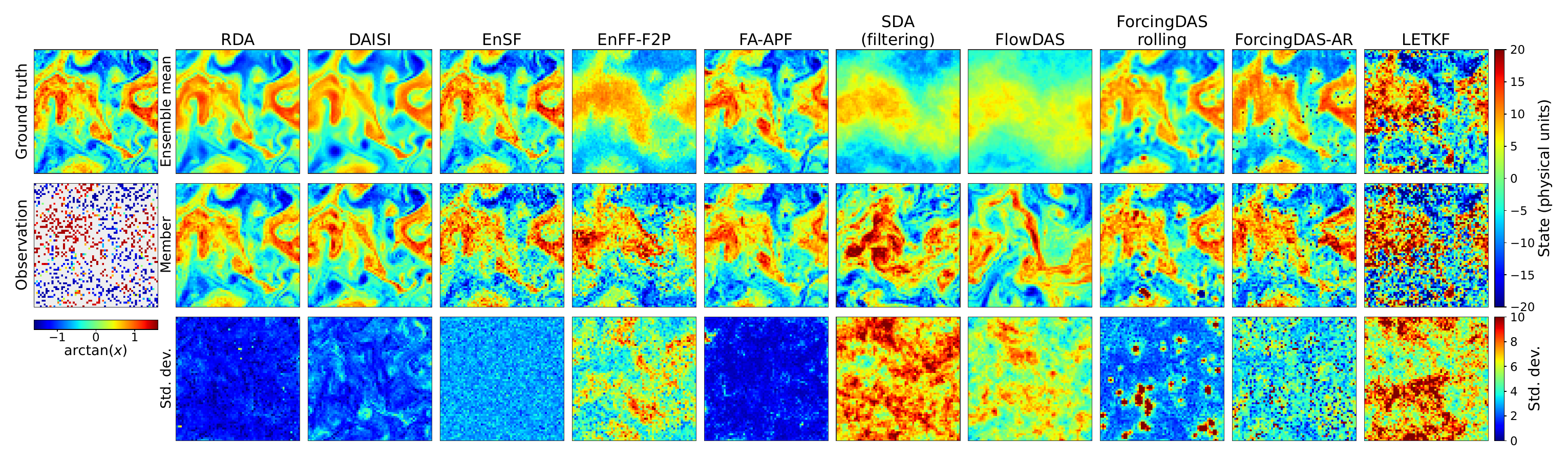}
    \caption{Filtering ensembles for the saturating SQG setting on
    held-out trajectory at assimilation step 100.
    The layout and colour scales follow
    Figure~\ref{fig:sqg-states-sparse}, with observations displayed
    in the transformed space $\arctan(x)$.}
    \label{fig:sqg-states-saturating}
\end{figure}

\begin{figure}[H]
    \centering
    \includegraphics[width=\textwidth]{
        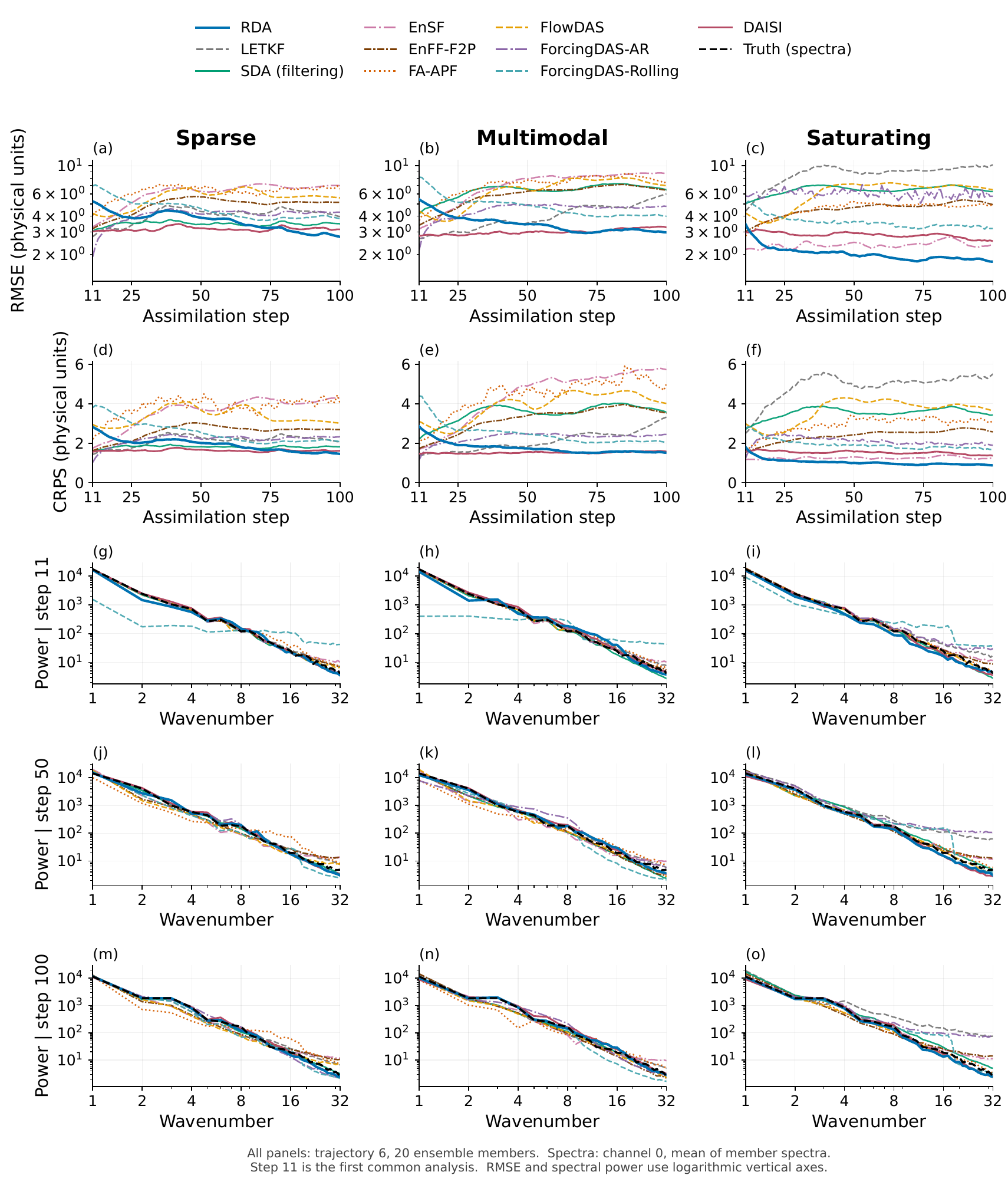}
    \caption{SQG filtering results on held-out trajectory.
    Columns correspond to sparse, multimodal, and saturating
    observations. The first two rows show RMSE and CRPS over
    time. The remaining rows show channel-0 power spectra at
    assimilation steps 11, 50, and 100, averaged over individual
    ensemble members, alongside the truth spectrum.
    All panels use the same trajectory and 20 ensemble members.
    Comparisons begin at step 11, after all methods' startup
    periods. RMSE and spectral power use logarithmic vertical axes.}
    \label{fig:sqg-time-spectra}
\end{figure}

\begin{figure}[H]
    \centering
    \includegraphics{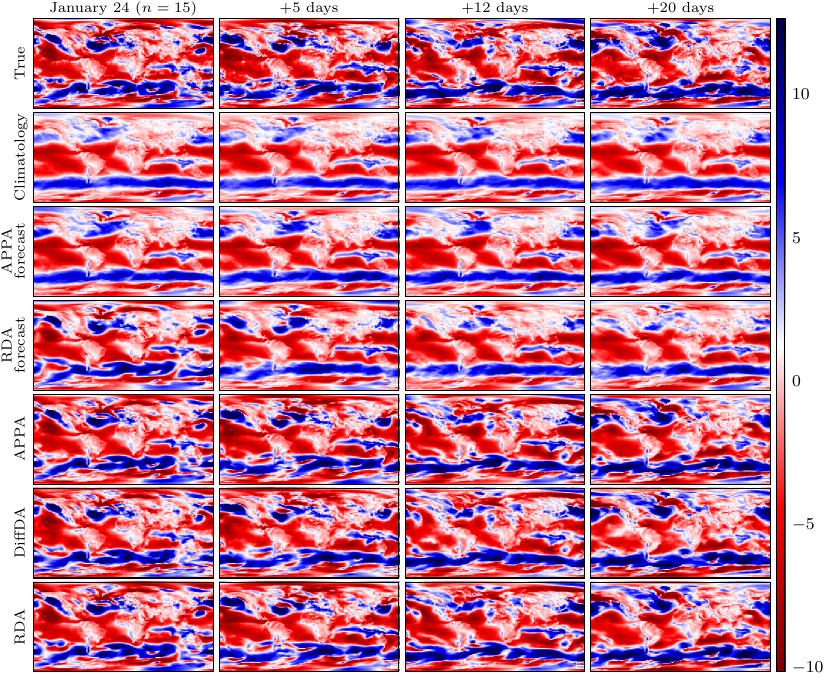}
    \caption{\rev{Snapshots of ERA5 U-wind [m/s].}}
    \label{fig:era5:uwind}
\end{figure}

\begin{figure}[H]
    \centering
    \includegraphics{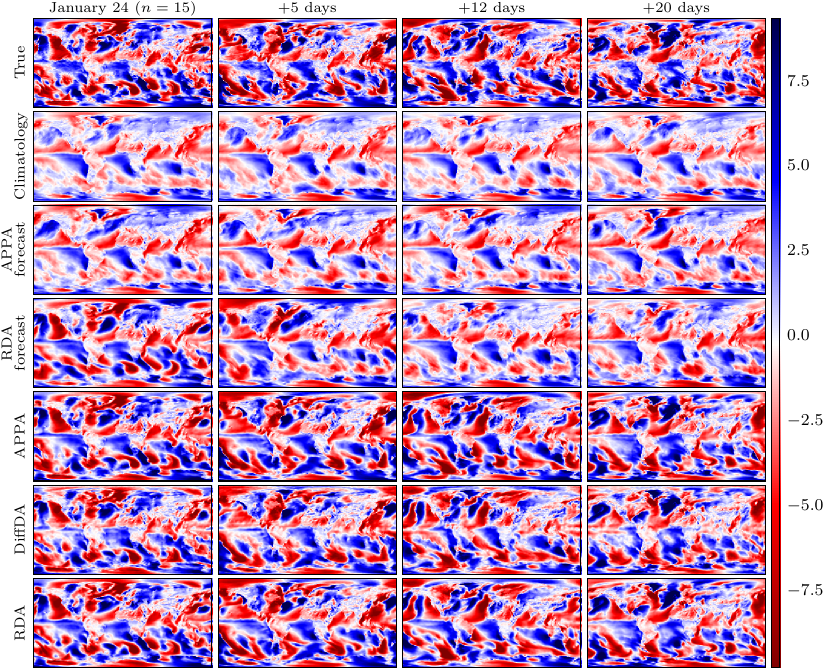}
    \caption{\rev{Snapshots of ERA5 V-wind [m/s].}}
    \label{fig:era5:uwind}
\end{figure}

\begin{figure}[H]
    \centering
    \includegraphics{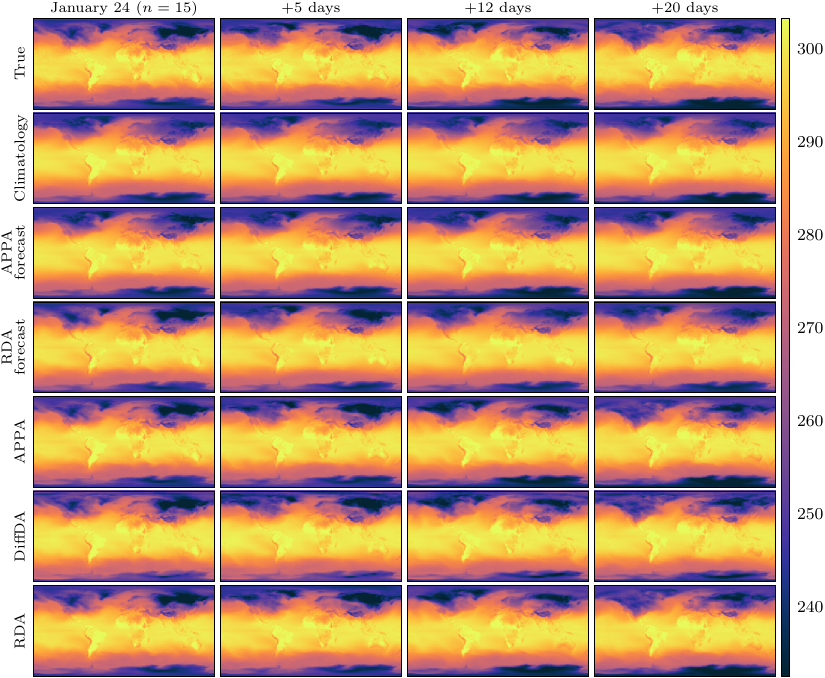}
    \caption{\rev{Snapshots of ERA5 2 m temperature [K].}}
    \label{fig:era5:temp}
\end{figure}

\begin{figure}[H]
    \centering
    \includegraphics{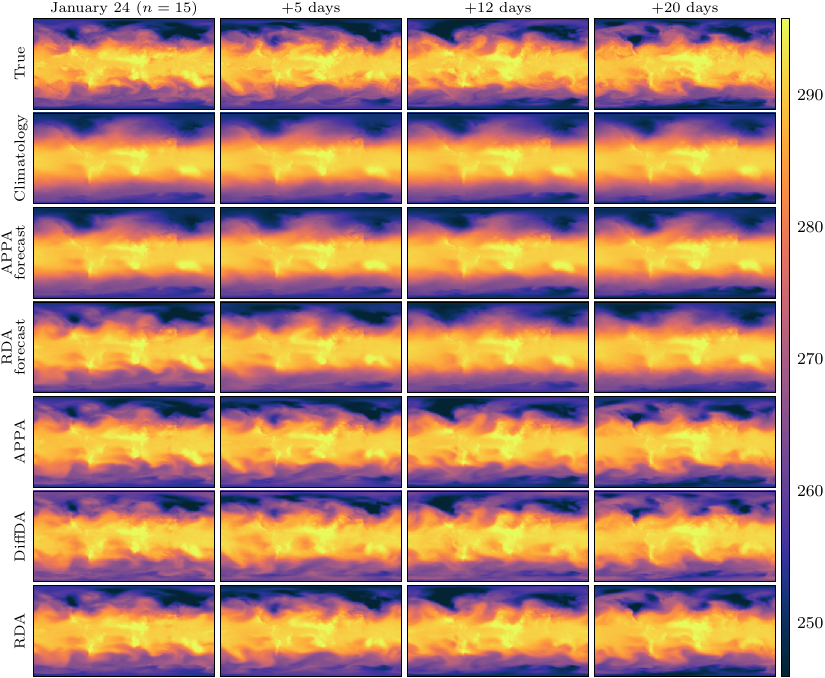}
    \caption{\rev{Snapshots of ERA5 temperature at 850 hPa [K].}}
    \label{fig:era5:temp}
\end{figure}

\end{document}